\pdfoutput=1 %

\documentclass[10pt,twocolumn,letterpaper]{article}

\usepackage[pagenumbers]{cvpr} %

\usepackage{algorithm}
\usepackage{amsthm}

\usepackage{amsmath,amssymb}
\usepackage{amsthm}
\usepackage{mathtools} %
\usepackage{enumitem}
\usepackage{algorithm}
\usepackage{algpseudocode}
\usepackage[table]{xcolor}
\usepackage{titletoc} %
\usepackage{titletoc}
\usepackage{wrapfig}
\usepackage{graphicx}
\usepackage{placeins}

\theoremstyle{definition}

\theoremstyle{remark}

\theoremstyle{plain}
\newsavebox{\insightboxbin}
  {\end{minipage}\end{lrbox}%
  {\setlength{\fboxrule}{0.4pt}\fcolorbox{gray!40!black}{gray!5}{\usebox{\insightboxbin}}}%
  \par\vspace{4pt}}
\usepackage{microtype}
\usepackage{booktabs} %
\usepackage{multirow}
\usepackage{graphicx} %
\usepackage{tikz}
\usetikzlibrary{calc}

\newcommand{\todo}[1]{{\color{red}#1}}
\newcommand{\TODO}[1]{\textbf{\color{red}[TODO: #1]}}

\usepackage{microtype}

\DeclareMathOperator{\tr}{tr}

\usepackage{makecell}
\usepackage{caption}
\usepackage{cuted}
\usepackage{nicefrac}
\usepackage{currfile}

\definecolor{cvprblue}{rgb}{0.21,0.49,0.74}
\usepackage[pagebackref,breaklinks,colorlinks,allcolors=cvprblue]{hyperref}

\def\confName{CVPR}
\def\confYear{2027}
\usepackage{xcolor}

\title{Fixed-Point Smoothing for Group-Wise Quantization}

\author{
Ba-Thinh Lam$^{1}$ \quad Tam Ngoc-Bang Nguyen$^{2}$ \quad Jingyi Xu$^{3}$ \quad Srijan Das$^{1}$ \quad Hieu Le$^{1}$\\[0.4em]
$^{1}$University of North Carolina at Charlotte \quad $^{2}$University of Adelaide \quad $^{3}$Stony Brook University
}

\begin{document}

\twocolumn[{%
  \renewcommand\twocolumn[1][]{#1}%
  \maketitle
  \providecommand{\qualroot}{saved_figures}
\providecommand{\qualroot}{saved_figures}
\providecommand{\qualhead}[1]{{\small #1}}
\providecommand{\qualprompt}[1]{{\scriptsize\itshape ``#1''}}
\providecommand{\qualframe}[1]{{\tiny #1}}
\providecommand{\qualmethod}[2]{\rotatebox{90}{\makebox[#2\linewidth][c]{\scriptsize #1}}}

\providecommand{\tl}[1]{#1} %
\providecommand{\tlold}[1]{#1}
\begin{minipage}{\textwidth}
  \centering
  \setlength{\tabcolsep}{1pt}\renewcommand{\arraystretch}{0.5}
  \begin{tabular}{@{}c@{\hspace{2pt}}ccc@{\hspace{4pt}}ccc@{}}
    & \qualhead{Full precision} & \qualhead{SVDQuant\cite{li2024svdquant}} & \qualhead{\textbf{Ours}} & \qualhead{Full precision} & \qualhead{SVDQuant\cite{li2024svdquant}} & \qualhead{\textbf{Ours}} \\
    \qualmethod{PixArt-$\Sigma$\cite{chen2024pixart}}{0.158} &
    \includegraphics[width=0.158\linewidth]{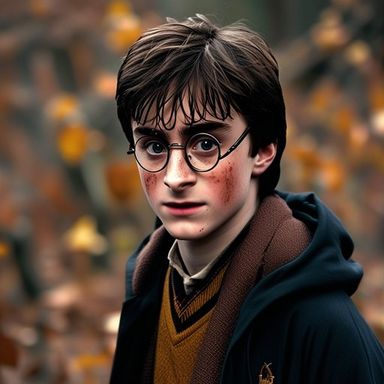} &
    \includegraphics[width=0.158\linewidth]{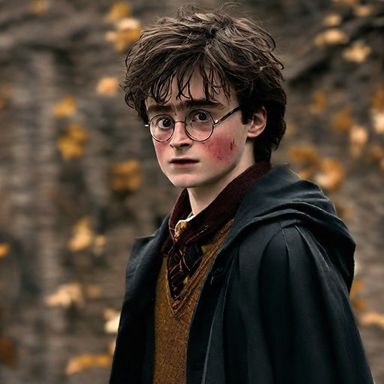} &
    \includegraphics[width=0.158\linewidth]{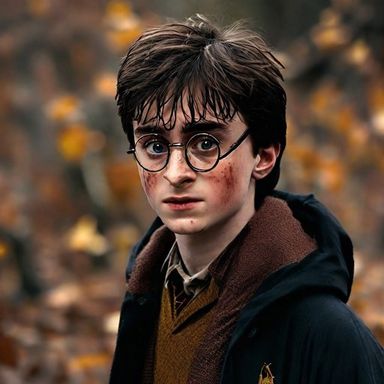} &
    \includegraphics[width=0.158\linewidth]{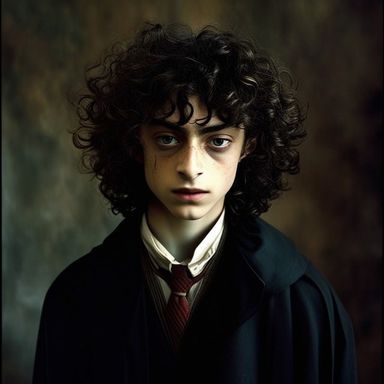} &
    \includegraphics[width=0.158\linewidth]{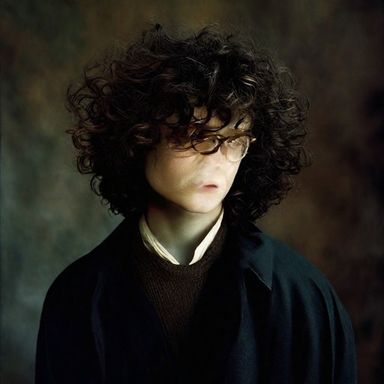} &
    \includegraphics[width=0.158\linewidth]{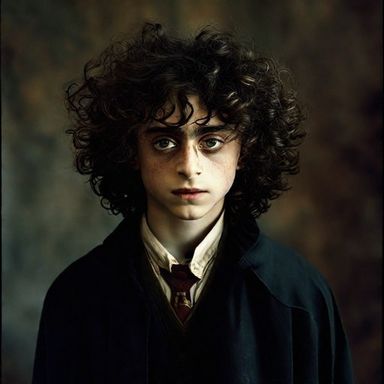} \\[1pt]
    \qualmethod{FLUX.1-schnell\cite{flux2024}}{0.158} &
    \includegraphics[width=0.158\linewidth]{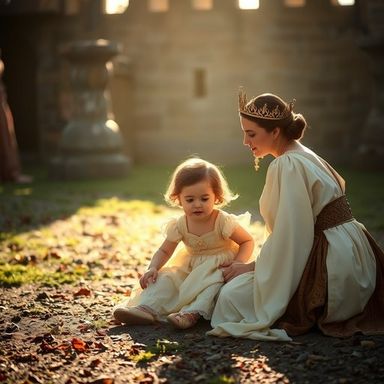} &
    \includegraphics[width=0.158\linewidth]{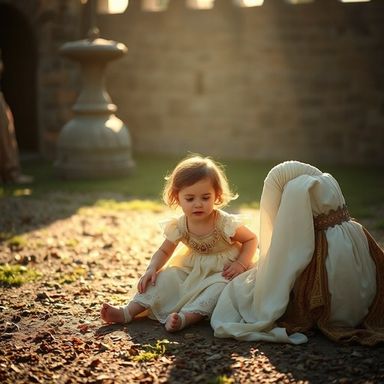} &
    \includegraphics[width=0.158\linewidth]{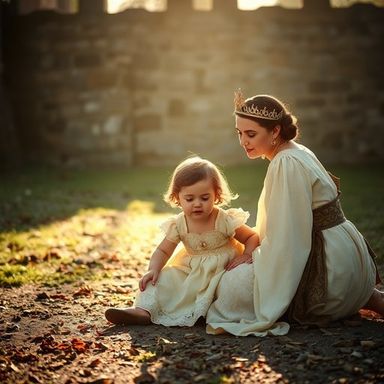} &
    \includegraphics[width=0.158\linewidth]{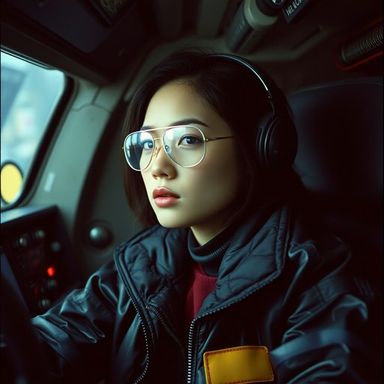} &
    \includegraphics[width=0.158\linewidth]{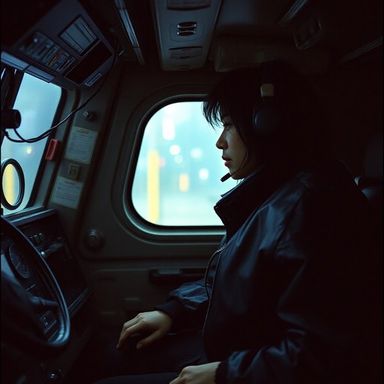} &
    \includegraphics[width=0.158\linewidth]{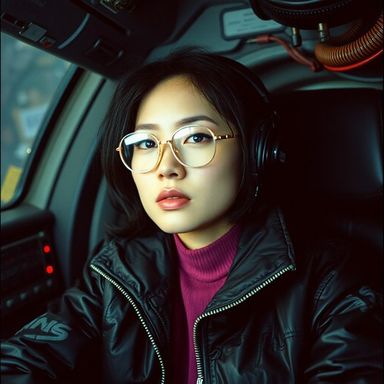} \\[1pt]
    \qualmethod{SANA-1.6B\cite{xie2024sana}}{0.158} &
    \includegraphics[width=0.158\linewidth]{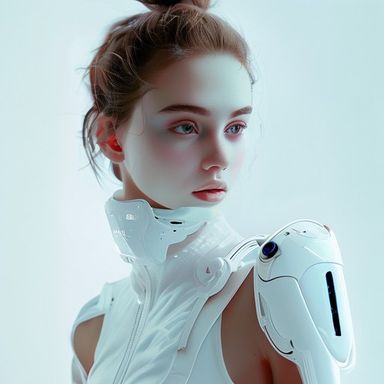} &
    \includegraphics[width=0.158\linewidth]{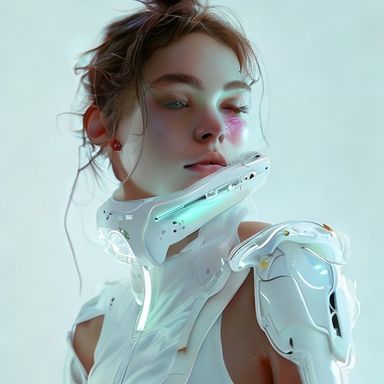} &
    \includegraphics[width=0.158\linewidth]{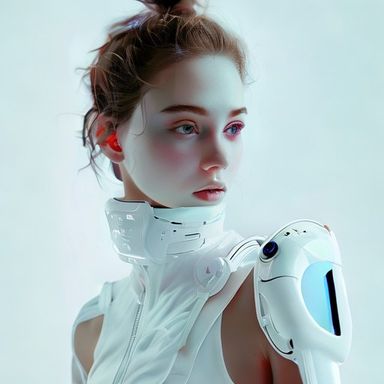} &
    \includegraphics[width=0.158\linewidth]{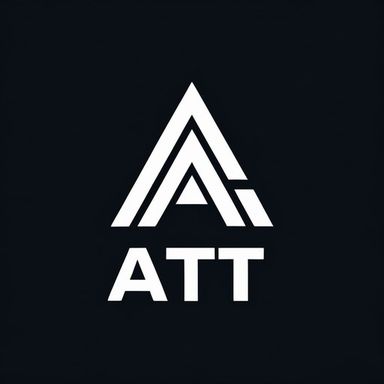} &
    \includegraphics[width=0.158\linewidth]{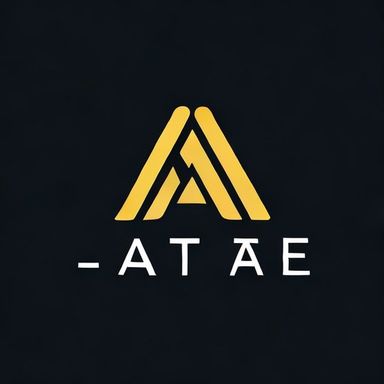} &
    \includegraphics[width=0.158\linewidth]{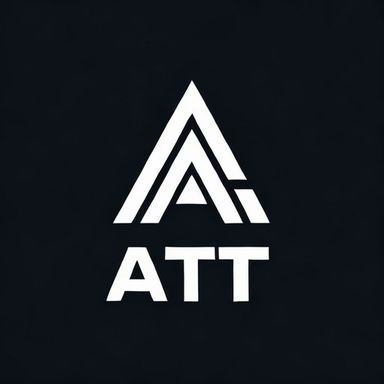} \\[1pt]
  \end{tabular}
  \captionsetup{hypcap=false}
  \captionof{figure}{\textbf{W4A4 text-to-image generation with our fixed-point smoothing.} Compared with SVDQuant, our method better preserves subjects, facial details, and text, producing images that more closely match full precision across PixArt-$\Sigma$, FLUX.1-schnell, and SANA-1.6B. All comparisons use identical MJHQ prompts and seeds. Detailed prompts are in \tl{Appendix~I}.}
  \label{fig:teaser-qual}
\end{minipage}

  \par\bigskip
}]


\newif\ifdraft
\draftfalse
\drafttrue %

\definecolor{orange}{rgb}{1,0.5,0}
\definecolor{violet}{RGB}{70,0,170}
\definecolor{magenta}{RGB}{170,0,170}
\definecolor{green}{RGB}{0,150,0}

\ifdraft
 \newcommand{\PF}[1]{{\color{red}{\bf PF: #1}}}
 \newcommand{\pf}[1]{{\color{red} #1}}
 \newcommand{\FS}[1]{{\color{blue}{\bf FS: #1}}}
 \newcommand{\tl}[1]{#1}
 \newcommand{\tlold}[1]{#1} %
 \newcommand{\hl}[1]{{\color{orange} #1}}
 \newcommand{\HL}[1]{{\color{orange}{\bf HL: #1}}}
 \newcommand{\NT}[1]{{\color{violet}{\bf NT: #1}}}
 \newcommand{\nt}[1]{{\color{violet} #1}}
\else
 \newcommand{\PF}[1]{}
 \newcommand{\pf}[1]{#1}
 \newcommand{\FS}[1]{}
 \newcommand{\fs}[1]{#1}
 \newcommand{\hl}[1]{#1}
  \newcommand{\HL}[1]{}
 \newcommand{\BG}[1]{}
 \newcommand{\bg}[1]{#1}
 \newcommand{\ME}[1]{}
  \newcommand{\me}[1]{#1}
  \providecommand{\TODO}[1]{}
  \providecommand{\todo}[1]{#1}
  \newcommand{\NT}[1]{{\color{violet}{}}}
  \newcommand{\nt}[1]{ #1 }
\fi

\newcommand{\comment}[1]{}
\newcommand{\parag}[1]{\vspace{-3mm}\paragraph{#1}}
\newcommand{\sparag}[1]{\vspace{-3mm}\subparagraph{#1}}
\renewcommand{\floatpagefraction}{.99}

\newcommand{\bA}{\mathbf{A}}
\newcommand{\bC}{\mathbf{C}}
\newcommand{\bD}{\mathbf{D}}
\newcommand{\bH}{\mathbf{H}}
\newcommand{\bK}{\mathbf{K}}
\newcommand{\bP}{\mathbf{P}}
\newcommand{\bR}{\mathbf{R}}
\newcommand{\bX}{\mathbf{X}}
\newcommand{\bZ}{\mathbf{Z}}

\newcommand{\real}{\mathbb{R}}

\newcommand{\bc}{\mathbf{c}}
\newcommand{\f}{\mathbf{f}}
\newcommand{\bI}{\mathbf{I}}
\newcommand{\bs}{\mathbf{s}}
\newcommand{\bt}{\mathbf{t}}
\newcommand{\bu}{\mathbf{u}}
\newcommand{\bw}{\mathbf{w}}
\newcommand{\bx}{\mathbf{x}}
\newcommand{\by}{\mathbf{y}}
\newcommand{\bz}{\mathbf{z}}

\newcommand{\radius}{\mathbf{r}}

\newcommand{\cF}{\mathcal F}
\newcommand{\fd}{\mathcal{F}_{d}}
\newcommand{\fz}{\mathcal{F}_{z}}

\newcommand{\OURS}[0]{\textbf{OURS}}
\newcommand{\FGSMU}[1]{\textbf{FGSM-U(#1)}}
\newcommand{\FGSMT}[1]{\textbf{FGSM-T(#1)}}
\newcommand{\FGSMUE}[1]{\textbf{FGSM-UE(#1)}}
\newcommand{\FGSMTE}[1]{\textbf{FGSM-TE(#1)}}

\newcommand{\colvecTwo}[2]{\ensuremath{
		\begin{bmatrix}{#1}	\\	{#2}	\end{bmatrix}
}}
\newcommand{\colvec}[3]{\ensuremath{
		\begin{bmatrix}{#1}	\\	{#2}	\\	{#3} \end{bmatrix}
}}
\newcommand{\colvecFour}[4]{\ensuremath{
		\begin{bmatrix}{#1}	\\	{#2}	\\	{#3} \\	{#4}	\end{bmatrix}
}}

\newcommand{\rowvecTwo}[2]{\ensuremath{
		\begin{bmatrix}{#1}	&	{#2}	\end{bmatrix}
}}
\newcommand{\rowvec}[3]{\ensuremath{
		\begin{bmatrix}{#1} &	{#2}	&	{#3} \end{bmatrix}
}}
\newcommand{\rowvecFour}[4]{\ensuremath{
		\begin{bmatrix}{#1}	&	{#2}	&	{#3} &	{#4}	\end{bmatrix}
}}

\providecommand{\tr}{^\intercal}

\newlength{\mytabcolsep}
\setlength\mytabcolsep{\tabcolsep}

\newcommand{\method}{\textsc{ImpactSVD}}

\begin{figure*}[t]
    \centering
    \includegraphics[
        width=\linewidth,
        trim={0pt 0pt 0pt 0pt}, %
        clip
    ]{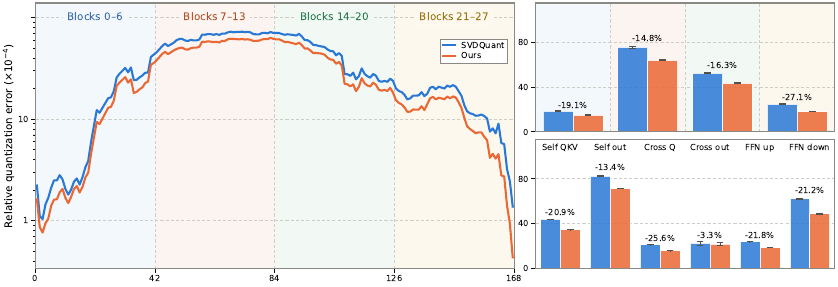}\par
    \vspace{-5pt}
    \noindent
    {\small\makebox[0.657\linewidth][c]{(a) Per-layer error, PixArt-$\Sigma$}%
    \makebox[0.343\linewidth][r]{(b) By block (top) and layer function (bottom)}}\par
    \caption{\tlold{%
        \textbf{Our method lowers the quantization error across the layers of PixArt-$\Sigma$.}
        Relative output error of each quantized layer for SVDQuant and ours
        (W4A4, with GPTQ), measured on calibration prompts not used to compute
        the smoothing scales. (a) Per layer in execution order, averaged over
        six consecutive layers; (b) by block depth (top), with the block groups coloured as in (a), and by layer function
        (bottom), where Self and Cross denote self- and cross-attention\tl{, and each percentage is the change of the mean error of the group}.
        Our method lowers the error in 161 of 168 layers (\tl{by $17.5\%$ on average over layers})
        and at the output of the model by 20.5\%.
    }}
    \label{fig:layer_errors}
\end{figure*}

\begin{abstract}
Smoothing enables low-bit quantization of diffusion transformers by scaling down each input activation channel while scaling up its corresponding weights. Existing methods determine the smoothing scale of each channel independently, using only that channel's statistics. Under group-wise quantization, however, multiple channels share a quantization scale, so rescaling one channel can change the quantization error of others in the same group. To account for this dependency, we formulate the minimization of the expected squared output quantization error as a fixed-point problem over the smoothing scales of all channels within each group.  We then develop a training-free iterative algorithm that refines these scales jointly. The resulting scales consistently reduce output quantization error relative to existing heuristics across layers with different functions and at different block depths. This also translates to improved generation quality over existing methods across multiple model architectures and benchmarks for both image and video generation.
\end{abstract}

\section{Introduction}
\label{introduction}

Low-bit quantization\tlold{~\cite{wu2024ptq4dit,chen2025qdit,zhao2024vidit,bouquet2026kroquant}} of both activations and weights makes diffusion transformers more practical by reducing memory usage and computational cost. An important aspect of quantizing both sides is that their quantization errors are closely connected. Smoothing~\cite{xiao2023smoothquant} exploits this relationship by scaling down each input channel of the activations while scaling up the corresponding weights, preserving the full-precision output. This allows redistributing magnitudes between activations and weights to reduce quantization error. SVDQuant~\cite{li2024svdquant} builds on this idea to enable W4A4 diffusion transformers, using a high-precision low-rank branch to absorb weight outliers transferred from the activations. Conventionally, the smoothing scales are chosen independently from the maximum activation and weight magnitudes of each channel. In practice, however, low-bit quantizers typically use group-wise quantization\tlold{~\cite{frantar2023optq,shao2024omniquant,chen2025qdit,li2024svdquant}}, where multiple input channels share quantization scales determined by the largest magnitudes within each group.

In this paper, we show that group-wise quantization introduces dependencies between the smoothing scales of different channels. All channels in a group share one quantization scale, set by the largest absolute value among them. Since smoothing rescales each channel separately, shrinking the channel that often contains those maximum values can effectively reduce the shared quantization step. Interestingly, this means that sometimes the right move is to aggressively scale down that dominant channel in order to reduce the collective rounding error of all values, even at the cost of increasing that channel's own quantization error. Such a dynamic has never been studied in prior work.

We formalize it by deriving the stationarity conditions of the expected squared output quantization error under a rounding-noise model. Each condition expresses one channel’s stationary smoothing scale as a function of the group-wise activation and weight statistics. Since these statistics are themselves determined by all the smoothing scales in the group, the stationarity conditions are coupled and define a \textit{fixed-point equation} ($\lambda=f(\lambda)$). This equation characterizes what \tl{stationary} smoothing scales \tl{of this error model} must satisfy: the smoothing scales define which channels dominate the group maxima, which in turn defines the quantization scales, which in turn tells us what the smoothing scales should be. We then \tl{refine the smoothing scales} with a training-free iterative algorithm that alternates between identifying the currently dominant channels and updating all smoothing scales simultaneously toward the fixed point.

Compared with SVDQuant, our method better preserves the generation quality, keeping the main subjects and fine details closer to full precision and reduced artifacts, as illustrated in \cref{fig:teaser-qual}. It also reduces the layer-wise quantization error on PixArt-$\Sigma$ by 17.5\% on average, across all layers, blocks, and layer functions, and the error at the output by 20.5\% (\cref{fig:layer_errors}). 
The lower error carries over to quantitative improvements. FID-GT on MJHQ drops from 18.84 to 18.02 on PixArt-$\Sigma$, six of eight VBench dimensions improve on Wan 2.1 T2V-1.3B, and our method also improves ViDiT-Q~\cite{zhao2024vidit} on Open-Sora 1.0. The resulting smoothing scales also challenge a longstanding assumption in quantization that channels with large maximum absolute values should be aggressively smoothed to protect the quantization grid. By contrast, our results show that what matters is not the maximum but how frequently a channel is the largest in its group. Channels that are only occasionally the largest tend to be smoothed \textit{less} than channels that are the largest on most tokens (\cref{sec:understanding}).

In summary, our main contributions are:

\begin{itemize}
\item We show that group-wise quantization introduces dependencies between the smoothing scales of different channels through their shared quantization scale, a structure that independent per-channel heuristics cannot capture.
\item We derive a fixed-point equation \tl{that stationary smoothing scales must satisfy and refine the scales toward it} with a training-free iterative algorithm that adds no inference overhead.
\item We demonstrate improved image and video generation quality at W4A4 and W4A8 precision across multiple architectures and benchmarks.
\end{itemize}

\section{Related Work}
\label{sec:related}
\vspace{5pt}
\parag{Quantization of diffusion models.}
Post-training quantization of diffusion models handles activations that change over the denoising steps
\citep{shang2023post,li2023qdiffusion,so2023temporal,wang2024accurate,he2023ptqd}. MixDQ assigns mixed bit-widths per layer
\citep{zhao2024mixdq}, and EfficientDM fine-tunes the quantized model \citep{he2024efficientdm}. For diffusion transformers
\citep{peebles2023scalable}, PTQ4DiT balances salient channels across timesteps \citep{wu2024ptq4dit}, Q-DiT uses fine-grained group
quantization \citep{chen2025qdit}, and ViDiT-Q adds timestep-aware channel balancing and mixed precision for video generation
\citep{zhao2024vidit}. These methods decide where to spend bits and how to calibrate over timesteps, while the scale of each channel
still comes from its own statistics.

\parag{\tlold{Smoothing and channel scaling.}}
SmoothQuant moves the quantization difficulty from activations to weights with a per-channel smoothing scale computed from the
maximum activation and weight magnitudes of that channel \citep{xiao2023smoothquant}. SVDQuant uses this closed-form rule, and we use it
as our initialization. OmniQuant instead learns the smoothing scales by gradient descent on a block-wise reconstruction loss
\citep{shao2024omniquant}, which needs training. \tl{Our method also needs no training, but makes} the scale of a
channel depend on the other channels of its group, since they share one quantization scale. Rotation methods take a different route and
spread outliers across channels with fixed \citep{ashkboos2024quarot}, learned \citep{liu2025spinquant}, block-wise
\citep{lin2024duquant} or Kronecker-structured \citep{bouquet2026kroquant} orthogonal transforms. They change the basis rather than the
scale of each channel, and they do not model that the channels of a group share one quantization scale.

\parag{Low-rank outlier absorption.}
SVDQuant reaches W4A4 by smoothing activation outliers into the weights and absorbing the hardest weight components with a
high-precision low-rank branch, which its Nunchaku engine fuses with the low-bit path \citep{li2024svdquant}. The smoothing scale decides
how the outliers are split between the activations and the weights, and therefore what the low-rank branch and the 4-bit residual have to
represent. We keep this pipeline, including the low-rank branch and the quantizer, and replace only its smoothing scale, so our models run
on the same engine at the same cost.

\section{Fixed-Point Smoothing for Group-Wise Quantization}
\label{sec:formulation}

We first introduce the setup and notation for smoothing under group-wise quantization (Sec.~\ref{sec:prelim}). We then write the expected squared output quantization error as a function of all smoothing scales within a group (Sec.~\ref{sec:setup}), and show that its stationarity conditions define a fixed-point equation over the smoothing scales (Sec.~\ref{sec:optimality}): the smoothing scales define which channels dominate the group maxima, which defines the quantization scales, which in turn defines what the smoothing scales should be. Finally, we \tl{refine the smoothing scales toward the fixed point} with a training-free iterative algorithm that alternates between identifying the dominant channels and updating all smoothing scales simultaneously (Sec.~\ref{sec:algorithm}).

\subsection{Preliminaries}
\label{sec:prelim}
\begin{figure}[t]
    \centering
    \includegraphics[width=\linewidth]{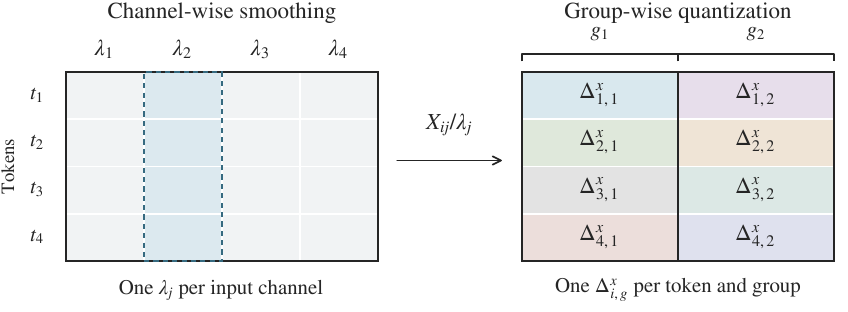}
    \par \vspace{-8pt}
    \caption{Channel-wise smoothing and group-wise activation quantization on input activation.
    Each smoothing scale $\lambda_j$ applies to one input channel across
    all tokens. Each token--group block shares a quantization scale
    $\Delta^x_{i,g}$, determined by its largest smoothed activation magnitude.}
    \label{fig:smoothing}
\end{figure}

Consider a linear layer with activations $X\in\mathbb{R}^{b\times m}$ 
and weights $W\in\mathbb{R}^{m\times n}$, where $b$ is the number of 
tokens and $m$ is the number of input channels. Smoothing introduces 
positive channel-wise scales $\lambda\in\mathbb{R}^{m}>0$ through
\begin{equation}
\widehat X=X\operatorname{diag}(\lambda)^{-1}, \qquad 
\widehat W=\operatorname{diag}(\lambda)W,
\label{eq:smoothing}
\end{equation}
which preserve the full-precision output $\widehat X\widehat W=XW$. 
Existing approaches determine $\lambda$ from the activation and weight 
statistics of each channel independently. In practice, however, low-bit 
quantizers partition the $m$ input channels into groups and share a 
single quantization scale across each group. For a group $g$ of input channels, the activation quantization scale varies per token $i$ and the weight quantization scale varies per channel $k$:

\begin{equation}
\Delta^x_{i,g}=\frac{1}{q_x}\max_{j\in g}\frac{|X_{ij}|}{\lambda_j}, 
\qquad \Delta^w_{g,k}=\frac{1}{q_w}\max_{j\in g}\lambda_j|W_{jk}|,
\label{eq:steps}
\end{equation}
where $q_x$ and $q_w$ denote the maximum integer quantization levels. 
Because each scale is set by the largest magnitude in the group, 
rescaling one channel affects the quantization scales of multiple token-group blocks (see \cref{fig:smoothing}).

\subsection{Expected Output Quantization Error}
\label{sec:setup}

Let $\mathcal Q(\cdot)$ denote group-wise quantization with the scales of Eq.~\ref{eq:steps}, and let $E^x=\mathcal Q(\widehat X)-\widehat X$ and $E^w=\mathcal Q(\widehat W)-\widehat W$ be the activation and weight rounding errors. Applying the quantized layer instead of the full-precision one introduces an output error that decomposes as
\begin{equation}
\mathcal Q(\widehat X)\,\mathcal Q(\widehat W)-XW = E^x\widehat W+\widehat X E^w+E^xE^w.
\label{eq:output-error}
\end{equation}
The first term is the activation error amplified by the weights, the second is the weight error amplified by the activations, and the third is a product of two small errors, which is negligible compared to the other two.

Our goal is to choose $\lambda$ to minimize this output quantization error. Since the rounding errors $E^x$ and $E^w$ depend on the actual input values, we follow the standard practice of treating them as random variables and minimizing the expected squared norm of the output error,
\begin{equation}
\mathcal E(\lambda) = \mathbb E\Big[\big\|\mathcal Q(\widehat X)\,\mathcal Q(\widehat W)-XW\big\|_F^2\Big],
\label{eq:error-def}
\end{equation}
where the expectation is over the rounding noise.

To make this expectation tractable, we adopt two standard approximations. First, we treat each rounding error as independent, zero-mean, and uniform within its quantization step, so an entry of $E^x$ at token $i$ in group $g$ has variance $(\Delta^x_{i,g})^2/12$, and an entry of $E^w$ at output channel $k$ in group $g$ has variance $(\Delta^w_{g,k})^2/12$\tlold{, which is} the variance of a uniform distribution on $[-\Delta/2, \Delta/2]$. Second, we neglect the term $E^xE^w$, which is second-order in the rounding errors and much smaller than the other two terms. Under these two approximations, the expectation in Eq.~\ref{eq:error-def} reduces to a sum of per-group contributions (\tl{Appendix~A}):

\begin{equation}
\mathcal E(\lambda)\approx\sum_g \mathcal E_g(\lambda), \qquad \mathcal E_g(\lambda)=\frac{1}{12}\left(A_g S_g^w + B_g S_g^x\right),
\label{eq:error}
\end{equation}
where
\begin{align}
A_g &= \frac{1}{q_x^2}\sum_i \max_{j\in g}\frac{X_{ij}^2}{\lambda_j^2}, & S_g^w &= \sum_{j\in g}\nu_j\lambda_j^2, \\
B_g &= \frac{1}{q_w^2}\sum_k \max_{j\in g}\lambda_j^2 W_{jk}^2, & S_g^x &= \sum_{j\in g}\frac{\mu_j}{\lambda_j^2},
\end{align}
with $\mu_j=\|X_{:j}\|_2^2$ and $\nu_j=\|W_{j:}\|_2^2$. The structure of $\mathcal E_g$ has a pleasing symmetry: the activation error term $A_g$\tlold{,} the total energy of the activation quantization steps\tlold{,} is weighted by $S_g^w$, the energy of the smoothed weights that it passes through; and symmetrically, the weight error term $B_g$ is weighted by $S_g^x$, the energy of the smoothed activations. Intuitively, a large quantization step hurts more when the operand it multiplies is also large.

Crucially, $A_g$ and $B_g$ both involve a max over $j \in g$, so $\mathcal E_g$ depends on all smoothing scales in the group simultaneously and not just the scale of the channel being optimized. This is the coupling that independent per-channel heuristics miss.

\subsection{\tl{Stationarity Conditions}}
\label{sec:optimality}

\tl{To minimize $\mathcal E(\lambda)$, we analyze its stationarity conditions.} Because the max operators in $A_g$ and $B_g$ make $\mathcal E_g$ piecewise smooth, we work within regions where the dominant channels are fixed and $\mathcal E_g$ is differentiable. For each token $i$ and output channel $k$, let $j_i^x$ and $j_k^w$ denote the channels that currently attain the maximum in Eq.~\ref{eq:steps}:
\begin{equation}
j_i^x=\arg\max_{j\in g}\frac{|X_{ij}|}{\lambda_j}, \qquad j_k^w=\arg\max_{j\in g}\lambda_j|W_{jk}|.
\label{eq:argmax}
\end{equation}
Let $T_j=\{i:j_i^x=j\}$ and $K_j=\{k:j_k^w=j\}$, and define
\begin{equation}
c_j=\sum_{i\in T_j}X_{ij}^2, \qquad d_j=\sum_{k\in K_j}W_{jk}^2.
\label{eq:setters}
\end{equation}
$c_j$ and $d_j$ measure the influence of channel $j$ on the group's quantization scales: a channel that dominates most tokens has a large $c_j$, while one that never sets the scale has $c_j=0$.

Within a given region, if the smoothing scales are \tl{a stationary point of} the quantization error, then every single channel must satisfy the following condition.

\noindent\textbf{Proposition 1 (Fixed-point stationarity).} \textit{Consider an open region of positive smoothing scales in which the channel attaining the maximum activation and weight quantization scale within each group is unique and fixed. Every stationary point of the expected output quantization error $\mathcal E(\lambda)$ in this region satisfies, for every channel $j$ of every group $g$,}
\begin{equation}
\boxed{\lambda_j^4=\frac{\mu_j B_g(\lambda)+c_j S_g^w(\lambda)/q_x^2}{\nu_j A_g(\lambda)+d_j S_g^x(\lambda)/q_w^2}.}
\label{eq:stationarity}
\end{equation}

\noindent\textit{Proof.} Within this region, $c_j$ and $d_j$ are constants, so $A_g$ and $B_g$ simplify to
\begin{equation}
A_g=\frac{1}{q_x^2}\sum_{j\in g}\frac{c_j}{\lambda_j^2}, \qquad B_g=\frac{1}{q_w^2}\sum_{j\in g}d_j\lambda_j^2.
\end{equation}
Since $\lambda_j$ appears only in $\mathcal E_g$, differentiating Eq.~\ref{eq:error} and setting the derivative to zero gives Eq.~\ref{eq:stationarity} (see \tl{Appendix~B}). \hfill$\square$

The condition in Eq.~\ref{eq:stationarity} says that the \tl{stationary} scale for channel $j$ depends not just on its own energy $\mu_j$ and $\nu_j$, but also on $c_j$ and $d_j$ (how often it dominates the group). The right-hand side of Eq.~\ref{eq:stationarity} still depends on $\lambda$ through $A_g$, $B_g$, $S_g^w$ and $S_g^x$. Thus, the stationarity condition becomes a fixed-point equation
$\boxed{\lambda^\star=F(\lambda^\star)}.
\label{eq:fixed_point}$

\subsection{Fixed-Point Smoothing Algorithm}
\label{sec:algorithm}

The fixed-point equation $\lambda^\star = F(\lambda^\star)$ suggests a natural iterative algorithm \tl{(Algorithm~\ref{alg:fixed-point})}: at each step, identify the dominant channels given the current $\lambda$, evaluate $F(\lambda)$, and update $\lambda$ toward it. \tl{Because the dominant channels can change between iterations, the iteration is not guaranteed to reach an exact fixed point. We therefore use it to refine the smoothing scales toward the fixed point and keep the best iterate (see Iterate selection below).} We initialize $\lambda$ from the per-channel heuristic $\lambda_j = \max_i|X_{ij}|^\alpha / \max_k|W_{jk}|^{1-\alpha}$, where the exponent $\alpha$ is searched per layer, as in \tl{SVDQuant~\cite{li2024svdquant}}. However, \tl{even from a random initialization, the iteration reaches} a smoothing scale with lower error than the heuristic (\tl{Appendix~E}), though initializing from the heuristic gives a better final result.

\begin{algorithm}[H] %
\caption{Fixed-point smoothing.}
\label{alg:fixed-point}
\begin{algorithmic}[1]
\Require layer weight $W$, calibration inputs $X$, initial smoothing scale $\lambda^{(0)}$\tl{, damping $\eta$, number of iterations $N$}
\State $\lambda \gets \lambda^{(0)}$
\For{$t = 1,\dots,N$}
  \State Find the scale-setting channels \tl{(Eq.~\ref{eq:argmax}) and $c_j, d_j$} (Eq.~\ref{eq:setters})
  \State Compute $F(\lambda)$ (Eq.~\ref{eq:stationarity})
  \State Update $\lambda \gets \lambda^{1-\eta} F(\lambda)^\eta$
\EndFor
\State \Return the best iterate on held-out prompts
\end{algorithmic}
\end{algorithm}

\parag{Damping.} After each update, the dominant channels can switch\tlold{, so} moving all the way to $F(\lambda)$ in one step can overshoot and cause the error to oscillate. We therefore update in the log domain with a damping factor $\eta \in (0, 1]$,
\begin{equation}
\lambda \gets \lambda^{1-\eta} F(\lambda)^\eta,
\end{equation}
so each step changes a smoothing scale by a factor rather than by an amount. In practice the iteration settles near a fixed point for $\eta \le 0.5$, whereas without damping ($\eta = 1$) the dominant channel switches for about half of the tokens and groups at every iteration and the error oscillates. The gain is stable for $\eta \in [0.1, 0.75]$, and we use $\eta = 0.5$, which \tl{settles} within a few iterations (\tl{Appendix~C}).

\parag{Integration with the low-rank branch.} Because SVDQuant quantizes only the residual $R = \widehat W - \mathrm{SVD}_r(\widehat W)$\tl{, where $r$ is the rank of the low-rank branch,} rather than \tl{$\widehat W$} directly, we compute the weight statistics on $R$: $\nu_j = \|R_{j:}\|_2^2 / \lambda_j^2$ and $d_j = \sum_{k \in K_j} R_{jk}^2 / \lambda_j^2$, where $K_j$ is defined by the largest entries of $R$.

\parag{Iterate selection.} Since $\mathcal E(\lambda)$ is an approximation of the true quantization error, we do not simply take the last iterate. Instead, for several candidate iterates we quantize the layer exactly as in deployment\tlold{,} including the low-rank branch\tlold{,} measure the output error on held-out prompts, and keep the best.

\section{Experiments}
\vspace{5pt}
\suppressfloats[t] %

\label{sec:settings}

\parag{Models.}
\tl{For text-to-image generation, we use PixArt-$\Sigma$~\cite{chen2024pixart} (20 steps, CFG 4.5), FLUX.1-schnell~\cite{flux2024} (4 steps, no CFG) and SANA-1.6B~\cite{xie2024sana} (20 steps, CFG 4.5) at $1024^2$. For text-to-video generation, we use Wan 2.1 T2V-1.3B~\cite{wan2025wan} ($832\times480$, 81 frames,
50 steps, CFG 5) and Open-Sora 1.0~\cite{opensora} ($512^2$, 16 frames, 100 steps, CFG 4) as in ViDiT-Q~\cite{zhao2024vidit}.}

\parag{Datasets and Metrics.}
\tl{Following SVDQuant~\cite{li2024svdquant}, we use 5,000 prompts each of MJHQ-30K~\cite{li2024playground} and sDCI~\cite{urbanek2024picture,li2024svdquant}. We report image quality with FID~\cite{heusel2017gans} against the benchmark images
(FID-GT), CLIP-IQA~\cite{wang2023exploring}, CLIP Score~\cite{hessel-etal-2021-clipscore} and ImageReward (IR)~\cite{xu2023imagereward},
and the similarity to full precision with FID against its outputs (FID-Orig), LPIPS~\cite{zhang2018unreasonable}, PSNR and
SSIM~\cite{wang2004image}, paired by prompt and seed. For video, we follow ViDiT-Q and report eight VBench~\cite{huang2023vbench}
dimensions on 251 prompts, together with LPIPS, SSIM, PSNR and FVD~\cite{unterthiner2018towards} against full precision.}

\parag{Baselines.}
\tl{Our main baseline is SVDQuant~\cite{li2024svdquant}, with a rank-$32$ 16-bit branch, GPTQ~\cite{frantar2023optq} on the residual and
W4A4 INT4 quantization in groups of 64 channels. Our method replaces only its smoothing scale, so memory and latency are unchanged. On
Open-Sora 1.0, we compare with ViDiT-Q~\cite{zhao2024vidit} (W4A8, mixed precision) and apply our smoothing scale on top of it, using its
released code.}

\parag{Implementation Details.}
\tl{We compute our smoothing scale on a subset of the 128 calibration prompts of SVDQuant, over all denoising steps and CFG branches,
using 75\% of the prompts for the update and 25\% for selection. On Open-Sora 1.0, we use the 10 calibration prompts and the 10
calibration steps of ViDiT-Q, with 8 prompts for the update and 2 for selection. We start from the baseline smoothing
scale, use $\eta=0.5$ (0.1 on Open-Sora), run 40 iterations and keep the best iterate. The one-time calibration cost is reported in
Appendix~F. All experiments run on NVIDIA H200 GPUs.}

\subsection{Text-to-Image Generation}
\begin{table}[t]
    \centering
    \caption{
        W4A4 INT4 results on MJHQ (5,000 samples),
        with rank $r=32$.
        \textbf{Bold} is the best quantized result.
        IQA: CLIP-IQA; CLIP: CLIP-Score;
        FID-O: FID against full-precision outputs.
    }
    \label{tab:mjhq-combined-n5000}

    \setlength{\tabcolsep}{2pt}
    \renewcommand{\arraystretch}{1.12}
    \scriptsize

    \resizebox{\columnwidth}{!}{%
    \begin{tabular}{@{}l*{8}{c}@{}}
        \toprule
        Method
        & IQA$\uparrow$
        & CLIP$\uparrow$
        & FID-GT$\downarrow$
        & IR$\uparrow$
        & FID-O$\downarrow$
        & LPIPS$\downarrow$
        & PSNR$\uparrow$
        & SSIM$\uparrow$ \\
        \midrule

        \multicolumn{9}{c}{\textbf{PixArt-$\Sigma$} (20 steps)} \\
        \midrule
        FP16
        & .943 & 26.80 & 16.58 & .952
        & -- & -- & -- & -- \\
        SVDQuant
        & .926 & 26.57 & 18.84 & .879
        & 15.78 & .322 & 17.56 & .653 \\
        \textbf{Ours}
        & \textbf{.931} & \textbf{26.60}
        & \textbf{18.02} & \textbf{.892}
        & \textbf{14.10} & \textbf{.306}
        & \textbf{17.84} & \textbf{.663} \\
        \midrule

        \multicolumn{9}{c}{\textbf{FLUX.1-schnell} (4 steps)} \\
        \midrule
        BF16
        & .937 & 26.65 & 19.28 & .963
        & -- & -- & -- & -- \\
        SVDQuant
        & .936 & 26.44 & 18.42 & .946
        & 7.04 & .252 & 18.42 & .729 \\
        \textbf{Ours}
        & \textbf{.937} & \textbf{26.46}
        & \textbf{18.30} & \textbf{.953}
        & \textbf{6.86} & \textbf{.245}
        & \textbf{18.58} & \textbf{.734} \\
        \midrule

        \multicolumn{9}{c}{\textbf{SANA-1.6B} (20 steps)} \\
        \midrule
        BF16
        & .940 & 27.28 & 15.95 & 1.098
        & -- & -- & -- & -- \\
        SVDQuant
        & \textbf{.934} & \textbf{27.26}
        & \textbf{16.03} & \textbf{1.078}
        & 6.79 & .201 & 18.68 & .696 \\
        \textbf{Ours}
        & \textbf{.934} & \textbf{27.26}
        & \textbf{16.03} & 1.077
        & \textbf{6.63} & \textbf{.198}
        & \textbf{18.70} & \textbf{.699} \\
        \bottomrule
    \end{tabular}%
    }
\end{table}

\begin{table}[t]
    \centering
    \caption{
        W4A4 INT4 results on sDCI (5,000 samples),
        with rank $r=32$.
        \textbf{Bold} is the best quantized result.
        IQA: CLIP-IQA; CLIP: CLIP-Score;
        FID-O: FID against full-precision outputs.
    }
    \label{tab:sdci-combined-n5000}

    \setlength{\tabcolsep}{2pt}
    \renewcommand{\arraystretch}{1.12}
    \scriptsize

    \resizebox{\columnwidth}{!}{%
    \begin{tabular}{@{}l*{8}{c}@{}}
        \toprule
        Method
        & IQA$\uparrow$
        & CLIP$\uparrow$
        & FID-GT$\downarrow$
        & IR$\uparrow$
        & FID-O$\downarrow$
        & LPIPS$\downarrow$
        & PSNR$\uparrow$
        & SSIM$\uparrow$ \\
        \midrule

        \multicolumn{9}{c}{\textbf{PixArt-$\Sigma$} (20 steps)} \\
        \midrule
        FP16
        & .967 & 26.14 & 24.78 & .978
        & -- & -- & -- & -- \\
        SVDQuant
        & .948 & \textbf{26.09} & 25.83 & .936
        & 15.71 & .344 & 16.55 & .580 \\
        \textbf{Ours}
        & \textbf{.949} & \textbf{26.09}
        & \textbf{24.99} & \textbf{.941}
        & \textbf{13.74} & \textbf{.329}
        & \textbf{16.68} & \textbf{.590} \\
        \midrule

        \multicolumn{9}{c}{\textbf{FLUX.1-schnell} (4 steps)} \\
        \midrule
        BF16
        & .930 & 26.22 & 20.85 & .984
        & -- & -- & -- & -- \\
        SVDQuant
        & .930 & \textbf{26.15} & 20.14 & .979
        & 6.67 & .259 & 17.32 & .687 \\
        \textbf{Ours}
        & \textbf{.931} & \textbf{26.15}
        & \textbf{20.02} & \textbf{.987}
        & \textbf{6.47} & \textbf{.251}
        & \textbf{17.45} & \textbf{.693} \\
        \midrule

        \multicolumn{9}{c}{\textbf{SANA-1.6B} (20 steps)} \\
        \midrule
        BF16
        & .967 & 26.69 & 22.89 & 1.065
        & -- & -- & -- & -- \\
        SVDQuant
        & .962 & 26.67 & \textbf{21.62} & 1.053
        & 6.66 & .220 & 17.10 & .635 \\
        \textbf{Ours}
        & \textbf{.963} & \textbf{26.72}
        & 21.69 & \textbf{1.058}
        & \textbf{6.51} & \textbf{.214}
        & \textbf{17.24} & \textbf{.642} \\
        \bottomrule
    \end{tabular}%
    }
\end{table}

\begin{table}[!htp]
    \centering
    \caption{
        Text-to-video results: VBench (\%) and similarity to
        full precision (FP).
        Wan 2.1 T2V-1.3B: $832\times480$, 81 frames,
        50 steps, W4A4.
        Open-Sora 1.0: $512\times512$, 16 frames,
        100 steps, W4A8.
        \textbf{Bold}: best quantized result per model.
    }
    \label{tab:t2v-vbench}

    \setlength{\tabcolsep}{2.5pt}
    \renewcommand{\arraystretch}{1.12}
    \normalsize

    \resizebox{\columnwidth}{!}{%
\begin{tabular}{@{}l|ccc|ccc@{}}
    \toprule
    \multicolumn{1}{@{}l}{}
    & \multicolumn{3}{c|}{\textbf{Wan 2.1}}
    & \multicolumn{3}{c@{}}{\textbf{Open-Sora 1.0}} \\
    \cmidrule(lr){2-4}\cmidrule(lr){5-7}
    \textbf{Metric}
    & BF16 & \makecell{\small{SVDQuant}} & \textbf{Ours}
    & FP16 & \makecell{\small{ViDiT-Q}} & \textbf{Ours} \\
        \midrule

        \multicolumn{7}{l}{\textit{VBench (\%)}} \\
        Image qual. $\uparrow$
        & 65.13 & \textbf{64.28} & 63.60
        & 63.81 & 58.63 & \textbf{60.62} \\

        Aesthetic $\uparrow$
        & 60.96 & 55.00 & \textbf{55.84}
        & 58.36 & 53.49 & \textbf{54.45} \\

        Motion smooth. $\uparrow$
        & 97.27 & 96.80 & \textbf{97.07}
        & 95.88 & 94.98 & \textbf{95.40} \\

        Dynamic $\uparrow$
        & 66.67 & 55.56 & \textbf{56.94}
        & 56.94 & 41.67 & \textbf{45.83} \\

        BG consist. $\uparrow$
        & 95.57 & 94.15 & \textbf{94.62}
        & 96.02 & \textbf{95.62} & 95.48 \\

        Subj. consist. $\uparrow$
        & 92.38 & 91.21 & \textbf{91.69}
        & 91.33 & 87.31 & \textbf{89.04} \\

        Scene $\uparrow$
        & 30.01 & 20.42 & \textbf{25.65}
        & 47.75 & 28.56 & \textbf{39.24} \\

        Overall consist. $\uparrow$
        & 24.90 & \textbf{24.37} & 24.23
        & 26.37 & 23.44 & \textbf{25.55} \\

        \midrule
        \multicolumn{7}{l}{\textit{Similarity to Full Precision}} \\
        LPIPS $\downarrow$
        & -- & 0.400 & \textbf{0.374}
        & -- & 0.516 & \textbf{0.450} \\

        SSIM $\uparrow$
        & -- & 0.557 & \textbf{0.581}
        & -- & 0.524 & \textbf{0.566} \\

        PSNR $\uparrow$
        & -- & 16.45 & \textbf{16.54}
        & -- & 15.55 & \textbf{16.52} \\

        FVD $\downarrow$
        & -- & 638.2 & \textbf{535.9}
        & -- & 556.9 & \textbf{429.9} \\
        \bottomrule
    \end{tabular}%
    }
\end{table}
\providecommand{\qualroot}{saved_figures}
\providecommand{\qualhead}[1]{{\small #1}}
\providecommand{\qualprompt}[1]{{\scriptsize\itshape ``#1''}}
\providecommand{\qualframe}[1]{{\tiny #1}}
\providecommand{\qualmethod}[2]{\rotatebox{90}{\makebox[#2\linewidth][c]{\scriptsize #1}}}

\begin{figure*}[t]
  \centering
  \setlength{\tabcolsep}{0.5pt}\renewcommand{\arraystretch}{0.4}
  \begin{tabular}{@{}ccccc@{\hspace{6pt}}ccccc@{}}
    & \multicolumn{4}{c}{\makebox[0pt]{\qualhead{Wan 2.1 T2V-1.3B (W4A4, vs.\ SVDQuant~\cite{li2024svdquant})}}} & & \multicolumn{4}{c}{\makebox[0pt]{\qualhead{Open-Sora 1.0 (W4A8, vs.\ ViDiT-Q~\cite{zhao2024vidit})}}} \\[4pt]
    & \qualframe{frame 1} & \qualframe{frame 28} & \qualframe{frame 54} & \qualframe{frame 81} & & \qualframe{frame 1} & \qualframe{frame 6} & \qualframe{frame 11} & \qualframe{frame 16} \\
    \qualmethod{Full prec.}{0.0860} & \includegraphics[width=0.1490\linewidth]{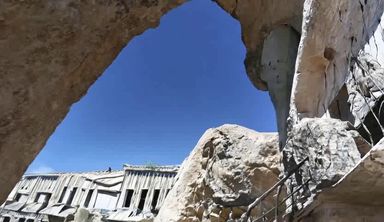} & \includegraphics[width=0.1490\linewidth]{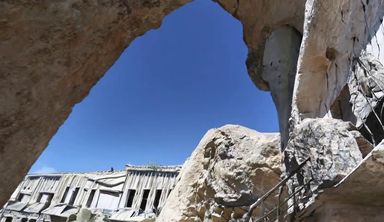} & \includegraphics[width=0.1490\linewidth]{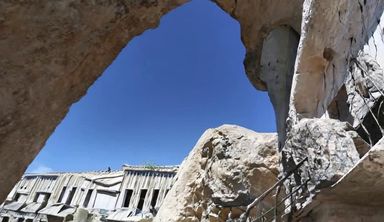} & \includegraphics[width=0.1490\linewidth]{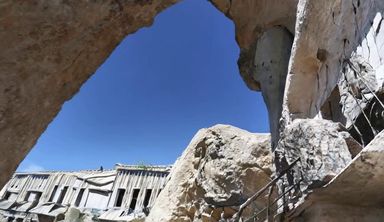} & \qualmethod{Full prec.}{0.0860} & \includegraphics[width=0.0860\linewidth]{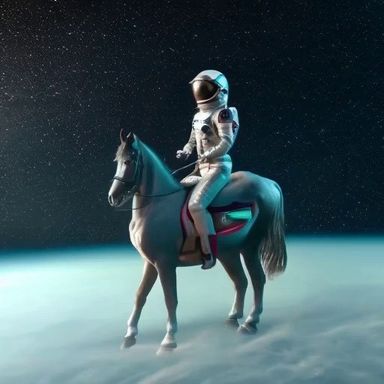} & \includegraphics[width=0.0860\linewidth]{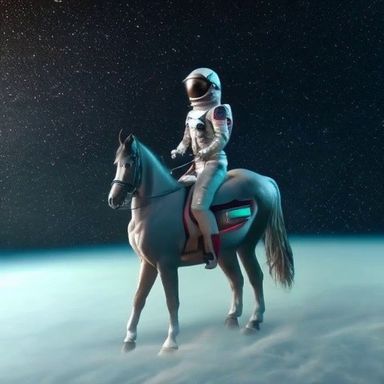} & \includegraphics[width=0.0860\linewidth]{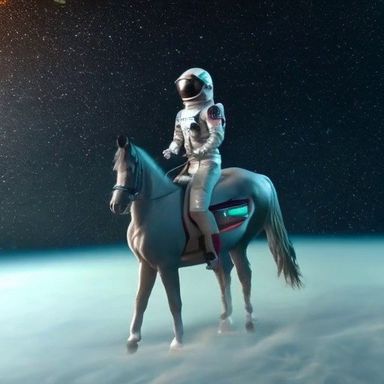} & \includegraphics[width=0.0860\linewidth]{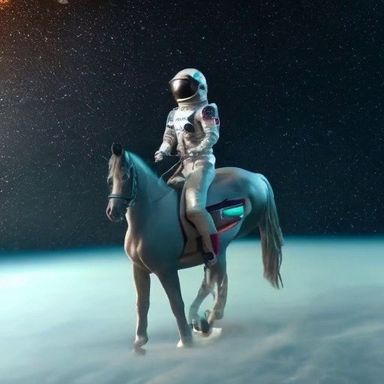} \\
    \qualmethod{SVDQuant}{0.0860} & \includegraphics[width=0.1490\linewidth]{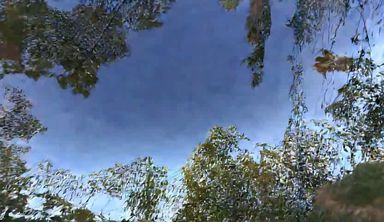} & \includegraphics[width=0.1490\linewidth]{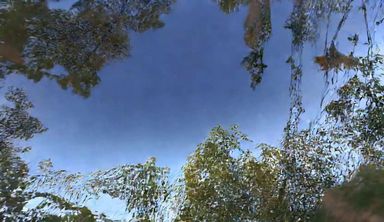} & \includegraphics[width=0.1490\linewidth]{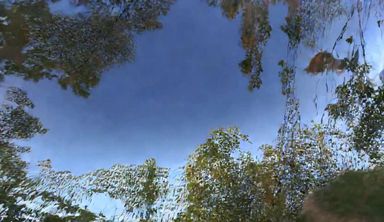} & \includegraphics[width=0.1490\linewidth]{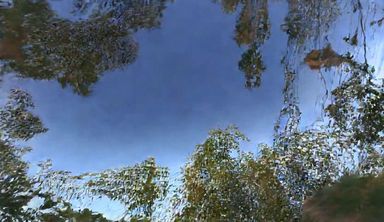} & \qualmethod{ViDiT-Q}{0.0860} & \includegraphics[width=0.0860\linewidth]{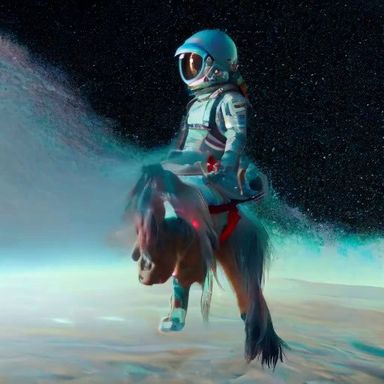} & \includegraphics[width=0.0860\linewidth]{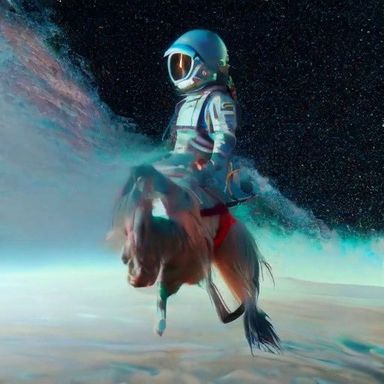} & \includegraphics[width=0.0860\linewidth]{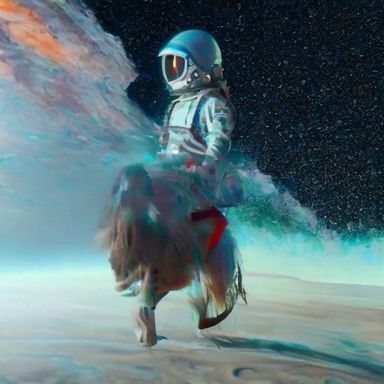} & \includegraphics[width=0.0860\linewidth]{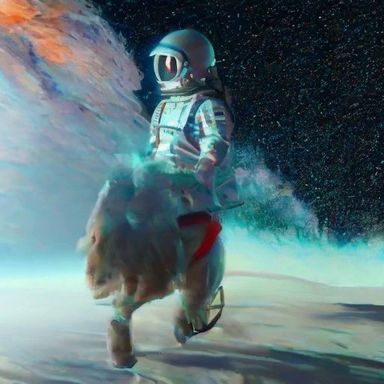} \\
    \qualmethod{\textbf{Ours}}{0.0860} & \includegraphics[width=0.1490\linewidth]{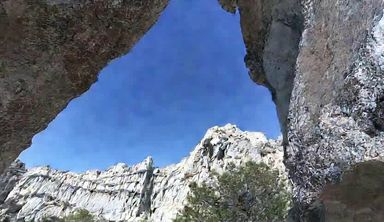} & \includegraphics[width=0.1490\linewidth]{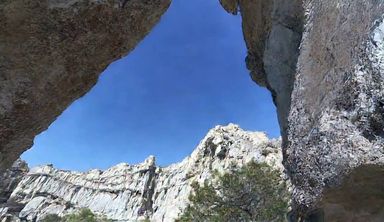} & \includegraphics[width=0.1490\linewidth]{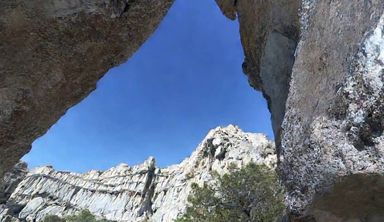} & \includegraphics[width=0.1490\linewidth]{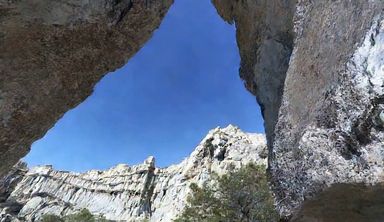} & \qualmethod{\textbf{Ours}}{0.0860} & \includegraphics[width=0.0860\linewidth]{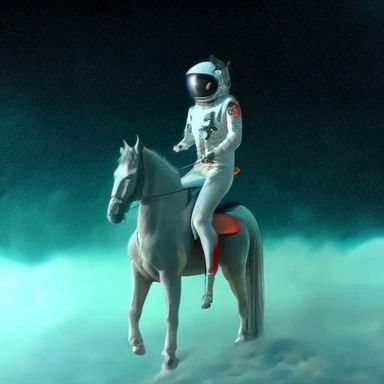} & \includegraphics[width=0.0860\linewidth]{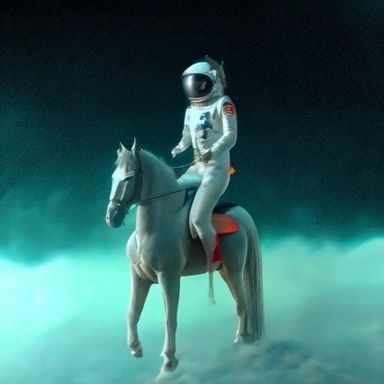} & \includegraphics[width=0.0860\linewidth]{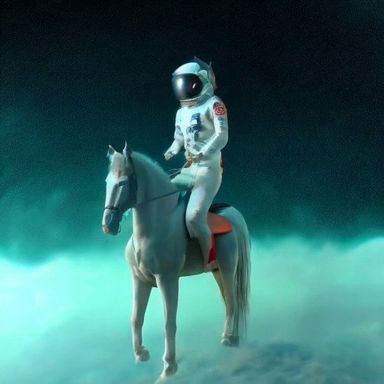} & \includegraphics[width=0.0860\linewidth]{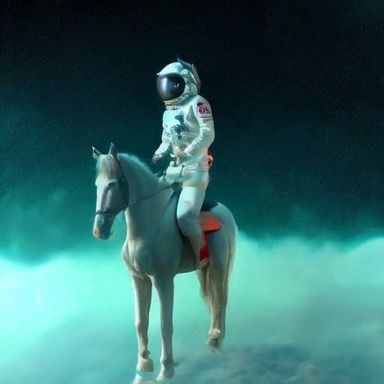} \\
  \end{tabular}
  \caption{\tlold{\textbf{Qualitative comparison on text-to-video generation.} The left half shows Wan 2.1 T2V-1.3B ($832\times480$, 81 frames), W4A4,
  ours vs.\ SVDQuant~\cite{li2024svdquant}, and the right half shows Open-Sora 1.0 ($512\times512$, 16 frames), W4A8, our smoothing scale applied on top of
  ViDiT-Q~\cite{zhao2024vidit} vs.\ ViDiT-Q. The same frames are shown for every method. \tl{The prompts are \textit{``arch''} (left) and \textit{``An astronaut is riding a horse in the space in a photorealistic style.''} (right).}}}
  \label{fig:qual-video}
\end{figure*}

\label{sec:t2i}

\cref{tab:mjhq-combined-n5000} and \cref{tab:sdci-combined-n5000} compare our method with SVDQuant on MJHQ and sDCI, respectively.

\parag{PixArt-$\Sigma$.}
Our method outperforms SVDQuant on all eight metrics of MJHQ. It improves ImageReward from 0.879 to 0.892 and FID-GT from 18.84 to 18.02, and it brings
the quantized model closer to the full-precision one, reducing FID-Orig from 15.78 to 14.10 and LPIPS from 0.322 to 0.306. On sDCI, it improves FID-GT
from 25.83 to 24.99, ImageReward from 0.936 to 0.941 and FID-Orig from 15.71 to 13.74.
\tlold{Also, the first row of \cref{fig:teaser-qual}
shows that the faces of the main subjects is distorted in SVDQuant, while our images stay close to the full-precision ones.}

\parag{FLUX.1-schnell.}
Our method is better than or equal to SVDQuant on every metric of both benchmarks. Notably, it improves ImageReward from 0.946 to 0.953 on MJHQ and from 0.979
to 0.987 on sDCI, and it reduces FID-Orig from 7.04 to 6.86 and from 6.67 to 6.47,
respectively. FID-GT of both quantized FLUX.1-schnell models is lower than that of the full-precision model on both benchmarks, so we read FID-GT together with FID-Orig, which measures the deviation from the full-precision outputs directly. \tlold{Likewise, in the second row of \cref{fig:teaser-qual},
SVDQuant loses the main subject, while our method keeps it, consistent with its higher ImageReward and lower FID-Orig.}

\parag{SANA-1.6B.}
\tlold{SVDQuant is already close to full precision on SANA-1.6B (FID-GT 16.03 against 15.95 on MJHQ). On MJHQ, our method matches it on
CLIP-IQA, CLIP Score and FID-GT and follows the full-precision model more closely on all four similarity metrics (\eg, FID-Orig from 6.79
to 6.63 and LPIPS from 0.201 to 0.198). On sDCI, it is best on seven of the eight metrics, improving ImageReward from 1.053 to 1.058 and
FID-Orig from 6.66 to 6.51. Plus, the third row of \cref{fig:teaser-qual} shows that SVDQuant distorts the subject and the text, while our
images stay closer to full precision, in line with our better similarity metrics.}

\subsection{Text-to-Video Generation}

\cref{tab:t2v-vbench} reports the VBench scores and the similarity to the full-precision videos.

\parag{Wan 2.1.}
On Wan 2.1 T2V-1.3B, our method outperforms SVDQuant on six of the eight dimensions. It improves scene from 20.42 to 25.65, aesthetic quality
from 55.00 to 55.84, background consistency from 94.15 to 94.62 and subject consistency from 91.21 to 91.69.
Our method also follows the full-precision model more closely on T2V-1.3B, improving LPIPS from 0.400 to 0.374, SSIM from 0.557 to 0.581,
PSNR from 16.45 to 16.54 and FVD from 638.2 to 535.9. In \cref{fig:qual-video}, SVDQuant loses the arch and replaces it with smeared foliage, while our method keeps the arch.

\parag{Open-Sora 1.0.}
Our smoothing scale also works with a different quantizer. Applied on top of ViDiT-Q (W4A8), it improves seven of the eight VBench
dimensions (\eg, imaging quality from 58.63 to 60.62 and scene from 28.56 to 39.24), and brings the videos closer to full precision, with
LPIPS from 0.516 to 0.450 and FVD from 556.9 to 429.9. In \cref{fig:qual-video}, ViDiT-Q adds color streaks and distorts the horse and
the rider, while ours keeps the full-precision layout.

\subsection{Understanding Fixed-Point Smoothing Scales}
\label{sec:understanding}
\providecommand{\qualroot}{saved_figures}
\begin{figure}[t]
  \centering
  \providecommand{\tgpanel}[4]{\begin{minipage}[b]{#1}\hspace*{#2}\parbox[b]{\dimexpr#1-#2-0.04in\relax}{\raggedright\scriptsize #3}\par\vspace{1pt}\noindent\includegraphics{\qualroot/analysis/toy_group/#4.pdf}\end{minipage}}
    \tgpanel{3.28in}{0.27in}{(a) Before smoothing}{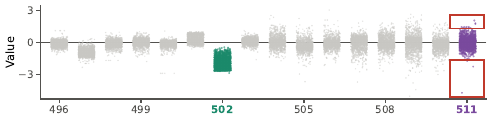}\par\vspace{3pt}
    \tgpanel{1.67in}{0.27in}{(b) After smoothing - SVDQuant}{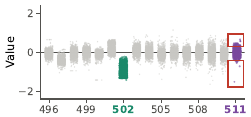}\hfill
    \tgpanel{1.55in}{0.15in}{(c) After smoothing - Ours}{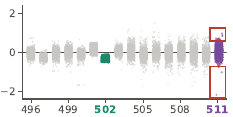}\par\vspace{3pt}
    \tgpanel{3.28in}{0.27in}{(d) Per-channel smoothing scales}{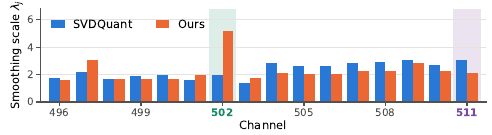}
\par\vspace{-10pt}
  \caption{\textbf{Smoothing in one quantization group.}
PixArt-$\Sigma$, block 22 self-attention output, channels 448--511.
(a) Original activations; (b, c) smoothed activations; %
(d) smoothing scales.
Green: dominant channel 502; purple: spiky channel 511. Red boxes mark outlier tokens. Each dot is one token; only the last 16 channels are shown. Our method shrinks the green channels more aggressively than SVDQuant.
}
  \label{fig:toy-group}
\end{figure}

\cref{fig:toy-group} shows why per-channel maxima alone are insufficient for choosing smoothing scales. SVDQuant strongly shrinks the purple channel because of its rare outliers, while the green channel still determines the shared quantization scale on 85\% of tokens. Our method increases the green channel's smoothing scale from 1.95 to 5.16, substantially reducing its magnitudes and refining the shared quantization step for other channels. This increases the green channel's own activation rounding error but reduces the mean error of the other 63 channels by 71\%, lowering the total group error by 68\% (\cref{tab:group-error}). Preserving more values in the purple channel is one consequence of this broader trade-off: accepting greater error in one dominant channel improves precision across the group.

\begin{table}[t]
  \centering
  \caption{Activation rounding error for the full 64-channel group
  in ~\cref{fig:toy-group}, evaluated over 4,058 tokens and mapped back to the original activation scale. ``Others'' is the mean per-channel
  MSE over the remaining 63 channels; group SSE is the sum of
  squared errors over all tokens and channels.}
  \label{tab:group-error}
  \setlength{\tabcolsep}{3pt}
  \small
  \begin{tabular}{lccccc}
    \toprule
    Method & $\lambda_{502}$ & Ch.~502 & Others & Group & Scale set \\
           &                 & MSE     & MSE    & SSE   & by ch.~502 \\
    \midrule
    SVDQuant & 1.95 & $6.3{\times}10^{-4}$ & $7.3{\times}10^{-3}$ & 1868 & 85\% \\
    Ours     & 5.16 & $1.32{\times}10^{-2}$ & $2.1{\times}10^{-3}$ & 595  & 15\% \\
    \bottomrule
  \end{tabular}
\end{table}

\begin{figure}[t]
  \centering
  \includegraphics[width=\linewidth]{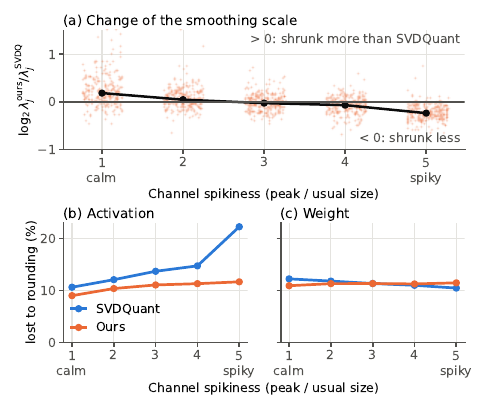}
  \par \vspace{-15pt}
  \caption{\tlold{\textbf{How our method changes the smoothing scale of SVDQuant} in the layer of \cref{fig:toy-group}, on held-out
  prompts. Channels are split into five bins by spikiness (maximum over root mean square)\tl{, with ranges 1.3--3.9, 3.9--5.0, 5.0--5.9, 5.9--7.6 and 7.6--14 from bin 1 (calm) to bin 5 (spiky)}. (a) Change of the smoothing scale per
  channel and median per bin. (b, c) \tl{Relative 4-bit rounding error of the activation and weight of each channel}, median per bin. Our method shrinks calm channels more and spiky channels less, lowering the activation loss in every bin
  (22.3\% to 11.7\% on the spikiest) while the weight loss stays near 11\%.}}
  \label{fig:why-fixedpoint}
\end{figure}

\parag{How our method changes the smoothing scale.}
\cref{fig:why-fixedpoint} compares our smoothing scale with that of SVDQuant in the layer of \cref{fig:toy-group}, with the
channels grouped by spikiness. We measure the spikiness of a channel as the ratio between its largest absolute value
and its root mean square over all tokens. A spiky channel has a high ratio, since it is small on most tokens
and very large on a few. A calm channel has a low ratio, since its values have a similar size on all tokens.

SVDQuant sets the smoothing scale from the maximum of each channel. Thus, spiky channels are shrunk too much, become small on the
grid shared by their group, and lose much of their activation to rounding (22.3\%, against 10.6\% for calm channels,
\cref{fig:why-fixedpoint}b). Our method shrinks calm channels more and spiky channels less (\cref{fig:why-fixedpoint}a). This halves the rounding loss of the
spiky channels to 11.7\%, while the weight rounding loss stays at about 11\% (\cref{fig:why-fixedpoint}c), and lowers the output error of
the layer by \tl{49\%}. The same trend holds across the layers.

\providecommand{\qualroot}{saved_figures}

\subsection{Ablation Studies and Analyses}
We conduct an ablation study to analyze whether a different closed-form statistic can replace our group-aware smoothing scale, and how a different damping factor can impact the refined smoothing scale.
\parag{Different statistic smoothing.} SVDQuant computes the smoothing scale from the maximum of every channel. A natural alternative is a statistic that is less
dominated by a few tokens and timesteps. We therefore replace the maxima by the activation / weight statistics
RMS / RMS and
mean$|{\cdot}|$ / mean$|{\cdot}|$, keep all other steps as in SVDQuant. As shown in \cref{tab:ablation-statistic}, these alternatives improve over the maximum, but no single statistic is best across metrics and benchmarks. Our method is best on
all metrics and reduces FID-Orig further to 14.10 on MJHQ and 13.74 on sDCI. This indicates that the remaining error is not a
matter of the statistic, because every closed-form rule sets the channel's smoothing scale alone, whereas the
activation and weight quantization scales are shared by each group of 64 channels, which our smoothing scale takes into account.

\begin{table}[t]
    \centering
    \caption{\tlold{\textbf{Smoothing-scale ablation} on PixArt-$\Sigma$ (W4A4, rank-$32$ branch, GPTQ; 5,000 prompts per benchmark).
    \textbf{Bold} and \underline{underlined} are the best and second-best quantized results.}}
    \label{tab:ablation-statistic}
    \setlength{\tabcolsep}{3.5pt}
    \renewcommand{\arraystretch}{1.05}
    \resizebox{\linewidth}{!}{%
    \begin{tabular}{@{}llccccc@{}}
        \toprule
        & \textbf{Smoothing scale} & \textbf{FID-GT}$\downarrow$ & \textbf{FID-Orig}$\downarrow$ & \textbf{LPIPS}$\downarrow$ & \textbf{PSNR}$\uparrow$ & \textbf{SSIM}$\uparrow$ \\
        \midrule
        \multirow{5}{*}{\rotatebox{90}{\textbf{MJHQ}}}
        & FP16 & 16.58 & -- & -- & -- & -- \\
        & Max / max (SVDQuant) & 18.84 & 15.78 & 0.322 & 17.56 & 0.653 \\
        & RMS / RMS & 18.52 & 14.72 & \underline{0.310} & \underline{17.76} & \underline{0.661} \\
        & Mean$|{\cdot}|$ / mean$|{\cdot}|$ & \underline{18.27} & \underline{14.60} & 0.311 & 17.73 & 0.659 \\
        & \cellcolor{gray!8}\textbf{Ours} & \cellcolor{gray!8}\textbf{18.02} & \cellcolor{gray!8}\textbf{14.10} & \cellcolor{gray!8}\textbf{0.306} & \cellcolor{gray!8}\textbf{17.84} & \cellcolor{gray!8}\textbf{0.663} \\
        \midrule
        \multirow{5}{*}{\rotatebox{90}{\textbf{sDCI}}}
        & FP16 & 24.78 & -- & -- & -- & -- \\
        & Max / max (SVDQuant) & 25.83 & 15.71 & 0.344 & 16.55 & 0.580 \\
        & RMS / RMS & \underline{25.23} & 14.39 & \underline{0.334} & \underline{16.59} & \underline{0.587} \\
        & Mean$|{\cdot}|$ / mean$|{\cdot}|$ & 25.37 & \underline{14.28} & 0.338 & 16.57 & 0.585 \\
        & \cellcolor{gray!8}\textbf{Ours} & \cellcolor{gray!8}\textbf{24.99} & \cellcolor{gray!8}\textbf{13.74} & \cellcolor{gray!8}\textbf{0.329} & \cellcolor{gray!8}\textbf{16.68} & \cellcolor{gray!8}\textbf{0.590} \\
        \bottomrule
    \end{tabular}}
\end{table}

\begin{table}[t]
\centering
\caption{\textbf{Damping factor} $\eta$ on 24 layers of PixArt-$\Sigma$. Switched: tokens whose dominant channel still changes
at iteration 40. $\Delta$Error: output error relative to SVDQuant (\%).}
\label{tab:eta-main}
\small
\setlength{\tabcolsep}{6pt}
\begin{tabular}{cccc}
\toprule
\tlold{$\eta$} & \tlold{Switched} & \tlold{$\Delta$Error, iter.~3} & \tlold{$\Delta$Error, best} \\
\midrule
\tlold{0.1}  & \tl{0.1\%}  & \tl{$-11.5$} & \tlold{$\mathbf{-18.2}$} \\
\tlold{0.25} & \tlold{0.3\%}  & \tl{$-16.5$} & \tlold{$\mathbf{-18.2}$} \\
\tlold{0.5}  & \tlold{1.7\%}  & \tlold{$\mathbf{-17.1}$} & \tlold{$-17.8$} \\
\tlold{0.75} & \tlold{10.0\%} & \tlold{$-16.3$} & \tl{$-17.2$} \\
\tlold{1}    & \tlold{48.3\%} & \tlold{$-12.3$} & \tlold{$-16.0$} \\
\bottomrule
\end{tabular}
\end{table}

\parag{Damping factor.} We run the iteration with $\eta\in\{0.1,0.25,0.5,0.75,1\}$ on 24 layers of PixArt-$\Sigma$ (blocks 0, 9,
18 and 27) and measure the output error on held-out prompts (\cref{tab:eta-main}; details in Appendix~C). Without damping
($\eta=1$), the dominant channel of about half of the tokens changes at every iteration, the output error alternates between
consecutive iterates, and the error reduction drops to 16.0\%. With $\eta\le0.75$, at most 10\% of the tokens still switch at
iteration 40, and the iteration reduces the error by \tl{17.2--18.2\%}. Smaller $\eta$ needs more iterations, and $\eta=0.5$ already reaches
17.1\% after 3 iterations, so we use $\eta=0.5$.

\section{Conclusion}
\label{sec:conclusion}
\tlold{Under group-wise quantization, the smoothing scale of a channel depends on the smoothing scales of the other channels in its group,
because they share one quantization scale. We turn this dependency into a fixed-point condition and \tl{refine the smoothing scales toward it} with a training-free
iteration that changes only the smoothing scale. Prior smoothing methods shrink each channel by its own peak magnitude. Our analysis
shows that what matters is how often a channel sets the shared scale of its group, so a channel that is large on most tokens should be
shrunk more and a channel with rare peaks less. Since the condition only depends on which channels share a quantization scale, it can
be applied to other quantizers with group-wise scales at no inference cost, and it suggests that smoothing should be designed for
quantization groups rather than for single channels.}

{
    \small
    \bibliographystyle{plain}
    \bibliography{quantize}
}

\clearpage

\onecolumn
\appendix
\begin{center}
{\Large\textbf{\thetitle}\\[0.5em]Supplementary Material}\\[0.6em]
\end{center}

\setcounter{figure}{0}
\setcounter{table}{0}
\setcounter{equation}{0}
\setcounter{algorithm}{0}
\renewcommand{\thefigure}{S\arabic{figure}}
\renewcommand{\thetable}{S\arabic{table}}
\renewcommand{\theequation}{S\arabic{equation}}
\renewcommand{\thealgorithm}{S\arabic{algorithm}}
\renewcommand{\theHfigure}{S\arabic{figure}}
\renewcommand{\theHtable}{S\arabic{table}}
\renewcommand{\theHequation}{S\arabic{equation}}
\providecommand{\theHalgorithm}{}
\renewcommand{\theHalgorithm}{S\arabic{algorithm}}

\appendix

\startcontents[appendices]
\section*{Appendix Catalogue}
\printcontents[appendices]{}{1}{%
  \titlecontents{section}[1.8em]{\vspace{5pt}\bfseries}{\contentslabel{1.8em}}{}{\titlerule*[0.5pc]{.}\contentspage}%
}

\section{Derivation of the output error}
\label{sec:error-derivation}
We derive Eq.~5 of the main paper from the definition in its Eq.~4 and the decomposition in its Eq.~3. Write $g(j)$ for the group of input channel $j$. By the noise model,
the entries of $E^x$ and $E^w$ are zero-mean, mutually independent, independent of $\widehat X$ and $\widehat W$, and
\begin{align*}
\mathbb E\big[(E^x_{ij})^2\big]&{}=\tfrac{1}{12}\big(\Delta^x_{i,g(j)}\big)^2,\\
\mathbb E\big[(E^w_{jk})^2\big]&{}=\tfrac{1}{12}\big(\Delta^w_{g(j),k}\big)^2.
\end{align*}
Write the three terms of Eq.~3 in the main paper as $P=E^x\widehat W$, $Q=\widehat XE^w$ and $C=E^xE^w$.
Expanding the squared norm of their sum gives three squared norms and three cross terms,
\begin{align*}
\mathcal E(\lambda)={}&\mathbb E\|P\|_F^2+\mathbb E\|Q\|_F^2+\mathbb E\|C\|_F^2\\
&{}+2\,\mathbb E\langle P,Q\rangle+2\,\mathbb E\langle P,C\rangle+2\,\mathbb E\langle Q,C\rangle,
\end{align*}
where $\langle\cdot,\cdot\rangle$ is the Frobenius inner product.

The three cross terms vanish exactly, because every summand of a cross term contains a rounding error to the first power,
which has zero mean and is independent of the other factors. For example,
\begin{equation*}
\mathbb E\langle P,Q\rangle
=\sum_{i,k}\sum_{j,j'}\widehat W_{jk}\widehat X_{ij'}\,
\mathbb E\big[E^x_{ij}\big]\,\mathbb E\big[E^w_{j'k}\big]=0,
\end{equation*}
and in the same way $\mathbb E\langle P,C\rangle$ contains $E^w$ once and $\mathbb E\langle Q,C\rangle$ contains $E^x$ once, so both are zero.

The only term we neglect is $\mathbb E\|C\|_F^2$. Since $C=E^xE^w$ is a product of two rounding errors, it is
much smaller than $P$ and $Q$, each of which contains only one rounding error multiplied by a full-precision operand.
Hence
\begin{equation*}
\mathcal E(\lambda)\approx\mathbb E\|P\|_F^2+\mathbb E\|Q\|_F^2.
\end{equation*}
For the activation term $\mathbb E\|P\|_F^2$, $(E^x\widehat W)_{ik}=\sum_jE^x_{ij}\widehat W_{jk}$ is a sum of independent zero-mean terms, so
\begin{align*}
\mathbb E\big\|E^x\widehat W\big\|_F^2
&{}=\frac{1}{12}\sum_{i,k}\sum_j\big(\Delta^x_{i,g(j)}\big)^2\lambda_j^2W_{jk}^2\\
&{}=\frac{1}{12}\sum_g\Big(\sum_i\big(\Delta^x_{i,g}\big)^2\Big)
\Big(\sum_{j\in g}\lambda_j^2\nu_j\Big)\\
&{}=\frac{1}{12}\sum_gA_gS^w_g,
\end{align*}
using $\widehat W_{jk}=\lambda_jW_{jk}$ and $\nu_j=\sum_kW_{jk}^2$. In the same way, with $\widehat X_{ij}=X_{ij}/\lambda_j$ and $\mu_j=\sum_iX_{ij}^2$,
\begin{align*}
\mathbb E\big\|\widehat XE^w\big\|_F^2
&{}=\frac{1}{12}\sum_{i,k}\sum_j\frac{X_{ij}^2}{\lambda_j^2}\big(\Delta^w_{g(j),k}\big)^2\\
&{}=\frac{1}{12}\sum_g\Big(\sum_{j\in g}\frac{\mu_j}{\lambda_j^2}\Big)
\Big(\sum_k\big(\Delta^w_{g,k}\big)^2\Big)\\
&{}=\frac{1}{12}\sum_gB_gS^x_g.
\end{align*}
Summing the two terms gives $\mathcal E(\lambda)\approx\sum_g\mathcal E_g(\lambda)$ with $\mathcal E_g$ as in Eq.~5 in the main paper. Substituting the
quantization scales of Eq.~2 in the main paper into $A_g=\sum_i(\Delta^x_{i,g})^2$ and $B_g=\sum_k(\Delta^w_{g,k})^2$ gives the max forms
used in the main text, which make the dependence of each group's error on all the smoothing scales of that group explicit.\hfill$\square$

\section{Proof of Proposition 1}
\label{sec:prop1-proof}
Fix a channel $j$ in group $g$. Inside the region, the channel attaining each maximum is fixed, so $c_j$ and $d_j$ are constants.

Each token $i$ contributes $X_{ij'}^2/\lambda_{j'}^2$ of its maximizing channel $j'$.
Summing per channel, and likewise for the weights,
\begin{equation*}
A_g=\frac{1}{q_x^2}\sum_{j'\in g}\frac{c_{j'}}{\lambda_{j'}^2},
\qquad
B_g=\frac{1}{q_w^2}\sum_{j'\in g}d_{j'}\lambda_{j'}^2.
\end{equation*}

Since $\lambda_j$ appears only in $\mathcal E_g=\frac{1}{12}(A_gS^w_g+B_gS^x_g)$, we differentiate its four factors,
\begin{align*}
\frac{\partial A_g}{\partial\lambda_j}&{}=-\frac{2c_j}{q_x^2\lambda_j^3},
&
\frac{\partial S^w_g}{\partial\lambda_j}&{}=2\nu_j\lambda_j,\\
\frac{\partial B_g}{\partial\lambda_j}&{}=\frac{2d_j\lambda_j}{q_w^2},
&
\frac{\partial S^x_g}{\partial\lambda_j}&{}=-\frac{2\mu_j}{\lambda_j^3}.
\end{align*}
By the product rule,
\begin{align*}
6\lambda_j\frac{\partial\mathcal E_g}{\partial\lambda_j}
&{}=\nu_jA_g\lambda_j^2-\frac{c_jS^w_g}{q_x^2\lambda_j^2}\\
&\quad{}+\frac{d_jS^x_g\lambda_j^2}{q_w^2}-\frac{\mu_jB_g}{\lambda_j^2}.
\end{align*}

Setting this derivative to zero and multiplying by $\lambda_j^2$ gives
\begin{equation*}
\lambda_j^4\Big(\nu_jA_g+\frac{d_jS^x_g}{q_w^2}\Big)
=\mu_jB_g+\frac{c_jS^w_g}{q_x^2},
\end{equation*}
which is Eq.~10 in the main paper.\hfill$\square$

\section{Convergence and damping factor}
\label{sec:eta}

Our iterative method has two hyperparameters: the damping factor $\eta$, which controls the size of each update, and the number of iterations. In this section, we examine how these two choices affect the reduction in quantization error.

\paragraph{Damping factor.}
A large damping factor allows faster updates but may cause oscillations as the channels determining the quantization scales change. To examine this trade-off, we run Algorithm~1 in the main paper for 40 iterations with $\eta\in\{0.1,0.25,0.5,0.75,1\}$ on 24 layers of PixArt-$\Sigma$ (all six layer types of blocks 0, 9, 18 and 27).

We measure the stability of the iteration using two quantities: the difference between the current smoothing scales and their fixed-point targets, and the frequency at which the maximizing channels change. The former is measured by the residual
\begin{gather*}
r_t=\frac{1}{m}\sum_{j=1}^{m}\big|\delta_j-\bar\delta_{g(j)}\big|,\\
\delta_j=\log F_j(\lambda^{(t-1)})-\log\lambda_j^{(t-1)},
\end{gather*}
where $m$ is the number of input channels and $\bar\delta_g$ is the mean of $\delta_j$ over group $g$. We subtract the group mean since a common scaling of all channels in a group does not change the approximate error. The latter, referred to as the \emph{switch rate}, is the percentage of token-group pairs whose maximizing activation channel changes between consecutive iterations.

As shown in \cref{tab:eta}, damping substantially reduces both the residual and the switch rate. For $\eta\leq0.5$, the median relative residual drops to 2--3\% of its initial value and the median switch rate remains below 2\% at iteration 40, compared with 49.8\% and 48.3\% without damping. The best error reduction is similar across $\eta\in[0.1,0.75]$, but $\eta=0.5$ achieves most of its improvement within 3 iterations. We therefore use $\eta=0.5$. We also compare log-domain damping with the linear update $\lambda\gets(1-\eta)\lambda+\eta F(\lambda)$. Both achieve similar error reductions (17.8\% and 17.9\%, respectively).

\begin{table}[!htp]
\centering
\caption{Fixed-point iteration on 24 layers of PixArt-$\Sigma$ for different damping factors $\eta$. ``\textit{Residual}'' is $r_{40}/r_1$,
``\textit{Switched}'' is the switch rate at iteration 40, and $\Delta$Error
is the relative change in output quantization error compared
with SVDQuant, after 3 and 40 iterations and for the best
iterate. Residual and switch rate are reported as medians
over layers, while $\Delta$Error is reported as the mean
over layers. The last row uses linear instead of log-domain damping.}
\label{tab:eta}
\small
\setlength{\tabcolsep}{4pt}
\begin{tabular}{cccccc}
\toprule
& & & \multicolumn{3}{c}{$\Delta$Error (\%)} \\
\cmidrule(lr){4-6}
$\eta$ & Residual & Switched & Iter.~3 & Iter.~40 & Best \\
\midrule
0.1  & 2.8\%  & 0.1\%  & $-11.5$ & $-16.8$ & $\mathbf{-18.2}$ \\
0.25 & 2.0\%  & 0.3\%  & $-16.5$ & $-16.5$ & $\mathbf{-18.2}$ \\
0.5  & 3.0\%  & 1.7\%  & $\mathbf{-17.1}$ & $-16.3$ & $-17.8$ \\
0.75 & 7.8\%  & 10.0\% & $-16.3$ & $-15.8$ & $-17.2$ \\
1    & 49.8\% & 48.3\% & $-12.3$ & $-11.6$ & $-16.0$ \\
\midrule
0.5 (lin.) & 3.0\% & 1.8\% & $-17.0$ & $-16.5$ & $-17.9$ \\
\bottomrule
\end{tabular}
\end{table}

\paragraph{Number of iterations.}
Although most of the improvement occurs early, some layers benefit from further refinement. In PixArt-$\Sigma$, 122 of the 168 linear layers achieve their lowest measured error within the first 5 iterations. However, as illustrated in \cref{tab:iters}, some smoothing scales continue to change beyond iteration 20, with further reductions in the best output error. We therefore run 40 iterations and retain the smoothing scales with the lowest measured output quantization error on held-out prompts. Our refinement takes about one hour and is run only once per model (Appendix~\ref{sec:cost}).

\begin{table}[H]
\centering
\caption{Effect of the number of iterations on the second linear layer of the MLP in block 18 of PixArt-$\Sigma$ ($\eta=0.5$). Channels counts the smoothing scales that enter and remain within 2\% of their iteration-40 values in each iteration range. $\Delta$Error reports the best relative output error found up to the end of each range.}
\label{tab:iters}
\small
\setlength{\tabcolsep}{3.6pt}
\begin{tabular}{lccccc}
\toprule
Iterations & 0--3 & 4--5 & 6--10 & 11--20 & 21--40 \\
\midrule
Channels & 3256 & 212 & 349 & 315 & 476 \\
$\Delta$Error (\%) & $-13.51$ & $-13.55$ & $-13.80$ & $-13.87$ & $\mathbf{-14.05}$ \\
\bottomrule
\end{tabular}
\end{table}

\section{Why damping is needed}
\label{sec:damping-path}

As shown in Appendix~\ref{sec:eta}, damping reduces oscillations in the smoothing scales and leads to lower quantization errors. Here, we explain this behavior by examining how the fixed-point targets change during the iteration.

\providecommand{\qualroot}{saved_figures}
\begin{figure}[!hp]
  \centering
  \includegraphics[width=\linewidth]{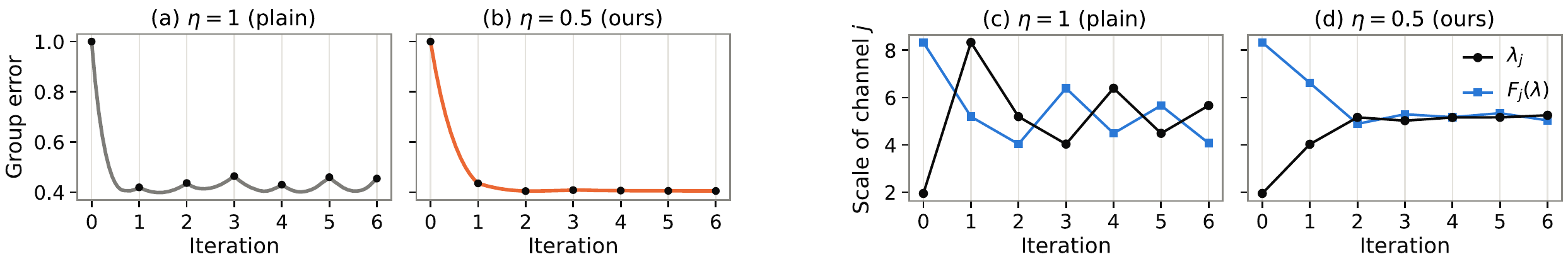}
  \caption{\tl{\textbf{Plain vs.\ damped iteration} on one group of PixArt-$\Sigma$ (64 channels, 31,200 calibration tokens, with the low-rank branch), starting
  from SVDQuant. (a, b) Error of the group (\tl{Eq.~5 in the main paper}) relative to the initialization, at the iterates (dots) and between them
  along each update (line). (c, d) Smoothing scale $\lambda_j$ of one channel $j$, the largest channel on most tokens of the group, and its
  target $F_j(\lambda)$ at the iterates.}}
  \label{fig:damping-path}
\end{figure}

\paragraph{Why large updates overshoot.}
Intuitively, shrinking a channel that determines the quantization scale on many tokens can benefit the entire group. However, as the channel becomes smaller, other channels may become the largest on some tokens, reducing the benefit of shrinking it further since it no longer determines the quantization scale on those tokens. Thus, the fixed-point target can change abruptly when the maximizing channels swap.

\cref{fig:damping-path} illustrates this behavior using channel 502 of the group in Fig.~5 of the main paper. At the SVDQuant initialization ($\lambda_j=1.95$), this channel determines the quantization scale on 86\% of the 31,200 calibration tokens, accounting for 95\% of its activation energy. Its fixed-point target is $F_j=8.3$. Without damping, the update moves directly to this target, where the channel no longer determines the quantization scale on any token ($c_j=0$). Its new target consequently decreases to 5.2. The smoothing scale then oscillates between 4.0 and 6.4 (\cref{fig:damping-path}c). Along these update paths, the group error reaches approximately 0.40 of its initial value, but the updates overshoot these lower-error points and end at values between 0.42 and 0.46 (\cref{fig:damping-path}a).

\paragraph{Effect of damping.}
Damping allows us to account for changes in the maximizing channels before moving too far toward the current fixed-point targets. With $\eta=0.5$, the first update moves $\lambda_j$ from 1.95 to 4.0 instead of 8.3. At this point, the channel still determines the quantization scale on 39\% of the tokens, and its updated target decreases to 6.6. From iteration 2 onward, $\lambda_j$ stays between 5.0 and 5.3, while $F_j$ stays between 4.9 and 5.3 (\cref{fig:damping-path}d). The group error remains at 0.40--0.41 of its initial value (\cref{fig:damping-path}b). The selected smoothing scale is $\lambda_j=5.16$ at iteration 4, as analyzed in Appendix~\ref{sec:zeros}.

The same behavior is observed across the 24 layers in Appendix~\ref{sec:eta}, where damping reduces the median switch rate at iteration 40 from 48.3\% to below 2\% for $\eta\leq0.5$.

\section{Initialization of the smoothing scale}
\label{sec:init}

Our method is designed to refine existing smoothing scales by jointly accounting for the channels within each quantization group. While we use the smoothing scales of SVDQuant as initialization, the refinement itself is independent of how the initial scales are obtained. To examine the effect of initialization, we also consider smoothing scales based on root-mean-square (RMS) as well as random scales $\lambda_j=e^{z_j}$, where $z_j\sim\mathcal{N}(0,1)$ is drawn independently for each channel. We use the same 24 layers of PixArt-$\Sigma$ and iteration settings as in Appendix~\ref{sec:eta}.

\begin{table*}[h]
\centering
\caption{Effect of initialization on 24 layers of PixArt-$\Sigma$. Initial and final errors are reported as mean relative changes (\%) in output quantization error compared with SVDQuant (max/max). Layers improved denotes the number of layers whose error is reduced by our iteration relative to their respective initialization.}
\label{tab:init}
\small
\setlength{\tabcolsep}{12pt}
\begin{tabular}{lccc}
\toprule
Initialization & Initial error (\%) & Final error compared to max/max (\%) & Layers improved \\
\midrule
max / max & $0.0$ & $-17.8$ & 23/24 \\
RMS / RMS & $-15.0$ & $\mathbf{-18.5}$ & 19/24 \\
\midrule
Random, seed 1 & $+512.0$ & $-14.7$ & 24/24 \\
Random, seed 2 & $+511.9$ & $-14.5$ & 24/24 \\
Random, seed 3 & $+518.3$ & $-14.5$ & 24/24 \\
\bottomrule
\end{tabular}
\end{table*}

As shown in \cref{tab:init}, RMS-based initialization already achieves lower errors than SVDQuant. Nevertheless, our iteration further improves this initialization, reaching an error reduction of 18.5\% relative to SVDQuant. Even with random initialization, which initially produces approximately six times the error of SVDQuant, our iteration improves all 24 layers across all three seeds and achieves error reductions of 14.5--14.7\% relative to SVDQuant.

\FloatBarrier
\section{Computational cost}
\label{sec:cost}

Our method refines the smoothing scales without changing the quantization scheme or model architecture. The refined scales are folded into the weights and preceding layers, as in SVDQuant, preserving the same inference kernels, memory footprint, and computational cost. Our method therefore introduces only an additional one-time calibration cost.

\begin{table*}[h]
\centering
\caption{Calibration time (minutes) of PixArt-$\Sigma$ on a single NVIDIA H200 NVL GPU. Both methods use the same calibration data and inference setup.}
\label{tab:cost}
\small
\setlength{\tabcolsep}{12pt}
\begin{tabular}{lr}
\toprule
Stage & Time (min) \\
\midrule
\textit{SVDQuant} & \\
\quad Smoothing-scale search & 33.9 \\
\quad Low-rank branch and GPTQ & 20.5 \\
\quad Other (model loading, activation setup) & 0.8 \\
\quad \textbf{Subtotal} & 55.2 \\
\midrule
\textit{Our refinement} & \\
\quad Fixed-point iterations (40 per layer) & 8.5 \\
\quad Selection of the best iterate & 53.3 \\
\quad Other (activation capture, model loading) & 1.1 \\
\quad \textbf{Subtotal} & 62.9 \\
\midrule
\textbf{SVDQuant + ours} & \textbf{118.1} \\
\bottomrule
\end{tabular}
\end{table*}

\cref{tab:cost} reports the calibration time of both pipelines. The fixed-point iterations take only 8.5 minutes across all 168 layers, equivalent to 15\% of the original SVDQuant calibration time. Most of the additional cost comes from evaluating candidate smoothing scales, which involves quantization with the low-rank branch and GPTQ. The entire calibration pipeline takes approximately two hours on a single GPU and is performed only once per model.

\vspace{1cm}
\section{Understanding fixed-point smoothing scales}
\label{sec:act-dist}

In this section, we examine how our method changes the smoothing scales of SVDQuant across quantization groups. We then explain the observed smoothing behavior and establish the connection between the fixed-point update and the minimization of the output quantization error.

\definecolor{mypurple}{HTML}{800080}
\providecommand{\qualroot}{saved_figures}
\begin{figure*}[t]
  \centering
  \includegraphics[width=\linewidth]{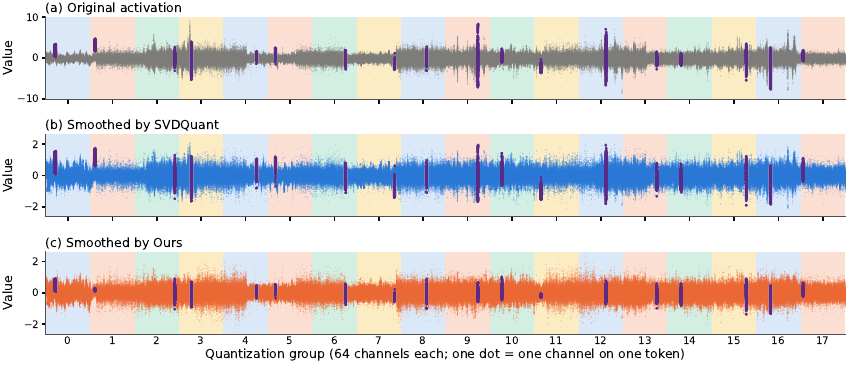}
  \caption{\textbf{Highlighting SVDQuant's dominant channels.}  We show the activation of the self-attention output of block 22 of PixArt-$\Sigma$,
  measured on held-out prompts. Each dot is the value of one channel on one token, and each shaded band is one quantization group (out of 18) of 64 channels. For each group, we identify the channel that most frequently determines the activation quantization scale under SVDQuant and highlight \textbf{all} its activation values in {\Large\textcolor{mypurple}{\underline{purple}}} across the three panels. This lets us track how the dominant channels of SVDQuant change under our fixed-point update. Our method significantly reduces the magnitudes of these channels as compared to SVDQuant, reducing their influence on the shared quantization scales.}
  \label{fig:act-dist}
\end{figure*}

\paragraph{Smoothing behavior across quantization groups.}
We extend the analysis in the main paper to all 18 quantization groups (1,152 channels) of the self-attention output layer of block 22 in PixArt-$\Sigma$. \cref{fig:act-dist} shows the activation values before smoothing, after smoothing with SVDQuant, and after smoothing with our method. In each group, we highlight the activation values of the channel that most frequently determines the quantization scale under SVDQuant. Both methods reduce the maximum absolute activation of the layer from 9.05 to 2.1 (SVDQuant) and 2.5 (ours). However, under SVDQuant, the highlighted channels remain consistently larger than others in their groups. Our method further shrinks these channels by a median factor of 1.74. \noindent\textbf{Key observation:} Under SVDQuant, a single channel can determine the shared quantization scale of its group on up to 99\% of the tokens. After our smoothing, this percentage does not exceed 25\% for any channel in the examined layer. Thus, the quantization scales are determined by a wider range of channels across tokens, even though the maximum activation magnitude of the layer is slightly larger.

\paragraph{Understanding the fixed-point update.}
We now examine how the fixed-point update accounts for the influence of individual channels on the shared quantization scales. Intuitively, consider two channels in the same group: one that frequently determines the activation quantization scale and another that rarely does. Shrinking the former can provide a finer quantization grid for all channels in the group on many tokens. Conversely, enlarging the activations of the latter can reduce its corresponding weight magnitudes without increasing the shared activation quantization step, as long as its activations remain below the group maxima. These effects can bring the activation magnitudes of different channels closer together, allowing more channels to determine the quantization scales across tokens.

To see this, let $u_j=\log\lambda_j$. At differentiable points, we rewrite the derivative of the approximate output error (Eq.~5 of the main paper) as
\begin{equation}
    \frac{\partial\mathcal{E}_g}{\partial u_j} = \frac{1}{6}(R_j-L_j),
\end{equation}
where
\begin{align}
    L_j &= \frac{c_j S_g^w}{q_x^2\lambda_j^2}+\frac{\mu_j B_g}{\lambda_j^2},\\
    R_j &= \nu_j A_g\lambda_j^2+\frac{d_j S_g^x\lambda_j^2}{q_w^2}.
\end{align}
Here, $L_j$ and $R_j$ capture the first-order benefit and cost of increasing $\lambda_j$, respectively. The two terms in $L_j$ account for the reduction in the shared activation quantization steps and the reduction in the energy of the smoothed activations. Conversely, the two terms in $R_j$ account for the increase in the energy of the smoothed weights and the increase in the shared weight quantization steps. In particular, $c_j/\lambda_j^2$ is the smoothed activation energy of channel $j$ on the tokens where it determines the quantization scale. A larger contribution increases the benefit of shrinking this channel, all else being equal. Conversely, a channel that rarely determines the activation quantization scale has fewer tokens contributing to $c_j$, potentially reducing the benefit of shrinking it. Whether a channel should be shrunk or enlarged ultimately depends on the balance between $L_j$ and $R_j$.

\paragraph{Fixed-point updates provide descent directions of the quantization error.}
Beyond characterizing the stationarity condition $L_j=R_j$, the fixed-point equation also provides a direction for reducing the error. Specifically, the update direction in the log domain is
\begin{equation}
    p_j = \log F_j(\lambda)-\log\lambda_j = \frac{1}{4}\log\frac{L_j}{R_j}.
\end{equation}
When the benefit exceeds the cost ($L_j>R_j$), the update increases $\lambda_j$, shrinking the activations. Conversely, when $L_j<R_j$, the update enlarges the activations. For positive $L_j$ and $R_j$, we have
\begin{equation}
    (\nabla_u\mathcal{E}_g)^\top p = \frac{1}{24}\sum_{j\in g}(R_j-L_j)\log\frac{L_j}{R_j}\leq 0,
\end{equation}
with strict inequality at differentiable nonstationary points. Thus, the fixed-point update provides a descent direction at these points, and a sufficiently small step reduces the approximate output error. When using a low-rank branch, this analysis applies locally with the residual weight statistics fixed at the current iterate.

\paragraph{Refinement across iterations.}
The benefit and cost of rescaling each channel change as the smoothing scales are updated. When a channel is shrunk, it may cease to determine the activation quantization scale on some tokens. These tokens no longer contribute to $c_j$, reducing the corresponding contribution to $L_j$ and thus the incentive to shrink the channel further. Conversely, enlarging a channel may cause it to determine the quantization scale on additional tokens, increasing $c_j$ and opposing further enlargement. Analogous changes occur on the weight side through $d_j$.

At the point where two channels exchange their roles in determining the activation quantization scale, their smoothed magnitudes $|X_{ij}|/\lambda_j$ are equal. Thus, although the identity of the maximizing channel changes abruptly, the quantization scale and the approximate output error remain continuous for fixed activation and weight matrices. Our iteration accounts for changes in the maximizing channels by recomputing $c_j$ and $d_j$ after each update. Damping limits the distance traveled along the current update direction before a new direction is computed, reducing the risk of overshooting. This adaptive redistribution of the benefit and cost of rescaling individual channels helps explain why the shared quantization scales become less concentrated in individual channels, as observed in \cref{fig:act-dist}.

\section{Effect of smoothing on activation quantization}
\label{sec:zeros}
\providecommand{\qualroot}{saved_figures}
\begin{figure}[h]
  \centering
  \begin{minipage}[t]{0.49\linewidth}\centering
  {\scriptsize \tlold{(a) After quantization - SVDQuant}}\par\vspace{1pt}
  \includegraphics[width=\linewidth]{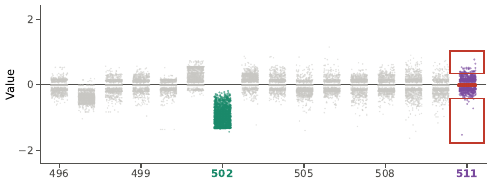}
  \end{minipage}\hfill
  \begin{minipage}[t]{0.49\linewidth}\centering
  {\scriptsize \tlold{(b) After quantization - Ours}}\par\vspace{1pt}
  \includegraphics[width=\linewidth]{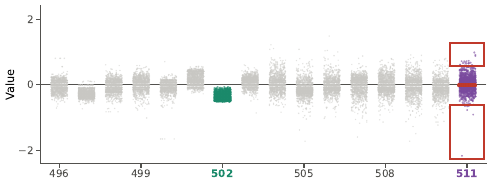}
  \end{minipage}\par
  \caption{\tlold{\textbf{Values stored as zero in one quantization group.} The group of \tl{Fig.~5 in the main paper} after smoothing and
  4-bit quantization. Green is the dominant channel 502 and purple the spiky channel 511. Red dots are values of these two channels
  stored as zero, and red boxes mark the outlier tokens of channel 511. Each dot is one token, and only the last 16 channels are shown,
  while quantization uses all 64 channels. The share of values stored as zero is 26.5\% over the group and 50.0\% on channel 511 for
  SVDQuant, and 13.9\% and 13.2\% for our method.}}
  \label{fig:toy-group-quant}
\end{figure}

In Appendix~\ref{sec:act-dist}, we show that our method reduces the dominance of individual channels in determining the shared quantization scales. Here, we examine how this change affects the quantization of other channels in the group. When a few channels dominate the quantization scales, smaller activations in other channels may be mapped to the same quantization level. We illustrate this effect using the zero quantization bin, which provides a simple indicator of how well small activations are resolved. Specifically, a nonzero activation is mapped to zero when $|X_{ij}/\lambda_j|<\Delta^x_{i,g}/2$.

\cref{fig:toy-group-quant} highlights in red the nonzero activations mapped to zero in the group analyzed in Sec.~4.3 of the main paper. Under SVDQuant, channel 502 determines the quantization scale on 85\% of the tokens. The quantization step largely follows the activation magnitudes of this channel, causing 26.5\% of the nonzero activations in the group to fall into the zero bin. This particularly affects the spiky channel 511, whose median activation magnitude after smoothing is approximately half of the quantization step. As a result, 50.0\% of its activations are mapped to zero, with 94\% of these cases occurring on tokens where channel 502 determines the quantization scale.

Our method improves the quantization resolution of channel 511 in two ways. First, increasing the smoothing scale of channel 502 from 1.95 to 5.16 reduces the shared quantization step on many tokens. Second, decreasing the smoothing scale of channel 511 from 3.04 to 2.12 increases its activation magnitudes. Together, these changes increase the median ratio between its activation magnitude and the quantization step from approximately 0.5 to 1.5. Consequently, the percentage of activations mapped to zero decreases from 50.0\% to 13.2\% for channel 511 and from 26.5\% to 13.9\% across the group.

We observe a similar behavior across the entire layer. Over all 18 quantization groups and 40,960 tokens from held-out prompts, the percentage of nonzero activations mapped to zero decreases from 21.2\% to 13.8\%. These results illustrate how jointly adjusting the smoothing scales within each group allows the shared quantization grid to better resolve smaller activations.

\section{Prompts of the teaser figure}
\label{sec:teaser-prompts}
The prompts of Fig.~1 in the main paper are from MJHQ; we list them row by row, left then right.
\begin{itemize}[nosep]
  \item PixArt-$\Sigma$ (left), ``Harry Potter wearing the latest fall collection from Zara''
  \item PixArt-$\Sigma$ (right), ``timothy chalamet as harry potter, anni leibovitz portrait photography style''
  \item FLUX.1-schnell (left), ``medieval Adelaide Kane as a royal queen playing with toddler on the ground outside soft warm light cinematic''
  \item FLUX.1-schnell (right), ``photography, grainy, nan goldin, neuromancer, wearing black bomber jacket, industrial cockpit, cyberpunk, 70s film, color''
  \item SANA-1.6B (left), ``futuristic device to replace smartphone, wearable, beautiful young woman, photo realistic, highly detailed. dramatic angle. white, clean background''
  \item SANA-1.6B (right), ``logo for letters A, T, T.''
\end{itemize}

\FloatBarrier
\section{Statistical significance of the similarity gains}
\label{sec:significance}
\begin{table}[b]
\centering
\caption{\tl{Significance of the similarity gains of our method over SVDQuant, with 5,000 prompts per benchmark. $\Delta$ is our method minus SVDQuant. A negative $\Delta$ is better for FID-Orig and LPIPS, and a positive $\Delta$ is better for PSNR and SSIM. The $p$-value is from a permutation test for FID-Orig and from a paired t-test for the other metrics.}}
\label{tab:significance}
\small
\setlength{\tabcolsep}{5pt}
\begin{tabular}{llcccccccc}
\toprule
& & \multicolumn{2}{c}{FID-Orig $\downarrow$} & \multicolumn{2}{c}{LPIPS $\downarrow$} & \multicolumn{2}{c}{PSNR $\uparrow$} & \multicolumn{2}{c}{SSIM $\uparrow$} \\
\cmidrule(lr){3-4}\cmidrule(lr){5-6}\cmidrule(lr){7-8}\cmidrule(lr){9-10}
Model & Benchmark & $\Delta$ & $p$ & $\Delta$ & $p$ & $\Delta$ & $p$ & $\Delta$ & $p$ \\
\midrule
\multirow{2}{*}{PixArt-$\Sigma$} & MJHQ & $-1.68$ & $<0.001$ & $-0.0162$ & $<10^{-6}$ & $+0.28$ & $<10^{-6}$ & $+0.0101$ & $<10^{-6}$ \\
 & sDCI & $-1.97$ & $<0.001$ & $-0.0146$ & $<10^{-6}$ & $+0.14$ & $<10^{-6}$ & $+0.0101$ & $<10^{-6}$ \\
\midrule
\multirow{2}{*}{FLUX.1-schnell} & MJHQ & $-0.19$ & $<0.001$ & $-0.0062$ & $<10^{-6}$ & $+0.16$ & $<10^{-6}$ & $+0.0045$ & $<10^{-6}$ \\
 & sDCI & $-0.21$ & $<0.001$ & $-0.0079$ & $<10^{-6}$ & $+0.13$ & $<10^{-6}$ & $+0.0062$ & $<10^{-6}$ \\
\midrule
\multirow{2}{*}{SANA-1.6B} & MJHQ & $-0.16$ & 0.0015 & $-0.0026$ & 0.0095 & $+0.03$ & 0.32 & $+0.0031$ & 0.0003 \\
 & sDCI & $-0.15$ & 0.0025 & $-0.0059$ & $<10^{-6}$ & $+0.14$ & $<10^{-6}$ & $+0.0073$ & $<10^{-6}$ \\
\bottomrule
\end{tabular}
\end{table}

\tl{In this section, we test whether the gains of our method over SVDQuant in similarity to the full-precision model are significant. For each benchmark, our method, SVDQuant and the full-precision model generate images from the same 5,000 prompts and seeds, so we can compare the two methods image by image. For LPIPS, PSNR and SSIM, we compute the difference between our method and SVDQuant on each image and apply a paired t-test. FID-Orig is computed over the whole set of images, so we use a permutation test instead. We randomly swap the images of the two methods for each prompt, recompute the difference in FID-Orig, and repeat this 2,000 times. The $p$-value is the fraction of these random differences that are at least as large as the measured one. With 2,000 repeats, the smallest $p$-value is 0.0005, so we report these cases as $p<0.001$. We consider a gain significant when $p<0.05$. \cref{tab:significance} shows that our method improves all four metrics on all three models and both benchmarks, and 23 of these 24 gains are significant.}

\section{Quantization errors with different group sizes }
\label{sec:group-size}

\tl{The main paper quantizes activations and weights in groups of 64 channels. Since our method models how the channels of a group share one quantization scale, we also test groups of 32 and 128 channels. We repeat the experiment of Appendix~\ref{sec:eta} on the same 24 layers of PixArt-$\Sigma$ with the same prompts, $\eta=0.5$ and 40 iterations, and change only the group size of the activations, the weights and GPTQ. The iteration starts from the smoothing scale of SVDQuant. We measure the output quantization error of each layer on the held-out prompts. As shown in \cref{tab:group-size}, our method reduces the error by 16.6\%, 17.8\% and 19.5\% for groups of 32, 64 and 128 channels, and lowers the error of 23 of the 24 layers for every group size. The gain grows with the group size, since more channels share one quantization scale in a larger group.}

\begin{table}[!htp]
\centering
\caption{\tl{Output quantization error on 24 layers of PixArt-$\Sigma$ for different group sizes. SVDQuant and Ours are the mean relative output error over layers. $\Delta$Error is the mean relative change of our method compared with SVDQuant, and Improved is the number of layers whose error decreases. Groups of 64 channels are used in the main paper, and this row is the run with $\eta=0.5$ in \cref{tab:eta}.}}
\label{tab:group-size}
\small
\setlength{\tabcolsep}{6pt}
\begin{tabular}{ccccc}
\toprule
Group size & SVDQuant & Ours & $\Delta$Error (\%) & Improved \\
\midrule
32  & 0.0455 & 0.0412 & $-16.6$ & 23/24 \\
64  & 0.0525 & 0.0470 & $-17.8$ & 23/24 \\
128 & 0.0604 & 0.0530 & $-19.5$ & 23/24 \\
\bottomrule
\end{tabular}
\end{table}

\section{Additional qualitative results}
\label{sec:more-qual}
\Crefrange{fig:qual-pixart-mjhq}{fig:qual-wan13b480-3} show additional qualitative comparisons for all models, with the same prompt and seed (and the same frames for videos) for every method.

\clearpage
\providecommand{\qualroot}{saved_figures}
\providecommand{\qualhead}[1]{{\small #1}}
\providecommand{\qualprompt}[1]{{\scriptsize\itshape ``#1''}}
\providecommand{\qualframe}[1]{{\tiny #1}}
\providecommand{\qualmethod}[2]{\rotatebox{90}{\makebox[#2\linewidth][c]{\scriptsize #1}}}

\begin{figure*}[t]
  \centering
  \setlength{\tabcolsep}{1pt}\renewcommand{\arraystretch}{0.5}
  \begin{tabular}{@{}cccccc@{}}
    \qualhead{Original} & \qualhead{SVDQuant} & \qualhead{\textbf{Ours}} & \qualhead{Original} & \qualhead{SVDQuant} & \qualhead{\textbf{Ours}} \\
    \includegraphics[width=0.161\linewidth]{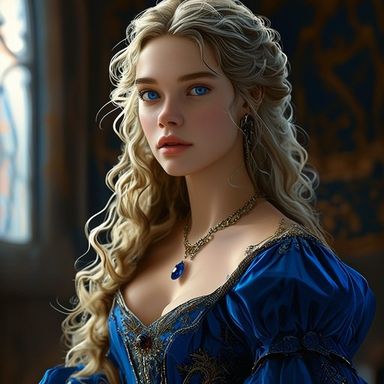} &
    \includegraphics[width=0.161\linewidth]{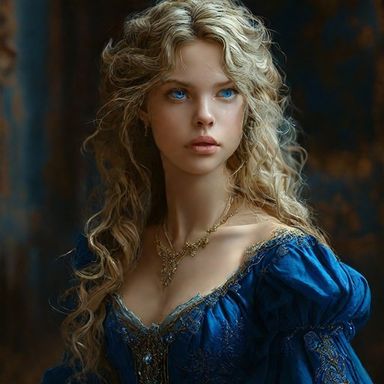} &
    \includegraphics[width=0.161\linewidth]{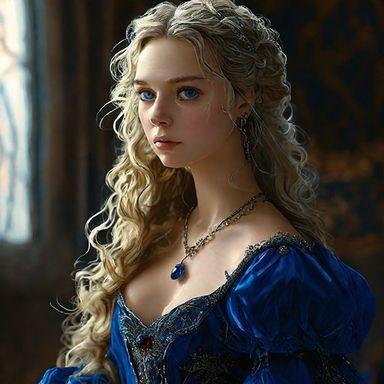} &
    \includegraphics[width=0.161\linewidth]{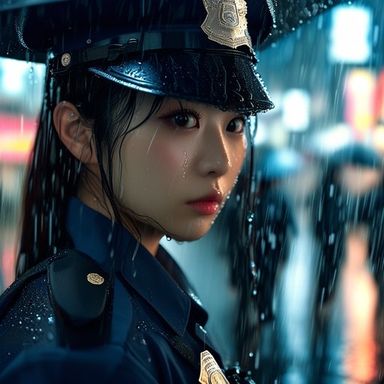} &
    \includegraphics[width=0.161\linewidth]{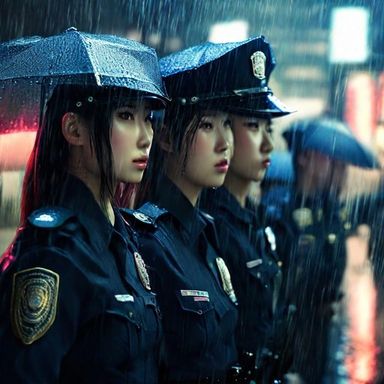} &
    \includegraphics[width=0.161\linewidth]{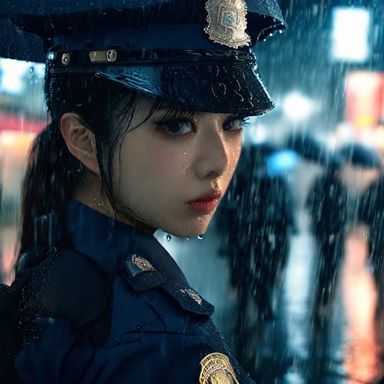} \\
    \multicolumn{3}{c}{\parbox[t]{0.485\linewidth}{\centering\qualprompt{a coquettish princess in her early20s with long, wavy, blonde hair and blue eyes, wearing an extravagant dark blue gown. hyperrealistic, mythological style, regal, 8k.}}} & \multicolumn{3}{c}{\parbox[t]{0.485\linewidth}{\centering\qualprompt{ultra realistic, hyperealistic, photography, japanese girls police officers, realistic style, rain, 4k}}} \\[4pt]
    \includegraphics[width=0.161\linewidth]{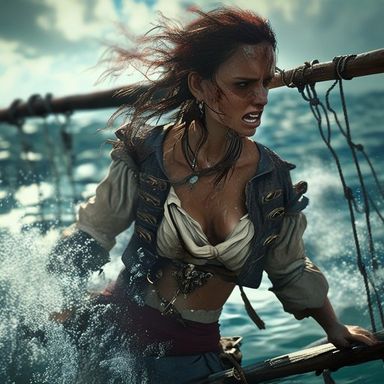} &
    \includegraphics[width=0.161\linewidth]{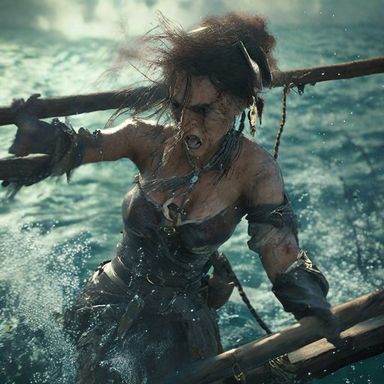} &
    \includegraphics[width=0.161\linewidth]{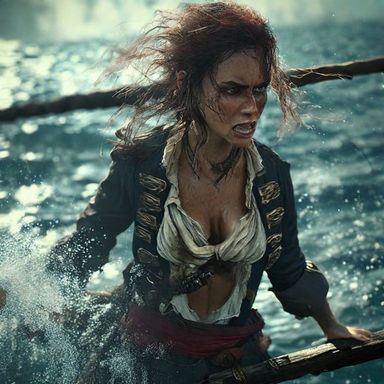} &
    \includegraphics[width=0.161\linewidth]{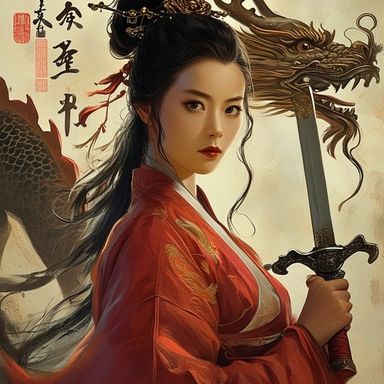} &
    \includegraphics[width=0.161\linewidth]{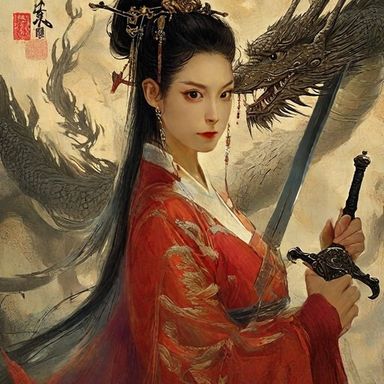} &
    \includegraphics[width=0.161\linewidth]{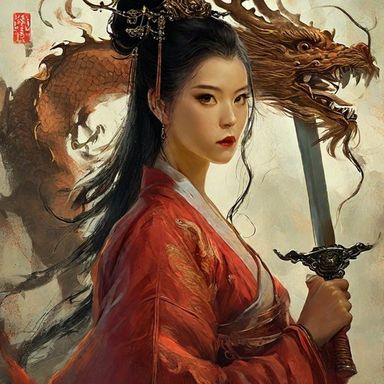} \\
    \multicolumn{3}{c}{\parbox[t]{0.485\linewidth}{\centering\qualprompt{a female pirates of the Caribbean captain100 fighting a man on the plank into the water100 , 32k hyper realistic, cinematic occlusion}}} & \multicolumn{3}{c}{\parbox[t]{0.485\linewidth}{\centering\qualprompt{Song Dynasty court lady holding a sword with a dragon in the background}}} \\[4pt]
    \includegraphics[width=0.161\linewidth]{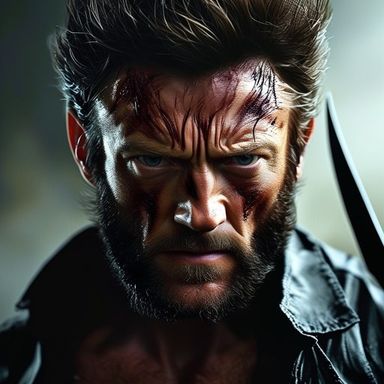} &
    \includegraphics[width=0.161\linewidth]{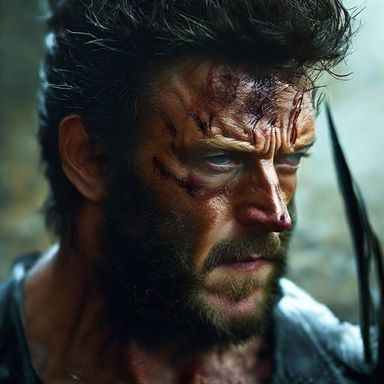} &
    \includegraphics[width=0.161\linewidth]{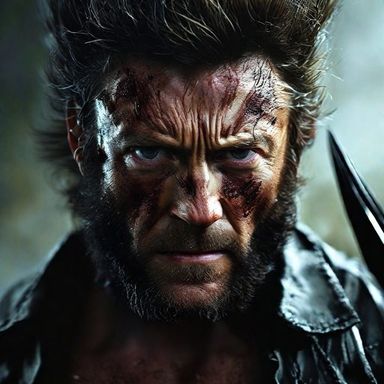} &
    \includegraphics[width=0.161\linewidth]{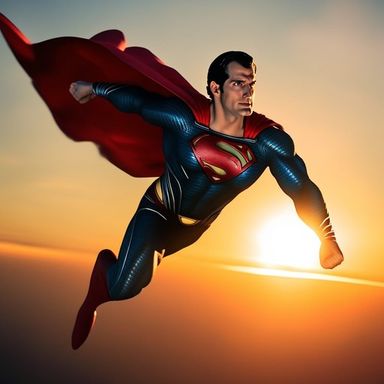} &
    \includegraphics[width=0.161\linewidth]{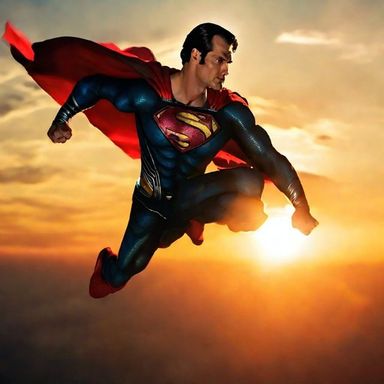} &
    \includegraphics[width=0.161\linewidth]{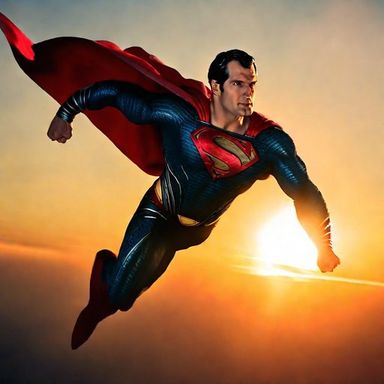} \\
    \multicolumn{3}{c}{\parbox[t]{0.485\linewidth}{\centering\qualprompt{Tom Hardy as Wolverine.}}} & \multicolumn{3}{c}{\parbox[t]{0.485\linewidth}{\centering\qualprompt{valentin vignet as superman flying in the sky during sunset}}} \\[4pt]
    \includegraphics[width=0.161\linewidth]{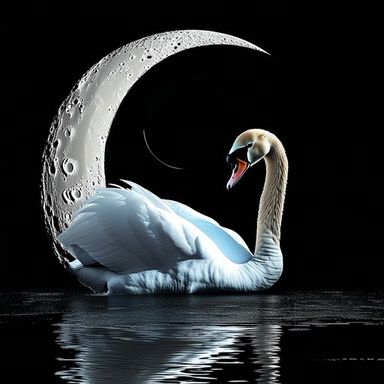} &
    \includegraphics[width=0.161\linewidth]{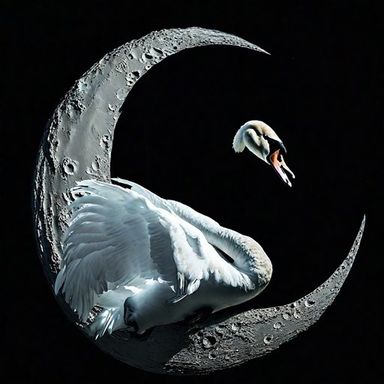} &
    \includegraphics[width=0.161\linewidth]{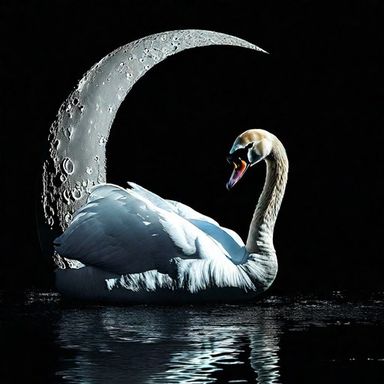} &
    \includegraphics[width=0.161\linewidth]{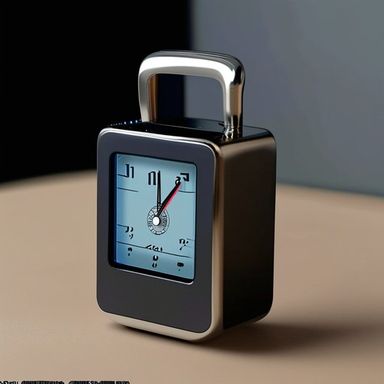} &
    \includegraphics[width=0.161\linewidth]{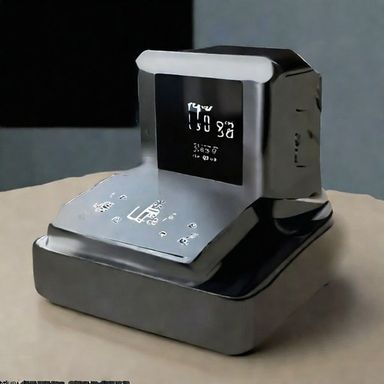} &
    \includegraphics[width=0.161\linewidth]{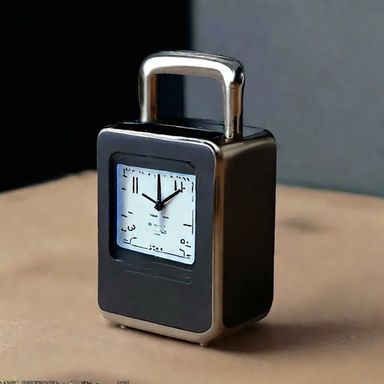} \\
    \multicolumn{3}{c}{\parbox[t]{0.485\linewidth}{\centering\qualprompt{a full moon morphing into a beautiful swan, dark background, wide angle, extreme long shot black background}}} & \multicolumn{3}{c}{\parbox[t]{0.485\linewidth}{\centering\qualprompt{Smart Timer with Square Metal Shell}}} \\[4pt]
  \end{tabular}
  \caption{Qualitative comparison on PixArt-$\Sigma$ with MJHQ prompts, W4A4 INT4, rank 32 (the same prompt and seed for every method).}
  \label{fig:qual-pixart-mjhq}
\end{figure*}

\begin{figure*}[t]
  \centering
  \setlength{\tabcolsep}{1pt}\renewcommand{\arraystretch}{0.5}
  \begin{tabular}{@{}cccccc@{}}
    \qualhead{Original} & \qualhead{SVDQuant} & \qualhead{\textbf{Ours}} & \qualhead{Original} & \qualhead{SVDQuant} & \qualhead{\textbf{Ours}} \\
    \includegraphics[width=0.161\linewidth]{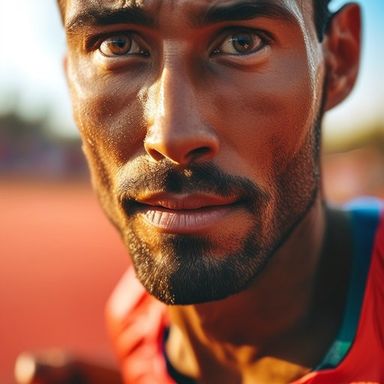} &
    \includegraphics[width=0.161\linewidth]{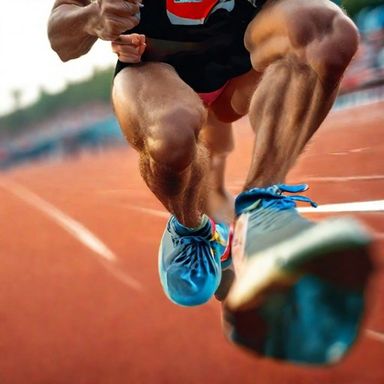} &
    \includegraphics[width=0.161\linewidth]{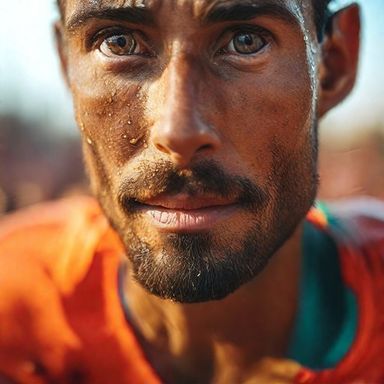} &
    \includegraphics[width=0.161\linewidth]{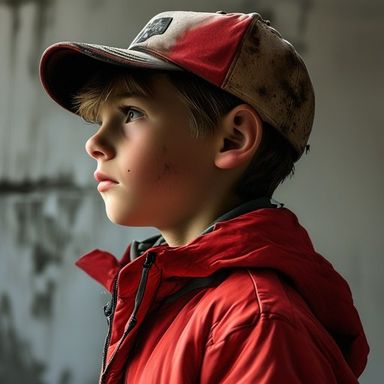} &
    \includegraphics[width=0.161\linewidth]{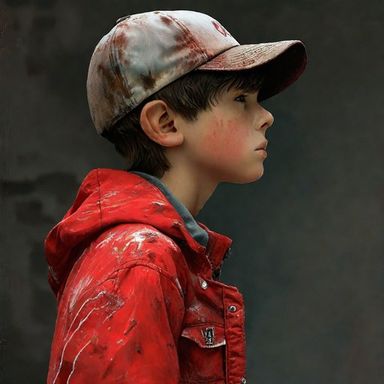} &
    \includegraphics[width=0.161\linewidth]{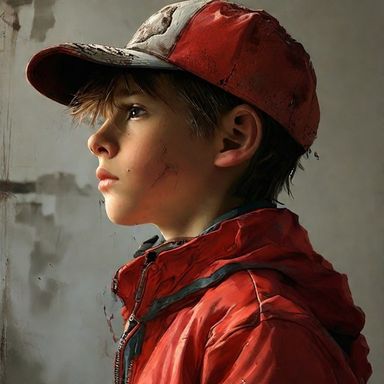} \\
    \multicolumn{3}{c}{\parbox[t]{0.485\linewidth}{\centering\qualprompt{A close up of a man completing a race}}} & \multicolumn{3}{c}{\parbox[t]{0.485\linewidth}{\centering\qualprompt{A boy in a red jacket and a dirty baseball hat is showcased from his midriff up in a side profile.}}} \\[4pt]
    \includegraphics[width=0.161\linewidth]{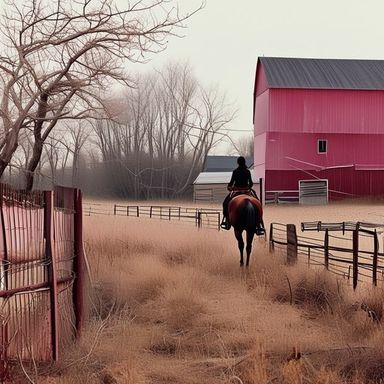} &
    \includegraphics[width=0.161\linewidth]{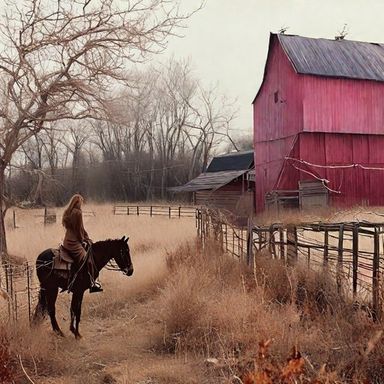} &
    \includegraphics[width=0.161\linewidth]{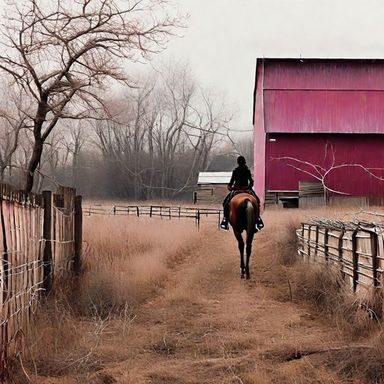} &
    \includegraphics[width=0.161\linewidth]{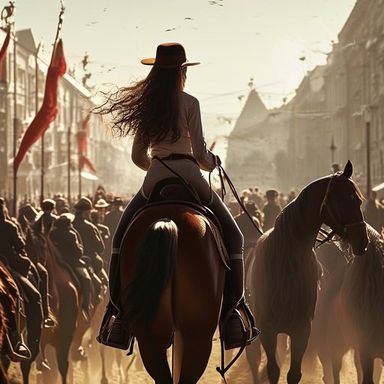} &
    \includegraphics[width=0.161\linewidth]{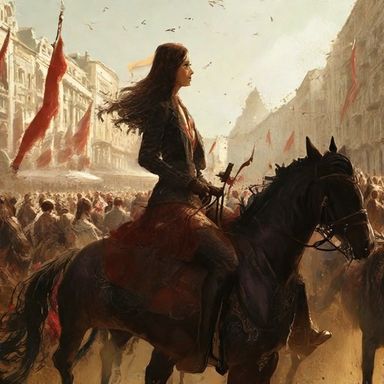} &
    \includegraphics[width=0.161\linewidth]{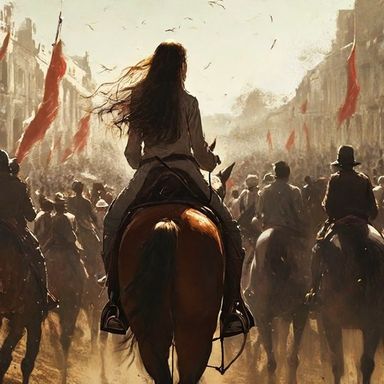} \\
    \multicolumn{3}{c}{\parbox[t]{0.485\linewidth}{\centering\qualprompt{A woman on a horse is on the right side of the photo, with a pinkish-red barn in the background. There are weeds, dried trees, as well as metal and wood fencing in the area.}}} & \multicolumn{3}{c}{\parbox[t]{0.485\linewidth}{\centering\qualprompt{A woman can be seen riding a horse. A crowd of spectators can be seen going across the background.}}} \\[4pt]
    \includegraphics[width=0.161\linewidth]{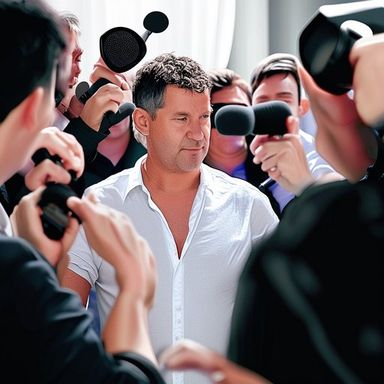} &
    \includegraphics[width=0.161\linewidth]{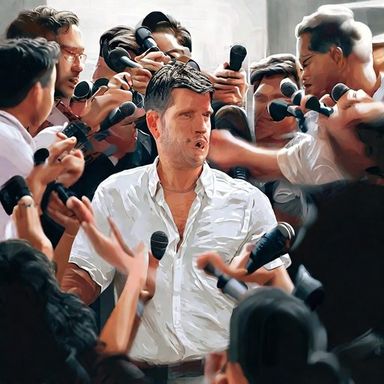} &
    \includegraphics[width=0.161\linewidth]{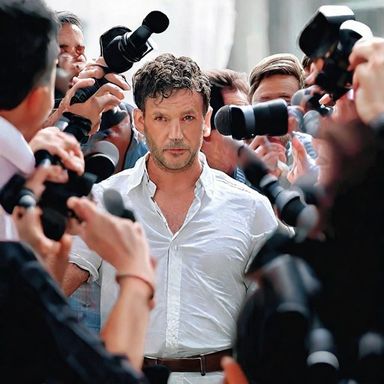} &
    \includegraphics[width=0.161\linewidth]{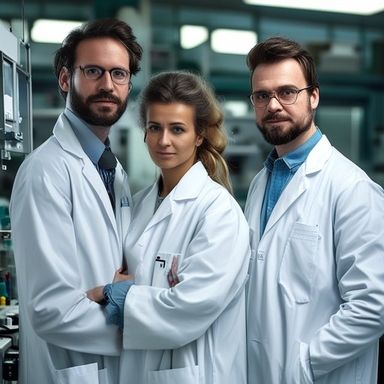} &
    \includegraphics[width=0.161\linewidth]{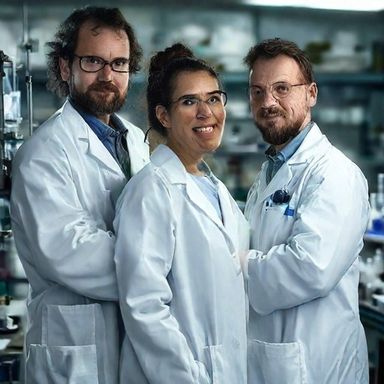} &
    \includegraphics[width=0.161\linewidth]{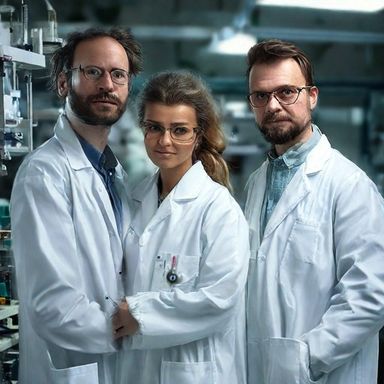} \\
    \multicolumn{3}{c}{\parbox[t]{0.485\linewidth}{\centering\qualprompt{A group of reporters is surrounding a man with short hair and a white shirt. The reporters are holding up microphones.}}} & \multicolumn{3}{c}{\parbox[t]{0.485\linewidth}{\centering\qualprompt{The three people in the image are wearing white lab coats. There is scientific equipment around.}}} \\[4pt]
    \includegraphics[width=0.161\linewidth]{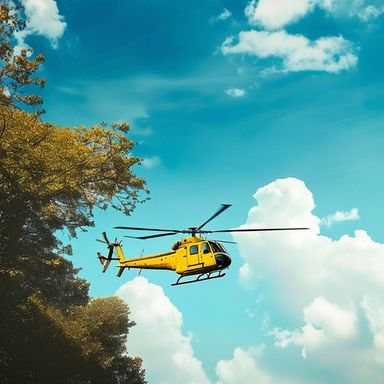} &
    \includegraphics[width=0.161\linewidth]{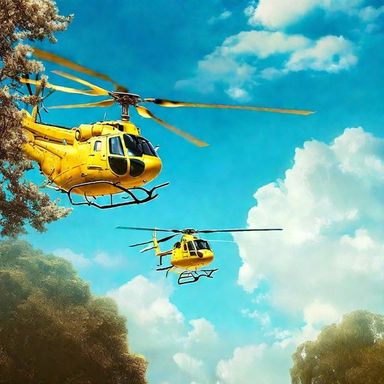} &
    \includegraphics[width=0.161\linewidth]{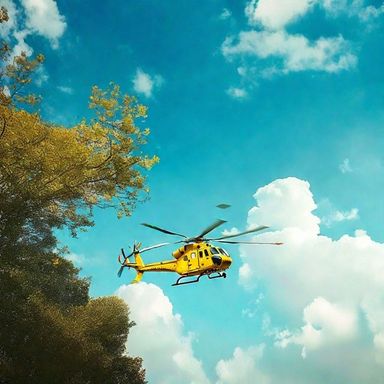} &
    \includegraphics[width=0.161\linewidth]{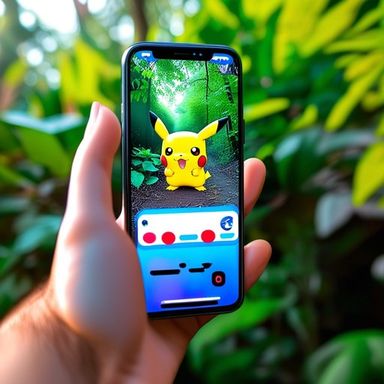} &
    \includegraphics[width=0.161\linewidth]{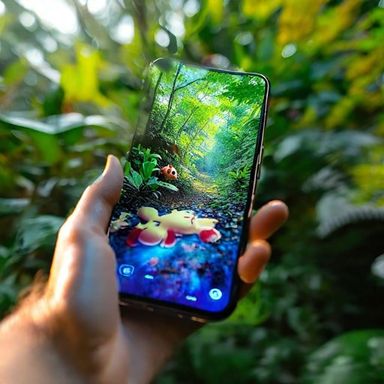} &
    \includegraphics[width=0.161\linewidth]{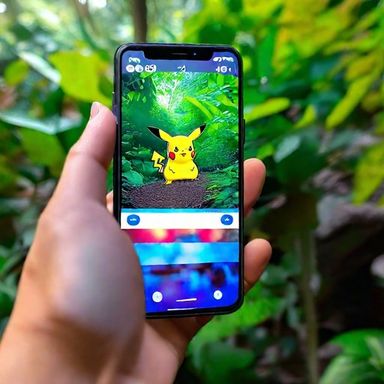} \\
    \multicolumn{3}{c}{\parbox[t]{0.485\linewidth}{\centering\qualprompt{It shows a yellow helicopter flying in the air in front of a big blue sky with clouds and a tree.}}} & \multicolumn{3}{c}{\parbox[t]{0.485\linewidth}{\centering\qualprompt{a hand is holding a Samsung mobile phone with the application download screen for the game Pokemon Go. there is foliage in the background.}}} \\[4pt]
  \end{tabular}
  \caption{Qualitative comparison on PixArt-$\Sigma$ with sDCI prompts, W4A4 INT4, rank 32 (the same prompt and seed for every method).}
  \label{fig:qual-pixart-dci}
\end{figure*}

\begin{figure*}[t]
  \centering
  \setlength{\tabcolsep}{1pt}\renewcommand{\arraystretch}{0.5}
  \begin{tabular}{@{}cccccc@{}}
    \qualhead{Original} & \qualhead{SVDQuant} & \qualhead{\textbf{Ours}} & \qualhead{Original} & \qualhead{SVDQuant} & \qualhead{\textbf{Ours}} \\
    \includegraphics[width=0.161\linewidth]{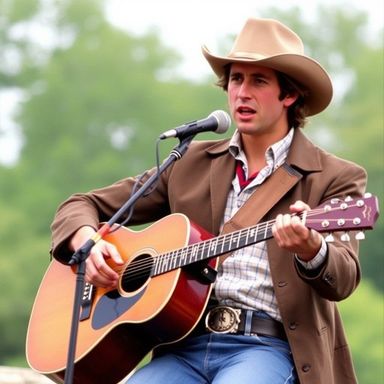} &
    \includegraphics[width=0.161\linewidth]{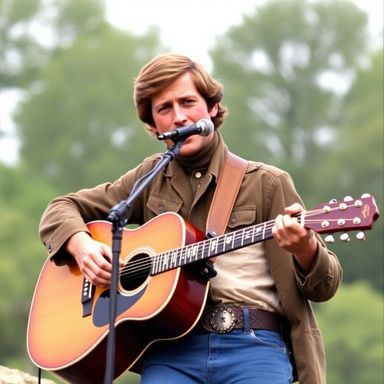} &
    \includegraphics[width=0.161\linewidth]{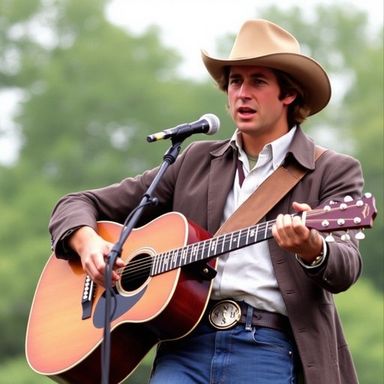} &
    \includegraphics[width=0.161\linewidth]{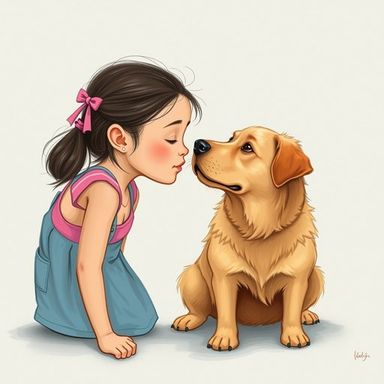} &
    \includegraphics[width=0.161\linewidth]{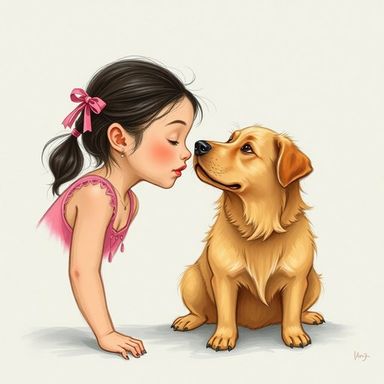} &
    \includegraphics[width=0.161\linewidth]{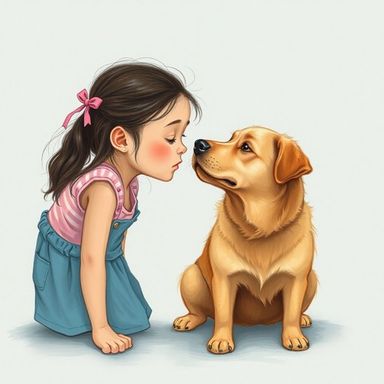} \\
    \multicolumn{3}{c}{\parbox[t]{0.485\linewidth}{\centering\qualprompt{Prince Charles as a country music singer in the 1970s}}} & \multicolumn{3}{c}{\parbox[t]{0.485\linewidth}{\centering\qualprompt{a girl and a dog}}} \\[4pt]
    \includegraphics[width=0.161\linewidth]{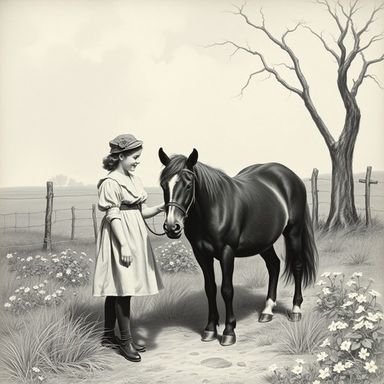} &
    \includegraphics[width=0.161\linewidth]{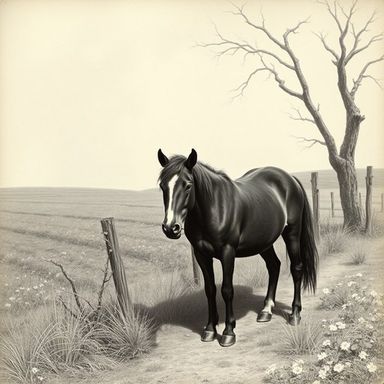} &
    \includegraphics[width=0.161\linewidth]{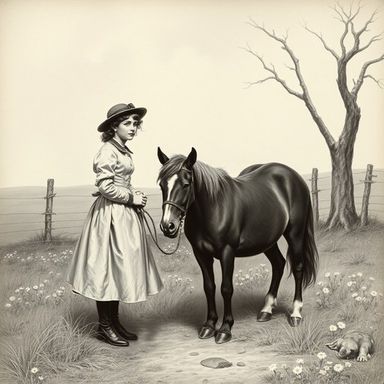} &
    \includegraphics[width=0.161\linewidth]{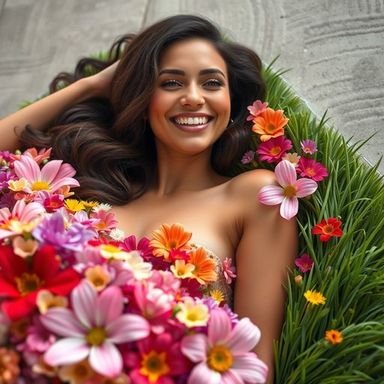} &
    \includegraphics[width=0.161\linewidth]{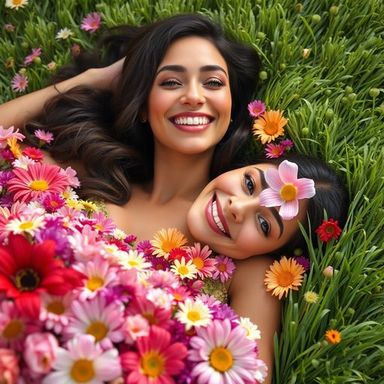} &
    \includegraphics[width=0.161\linewidth]{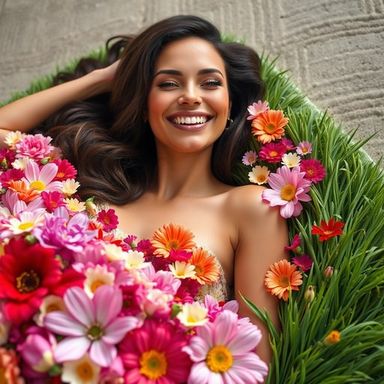} \\
    \multicolumn{3}{c}{\parbox[t]{0.485\linewidth}{\centering\qualprompt{victorian British farm girl age 13 black and white style of George Frederic Watts with a pet pony pastoral}}} & \multicolumn{3}{c}{\parbox[t]{0.485\linewidth}{\centering\qualprompt{Brunette lady smiling made from beautiful colorful flowers and textured grass and laying in a bed made of grass and flowers}}} \\[4pt]
    \includegraphics[width=0.161\linewidth]{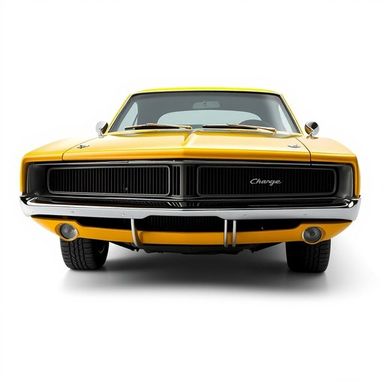} &
    \includegraphics[width=0.161\linewidth]{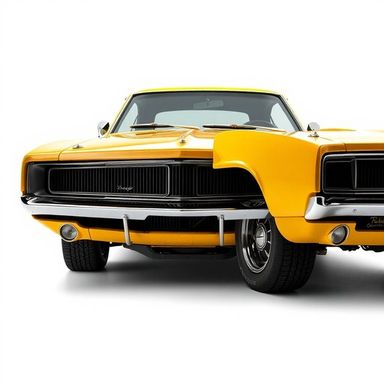} &
    \includegraphics[width=0.161\linewidth]{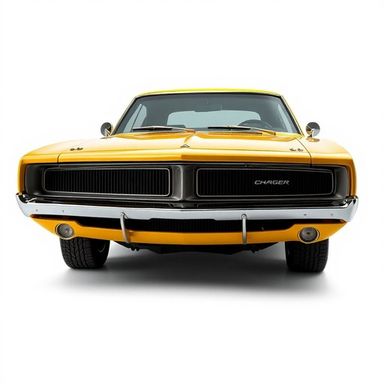} &
    \includegraphics[width=0.161\linewidth]{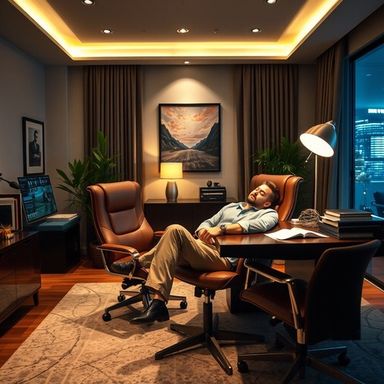} &
    \includegraphics[width=0.161\linewidth]{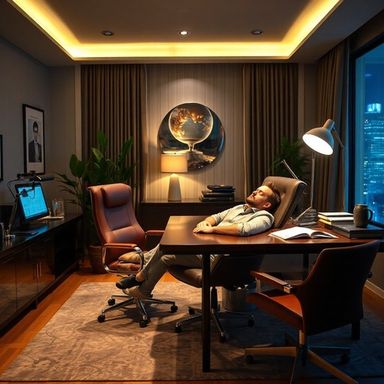} &
    \includegraphics[width=0.161\linewidth]{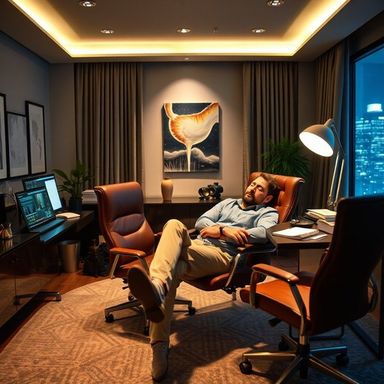} \\
    \multicolumn{3}{c}{\parbox[t]{0.485\linewidth}{\centering\qualprompt{yellow 1969 Dodge Charger, 4k, high resolution, ultra realistic, ultra detailed, steampunk, photo realistic, simple white background, cinematic, hdr, super detailed, extremely detailed}}} & \multicolumn{3}{c}{\parbox[t]{0.485\linewidth}{\centering\qualprompt{at night modern expensive Hollywood house office, the man in the home office on a break taking a nap after working, the male sleeping by his desk in the modern home office, leather chair, high key, nicely arranged desk, cinematic, modern interior}}} \\[4pt]
    \includegraphics[width=0.161\linewidth]{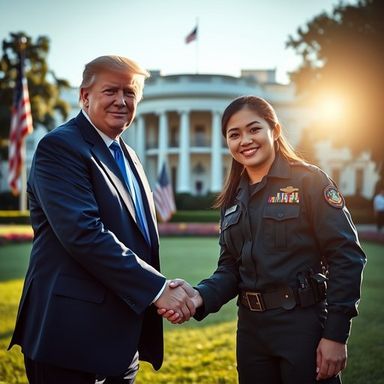} &
    \includegraphics[width=0.161\linewidth]{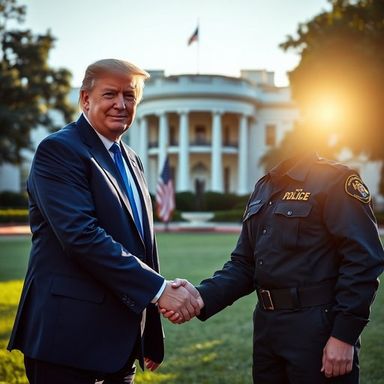} &
    \includegraphics[width=0.161\linewidth]{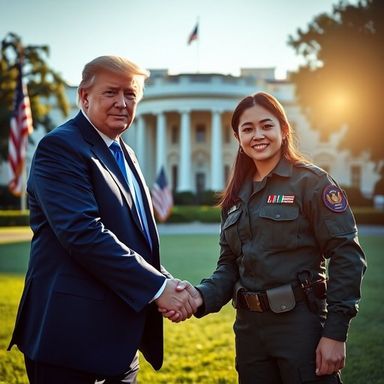} &
    \includegraphics[width=0.161\linewidth]{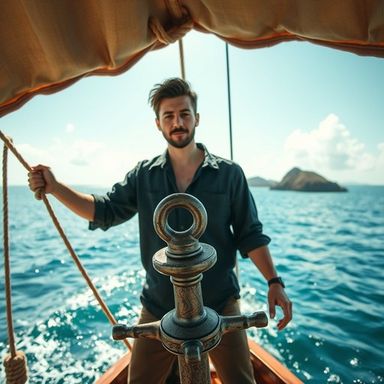} &
    \includegraphics[width=0.161\linewidth]{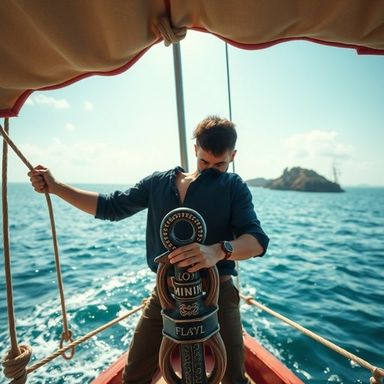} &
    \includegraphics[width=0.161\linewidth]{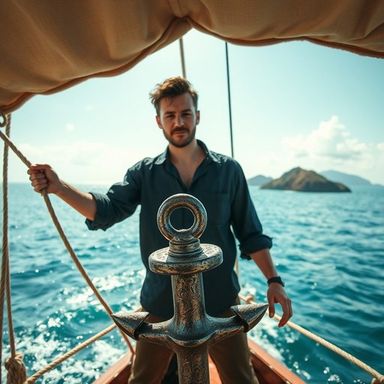} \\
    \multicolumn{3}{c}{\parbox[t]{0.485\linewidth}{\centering\qualprompt{heroic portrait of a female asian beautiful, proud, handsome, weary, strong, heroic lighting, United States Military Law Enforcement Agency military in correct uniforms, shaking hands with President Donald Trump wearing blue suit on the White House~\ldots}}} & \multicolumn{3}{c}{\parbox[t]{0.485\linewidth}{\centering\qualprompt{man hair short and dark on a ship and throws an anchor water a harbor sunshine island in the background life journey be romantic}}} \\[4pt]
  \end{tabular}
  \caption{Qualitative comparison on FLUX.1-schnell with MJHQ prompts, W4A4 INT4, rank 32 (the same prompt and seed for every method).}
  \label{fig:qual-flux-mjhq}
\end{figure*}

\begin{figure*}[t]
  \centering
  \setlength{\tabcolsep}{1pt}\renewcommand{\arraystretch}{0.5}
  \begin{tabular}{@{}cccccc@{}}
    \qualhead{Original} & \qualhead{SVDQuant} & \qualhead{\textbf{Ours}} & \qualhead{Original} & \qualhead{SVDQuant} & \qualhead{\textbf{Ours}} \\
    \includegraphics[width=0.161\linewidth]{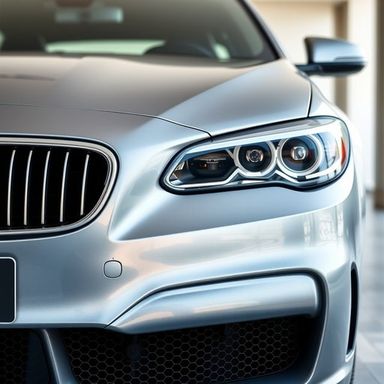} &
    \includegraphics[width=0.161\linewidth]{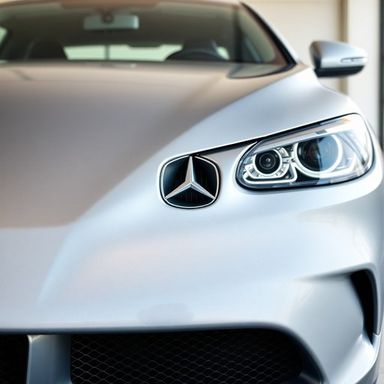} &
    \includegraphics[width=0.161\linewidth]{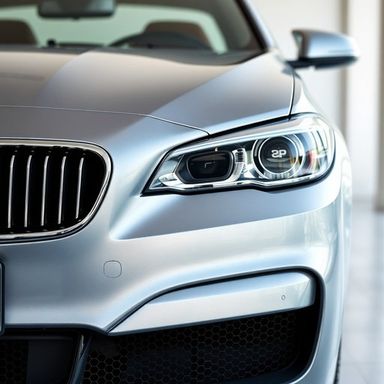} &
    \includegraphics[width=0.161\linewidth]{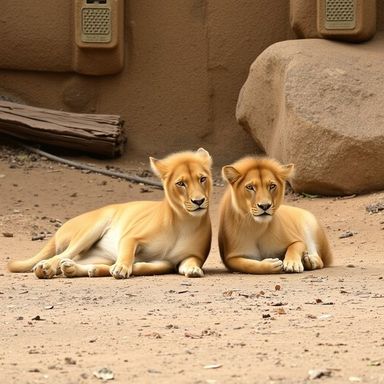} &
    \includegraphics[width=0.161\linewidth]{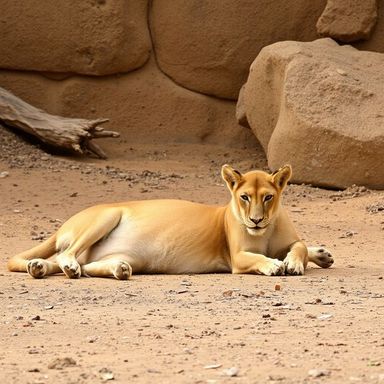} &
    \includegraphics[width=0.161\linewidth]{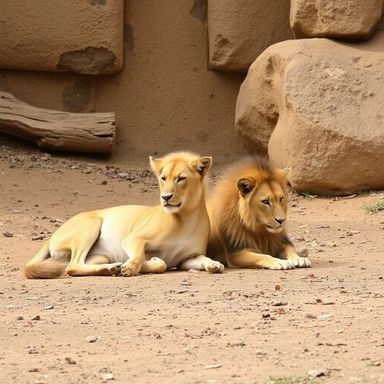} \\
    \multicolumn{3}{c}{\parbox[t]{0.485\linewidth}{\centering\qualprompt{A close up view of the grill of a silver car and the front of the car also.}}} & \multicolumn{3}{c}{\parbox[t]{0.485\linewidth}{\centering\qualprompt{Two animals lying on the ground}}} \\[4pt]
    \includegraphics[width=0.161\linewidth]{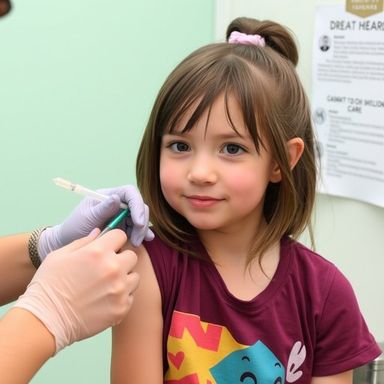} &
    \includegraphics[width=0.161\linewidth]{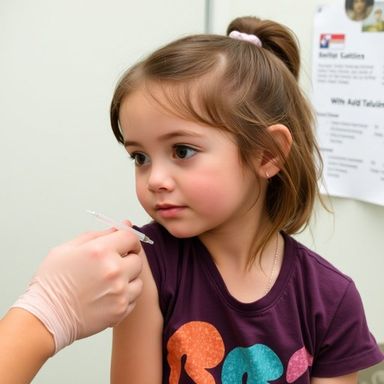} &
    \includegraphics[width=0.161\linewidth]{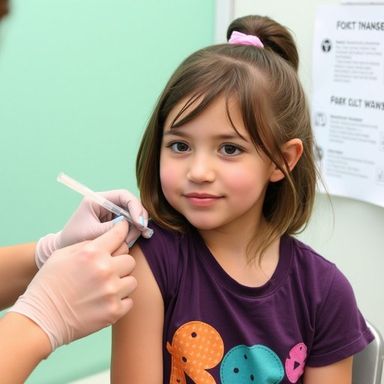} &
    \includegraphics[width=0.161\linewidth]{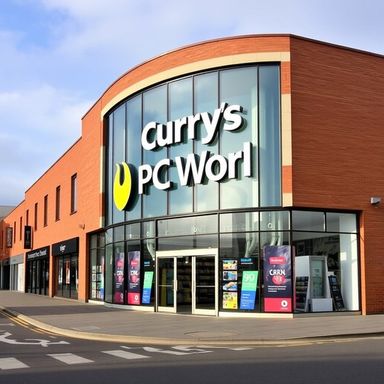} &
    \includegraphics[width=0.161\linewidth]{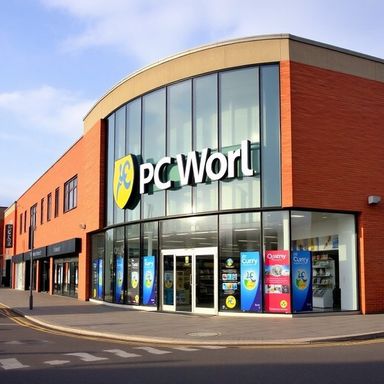} &
    \includegraphics[width=0.161\linewidth]{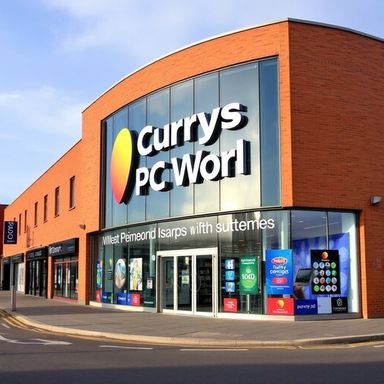} \\
    \multicolumn{3}{c}{\parbox[t]{0.485\linewidth}{\centering\qualprompt{A girl is getting a shot.}}} & \multicolumn{3}{c}{\parbox[t]{0.485\linewidth}{\centering\qualprompt{A building that houses a store called Currys PC World}}} \\[4pt]
    \includegraphics[width=0.161\linewidth]{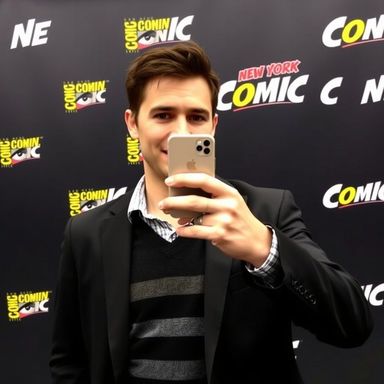} &
    \includegraphics[width=0.161\linewidth]{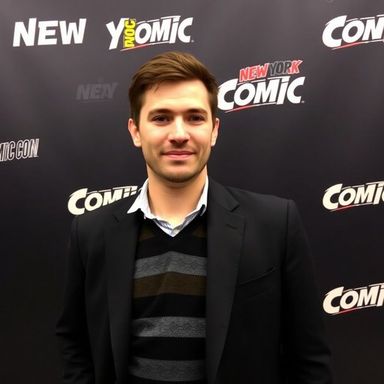} &
    \includegraphics[width=0.161\linewidth]{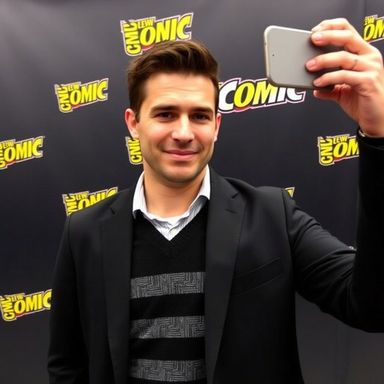} &
    \includegraphics[width=0.161\linewidth]{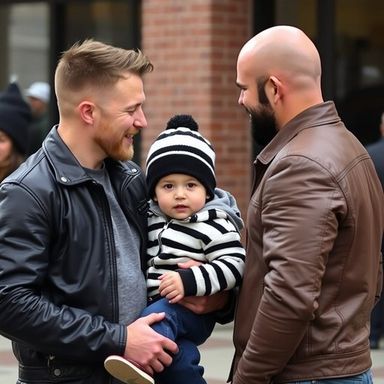} &
    \includegraphics[width=0.161\linewidth]{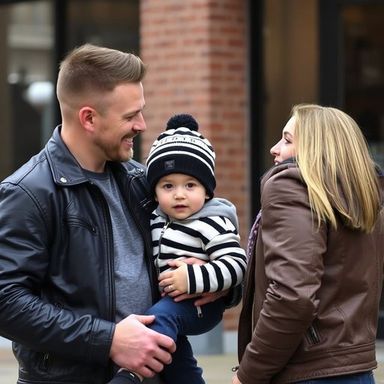} &
    \includegraphics[width=0.161\linewidth]{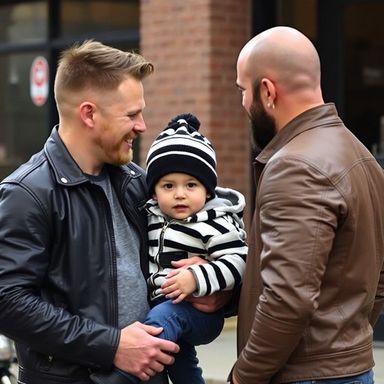} \\
    \multicolumn{3}{c}{\parbox[t]{0.485\linewidth}{\centering\qualprompt{A man wearing a black suit jacket over a black and grey striped sweater with the collar of a button up dress shirt underneath the sweater is holding up a smart phone taking a selfie in front of a black New York Comic Con wall.}}} & \multicolumn{3}{c}{\parbox[t]{0.485\linewidth}{\centering\qualprompt{A pair of men wearing biker jackets and talking. One of the men is holding a little boy who is wearing a black and white striped beanie while his mom looks on, smiling.}}} \\[4pt]
    \includegraphics[width=0.161\linewidth]{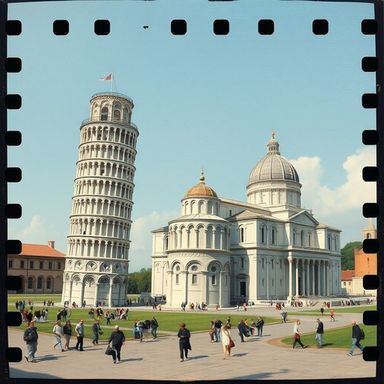} &
    \includegraphics[width=0.161\linewidth]{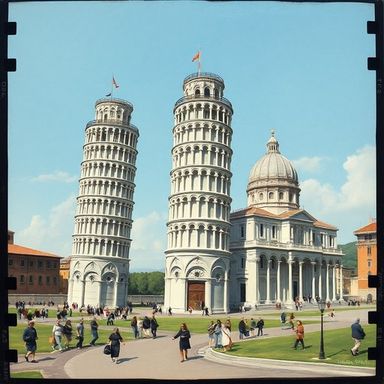} &
    \includegraphics[width=0.161\linewidth]{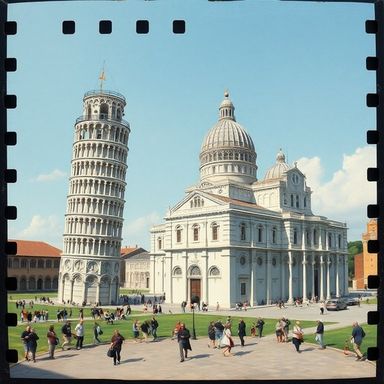} &
    \includegraphics[width=0.161\linewidth]{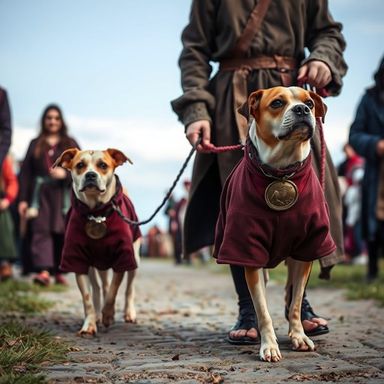} &
    \includegraphics[width=0.161\linewidth]{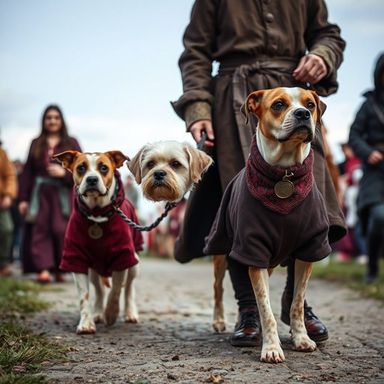} &
    \includegraphics[width=0.161\linewidth]{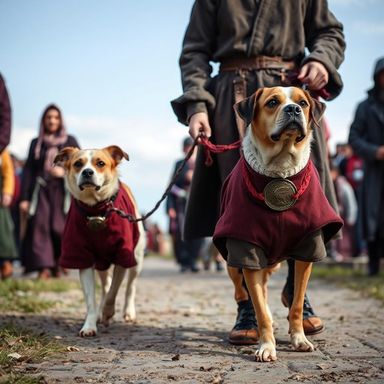} \\
    \multicolumn{3}{c}{\parbox[t]{0.485\linewidth}{\centering\qualprompt{This is a painting of a photo of the Leaning Tower of Pisa and a large white government looking building, with lots of people meandering about. It includes painted in photo film sprocket holes on the top and bottom.}}} & \multicolumn{3}{c}{\parbox[t]{0.485\linewidth}{\centering\qualprompt{People are walking dogs in Medieval clothes, even the dogs are wearing clothes with seals.}}} \\[4pt]
  \end{tabular}
  \caption{Qualitative comparison on FLUX.1-schnell with sDCI prompts, W4A4 INT4, rank 32 (the same prompt and seed for every method).}
  \label{fig:qual-flux-dci}
\end{figure*}

\begin{figure*}[t]
  \centering
  \setlength{\tabcolsep}{1pt}\renewcommand{\arraystretch}{0.5}
  \begin{tabular}{@{}cccccc@{}}
    \qualhead{Original} & \qualhead{SVDQuant} & \qualhead{\textbf{Ours}} & \qualhead{Original} & \qualhead{SVDQuant} & \qualhead{\textbf{Ours}} \\
    \includegraphics[width=0.161\linewidth]{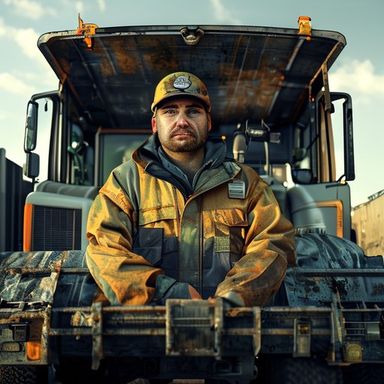} &
    \includegraphics[width=0.161\linewidth]{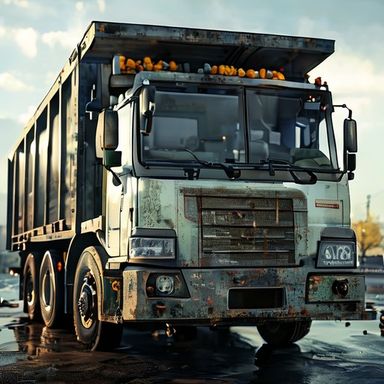} &
    \includegraphics[width=0.161\linewidth]{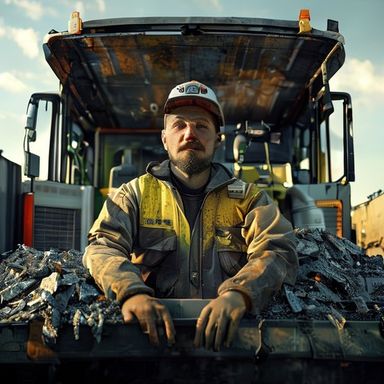} &
    \includegraphics[width=0.161\linewidth]{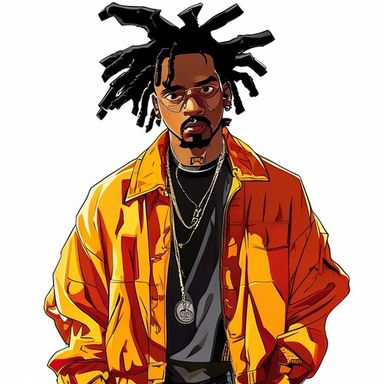} &
    \includegraphics[width=0.161\linewidth]{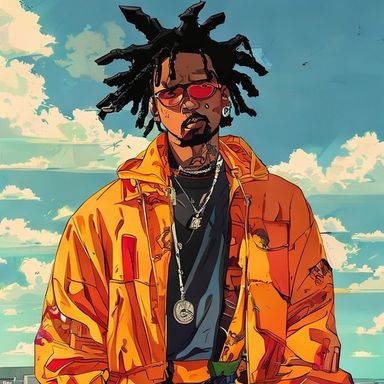} &
    \includegraphics[width=0.161\linewidth]{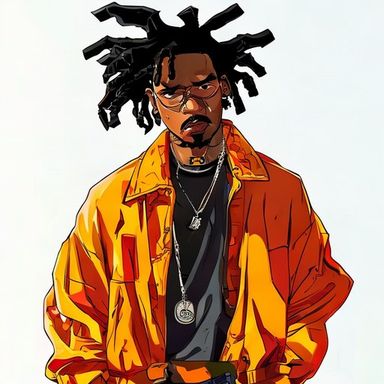} \\
    \multicolumn{3}{c}{\parbox[t]{0.485\linewidth}{\centering\qualprompt{waste management truck driver, photorealistic, film grain, wide format}}} & \multicolumn{3}{c}{\parbox[t]{0.485\linewidth}{\centering\qualprompt{J Cole in the style of dragon ball z, 90s anime artstyle, akira toriyama art}}} \\[4pt]
    \includegraphics[width=0.161\linewidth]{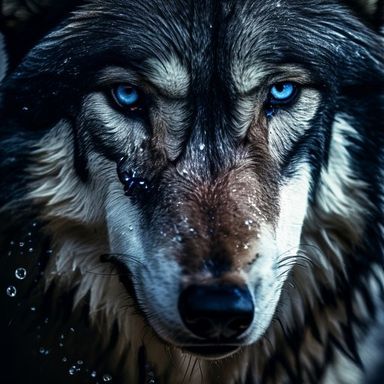} &
    \includegraphics[width=0.161\linewidth]{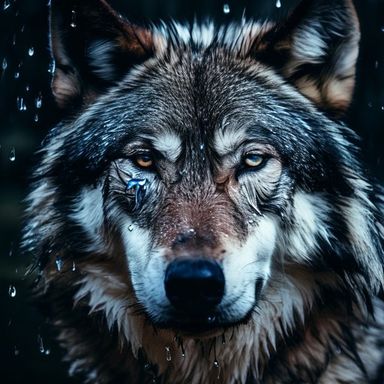} &
    \includegraphics[width=0.161\linewidth]{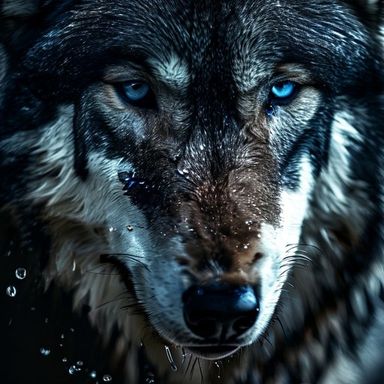} &
    \includegraphics[width=0.161\linewidth]{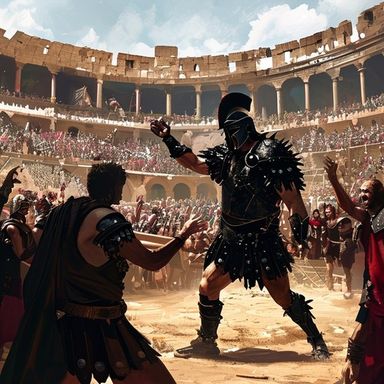} &
    \includegraphics[width=0.161\linewidth]{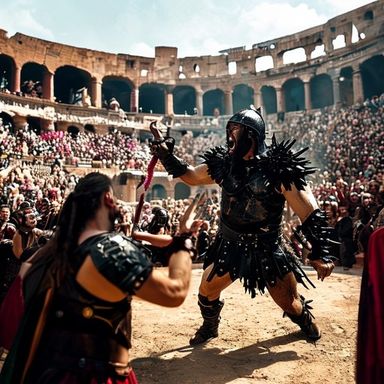} &
    \includegraphics[width=0.161\linewidth]{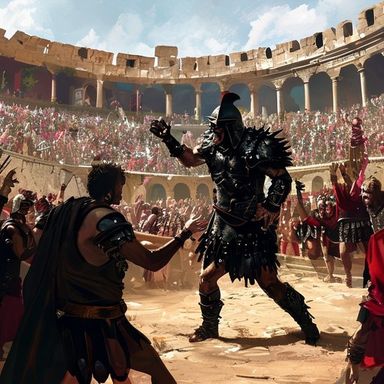} \\
    \multicolumn{3}{c}{\parbox[t]{0.485\linewidth}{\centering\qualprompt{stock image popular. Tears of the wolf trend.}}} & \multicolumn{3}{c}{\parbox[t]{0.485\linewidth}{\centering\qualprompt{view from stands of gladiator pit as enraged barbarian fights dressed in black spiked armor and a bard in the crowd pumps the crowd up}}} \\[4pt]
    \includegraphics[width=0.161\linewidth]{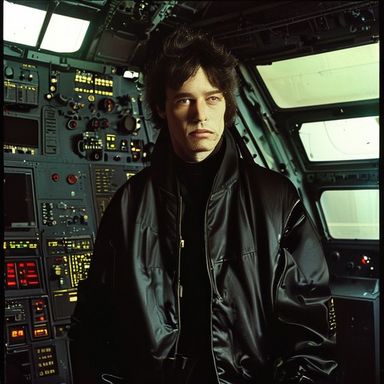} &
    \includegraphics[width=0.161\linewidth]{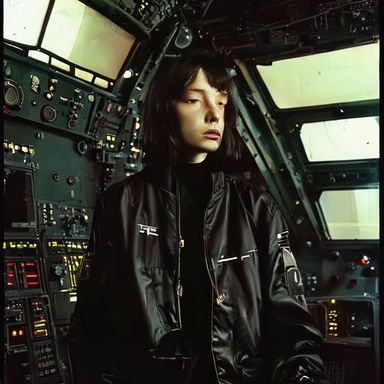} &
    \includegraphics[width=0.161\linewidth]{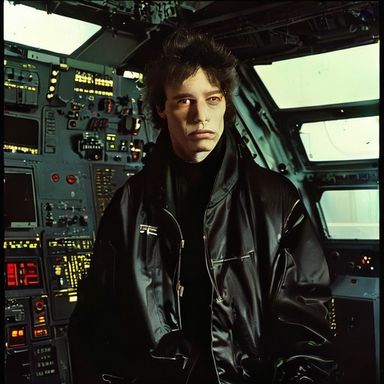} &
    \includegraphics[width=0.161\linewidth]{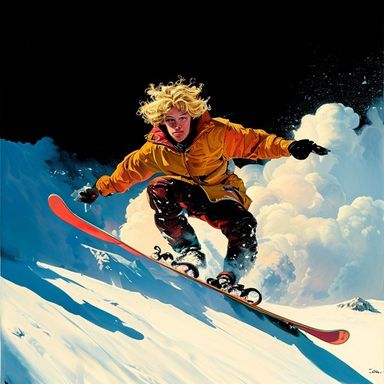} &
    \includegraphics[width=0.161\linewidth]{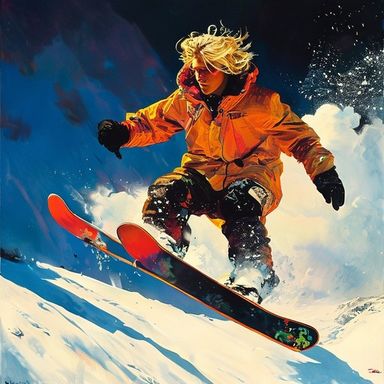} &
    \includegraphics[width=0.161\linewidth]{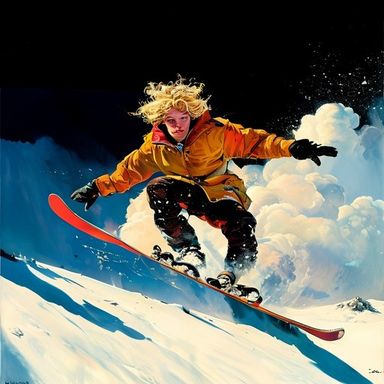} \\
    \multicolumn{3}{c}{\parbox[t]{0.485\linewidth}{\centering\qualprompt{photography, grainy, nan goldin, neuromancer, wearing black bomber jacket, industrial cockpit, cyberpunk, 70s film, color}}} & \multicolumn{3}{c}{\parbox[t]{0.485\linewidth}{\centering\qualprompt{A 90s young male with blond hair wearing ski parka outfit flying through the air on snow skis by Frazetta and Moebius and Nicolas de Stael, puffy clouds, hyperdetailed, Coby Whitmore Bill Sienkiewicz Benjamin West, cinematic lighting, long shadows}}} \\[4pt]
    \includegraphics[width=0.161\linewidth]{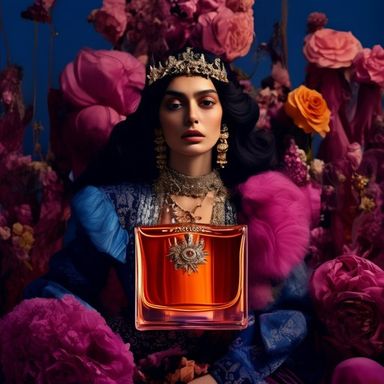} &
    \includegraphics[width=0.161\linewidth]{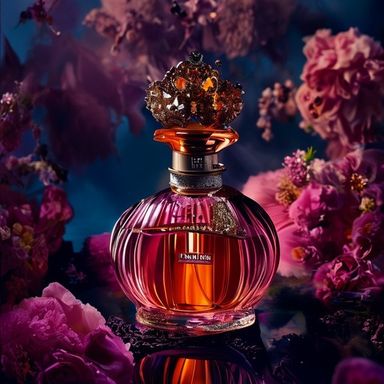} &
    \includegraphics[width=0.161\linewidth]{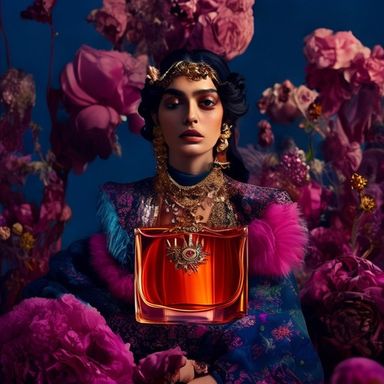} &
    \includegraphics[width=0.161\linewidth]{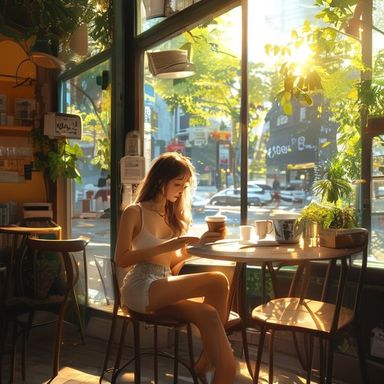} &
    \includegraphics[width=0.161\linewidth]{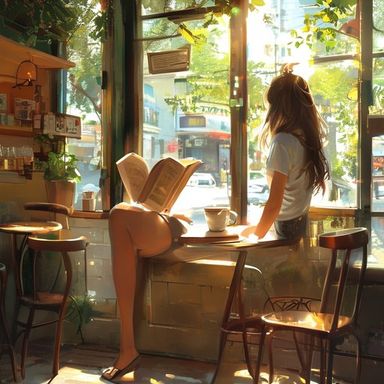} &
    \includegraphics[width=0.161\linewidth]{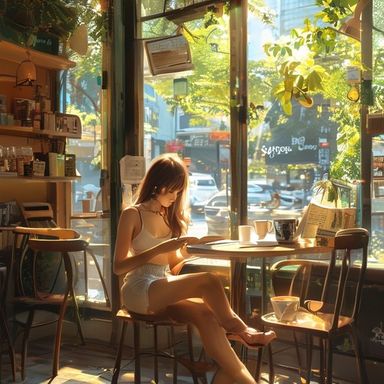} \\
    \multicolumn{3}{c}{\parbox[t]{0.485\linewidth}{\centering\qualprompt{dolce gabbana perfume commercial in pakistan, in the style of dark skyblue and light magenta, kitsch and camp charm, queencore, andrzej sykut, kati horna, dark gold and orange, matte photo}}} & \multicolumn{3}{c}{\parbox[t]{0.485\linewidth}{\centering\qualprompt{in a coffee shop at the corner of cross road, beautiful girl having coffee, reading book in the morning, a sunny day. Calm, peaceful, bright light. Short pants, short uppers, nice figure through sunlight. the most enjoyable scene for the beginning~\ldots}}} \\[4pt]
  \end{tabular}
  \caption{Qualitative comparison on SANA-1.6B with MJHQ prompts, W4A4 INT4, rank 32 (the same prompt and seed for every method).}
  \label{fig:qual-sana-mjhq}
\end{figure*}

\begin{figure*}[t]
  \centering
  \setlength{\tabcolsep}{1pt}\renewcommand{\arraystretch}{0.5}
  \begin{tabular}{@{}cccccc@{}}
    \qualhead{Original} & \qualhead{SVDQuant} & \qualhead{\textbf{Ours}} & \qualhead{Original} & \qualhead{SVDQuant} & \qualhead{\textbf{Ours}} \\
    \includegraphics[width=0.161\linewidth]{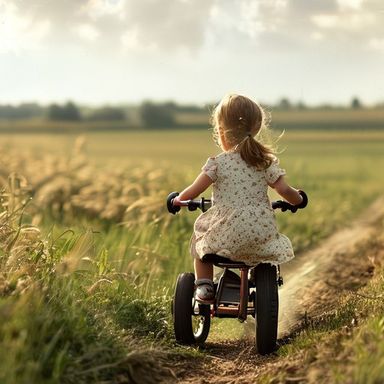} &
    \includegraphics[width=0.161\linewidth]{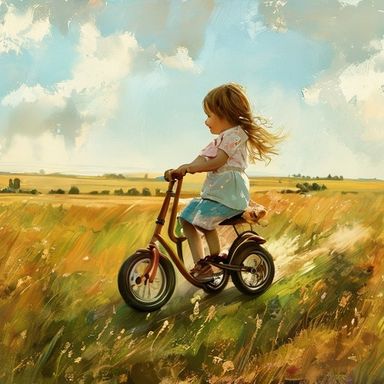} &
    \includegraphics[width=0.161\linewidth]{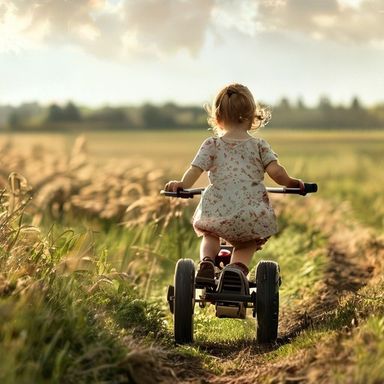} &
    \includegraphics[width=0.161\linewidth]{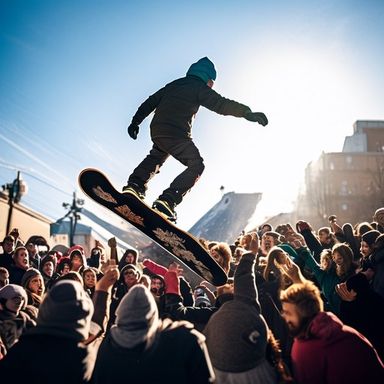} &
    \includegraphics[width=0.161\linewidth]{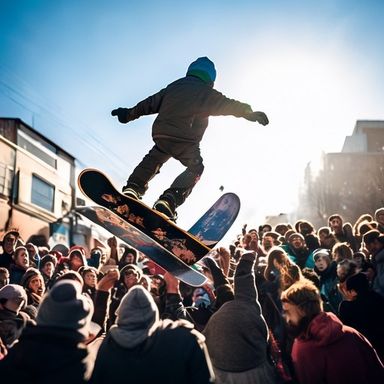} &
    \includegraphics[width=0.161\linewidth]{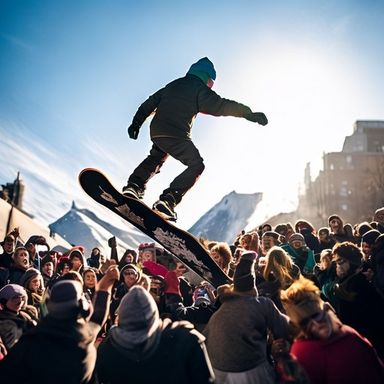} \\
    \multicolumn{3}{c}{\parbox[t]{0.485\linewidth}{\centering\qualprompt{A female child is seen riding on a tricycle near a large field.}}} & \multicolumn{3}{c}{\parbox[t]{0.485\linewidth}{\centering\qualprompt{A person riding a snowboard grinds down a rail in front of a crowd of people.}}} \\[4pt]
    \includegraphics[width=0.161\linewidth]{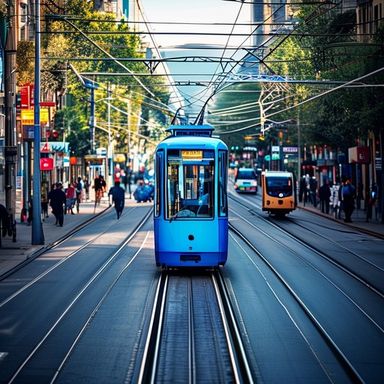} &
    \includegraphics[width=0.161\linewidth]{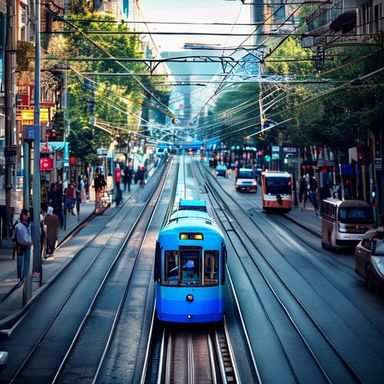} &
    \includegraphics[width=0.161\linewidth]{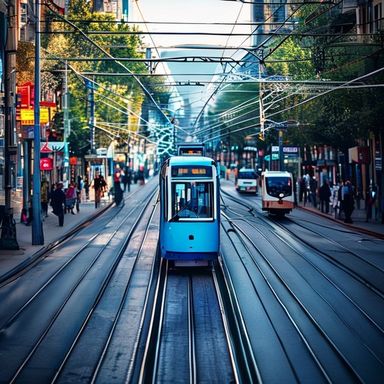} &
    \includegraphics[width=0.161\linewidth]{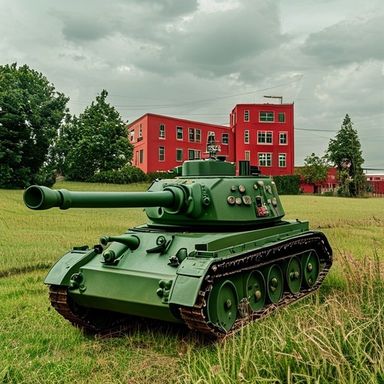} &
    \includegraphics[width=0.161\linewidth]{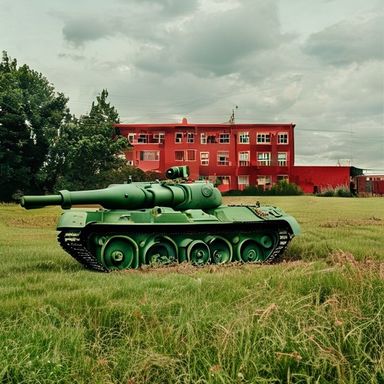} &
    \includegraphics[width=0.161\linewidth]{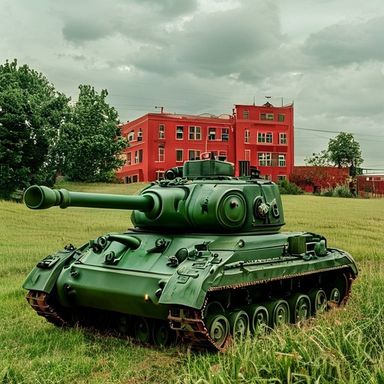} \\
    \multicolumn{3}{c}{\parbox[t]{0.485\linewidth}{\centering\qualprompt{A blue tram can be seen traveling on a straight track in the street. The street appears to be very busy.}}} & \multicolumn{3}{c}{\parbox[t]{0.485\linewidth}{\centering\qualprompt{A green old style tank is located on a dire filed inside a lawn with a red building in the back.}}} \\[4pt]
    \includegraphics[width=0.161\linewidth]{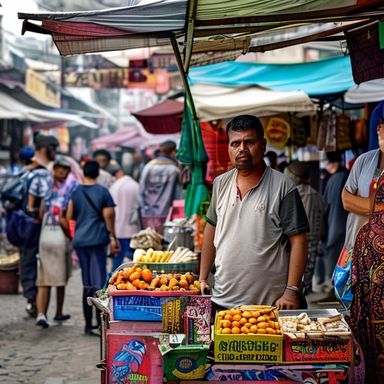} &
    \includegraphics[width=0.161\linewidth]{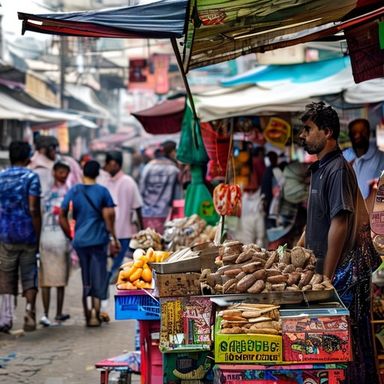} &
    \includegraphics[width=0.161\linewidth]{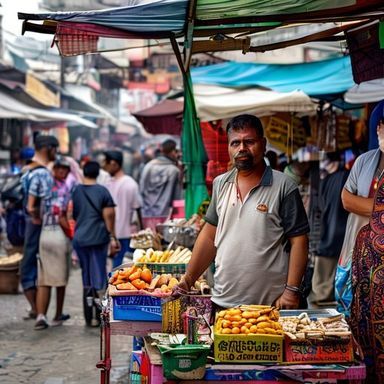} &
    \includegraphics[width=0.161\linewidth]{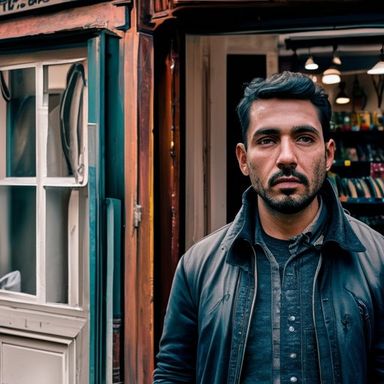} &
    \includegraphics[width=0.161\linewidth]{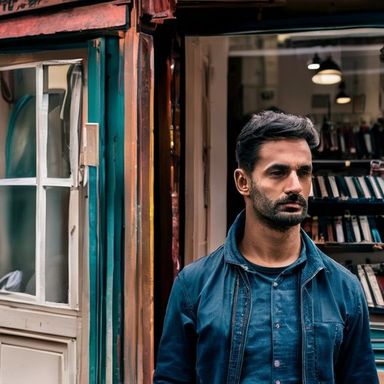} &
    \includegraphics[width=0.161\linewidth]{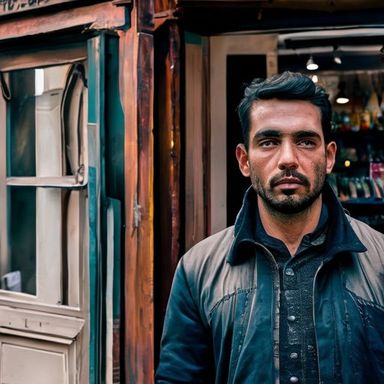} \\
    \multicolumn{3}{c}{\parbox[t]{0.485\linewidth}{\centering\qualprompt{A street vendor stands behind a stall in the foreground. More vendors and people can be seen in the background.}}} & \multicolumn{3}{c}{\parbox[t]{0.485\linewidth}{\centering\qualprompt{A close up look of a shop with a man in front of it and there is another opening on the left}}} \\[4pt]
    \includegraphics[width=0.161\linewidth]{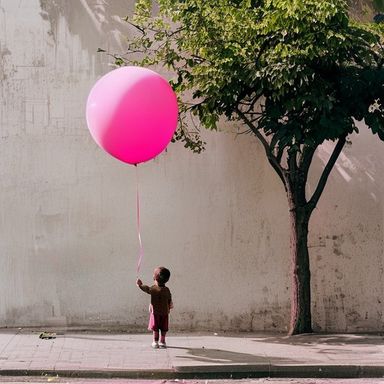} &
    \includegraphics[width=0.161\linewidth]{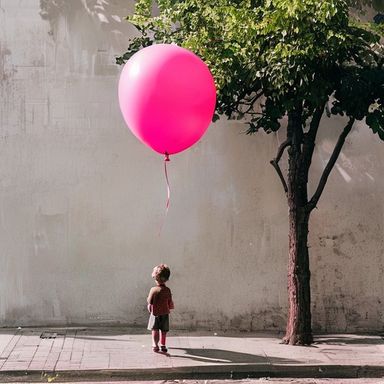} &
    \includegraphics[width=0.161\linewidth]{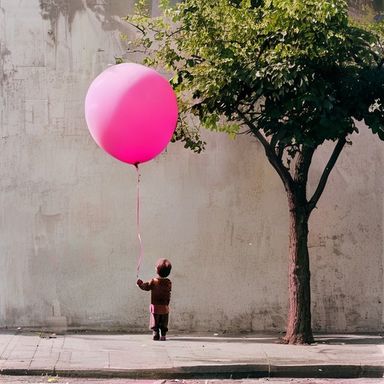} &
    \includegraphics[width=0.161\linewidth]{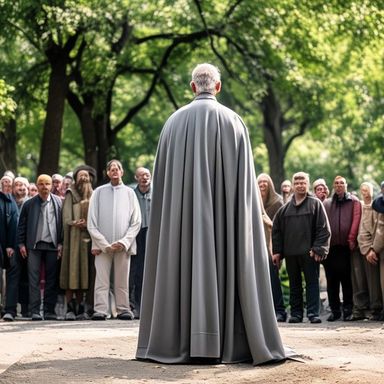} &
    \includegraphics[width=0.161\linewidth]{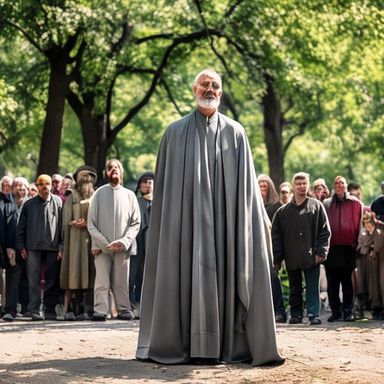} &
    \includegraphics[width=0.161\linewidth]{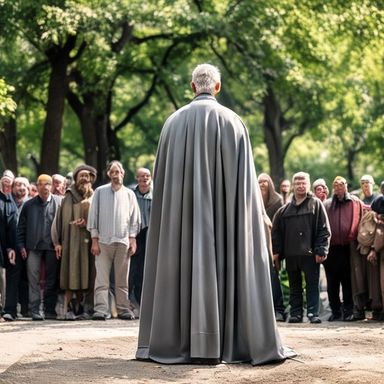} \\
    \multicolumn{3}{c}{\parbox[t]{0.485\linewidth}{\centering\qualprompt{A child faces forward holding a pink balloon in front of a wall. At right, a tree stands over a sidewalk and in front of a building.}}} & \multicolumn{3}{c}{\parbox[t]{0.485\linewidth}{\centering\qualprompt{Several people can be seen standing in front of a preacher wearing a long gray robe. There are trees in the background.}}} \\[4pt]
  \end{tabular}
  \caption{Qualitative comparison on SANA-1.6B with sDCI prompts, W4A4 INT4, rank 32 (the same prompt and seed for every method).}
  \label{fig:qual-sana-dci}
\end{figure*}

\begin{figure*}[t]
  \centering
  \setlength{\tabcolsep}{1pt}\renewcommand{\arraystretch}{0.5}
  \begin{tabular}{@{}ccccc@{}}
    \multicolumn{5}{c}{\parbox{0.97\linewidth}{\centering\qualprompt{A corgi's head depicted as an explosion of a nebula}}} \\[2pt]
    & \qualframe{frame 1} & \qualframe{frame 6} & \qualframe{frame 11} & \qualframe{frame 16} \\
    \qualmethod{Original}{0.237} & \includegraphics[width=0.237\linewidth]{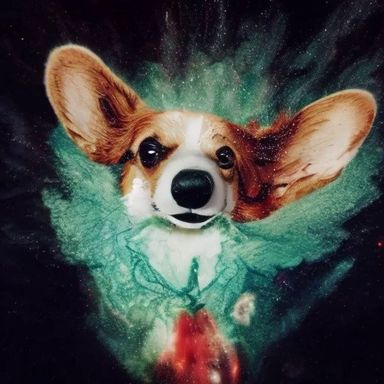} & \includegraphics[width=0.237\linewidth]{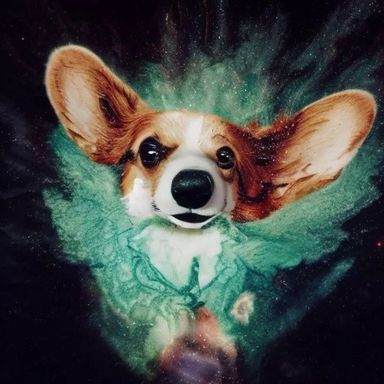} & \includegraphics[width=0.237\linewidth]{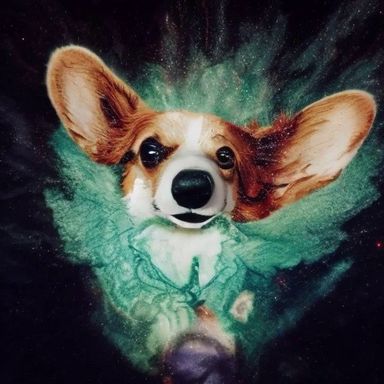} & \includegraphics[width=0.237\linewidth]{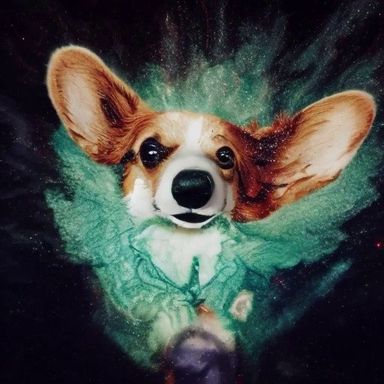} \\
    \qualmethod{ViDiT-Q}{0.237} & \includegraphics[width=0.237\linewidth]{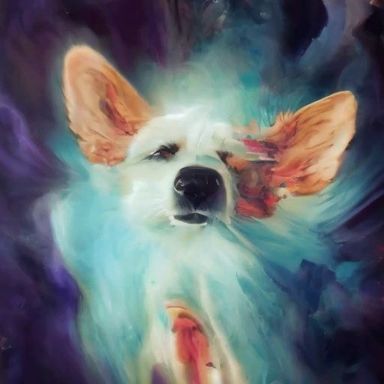} & \includegraphics[width=0.237\linewidth]{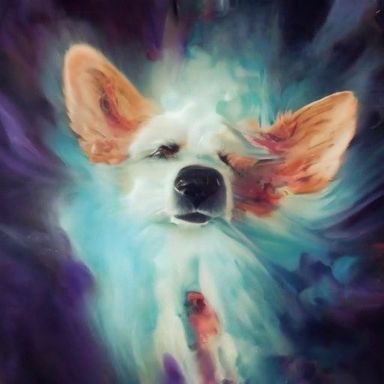} & \includegraphics[width=0.237\linewidth]{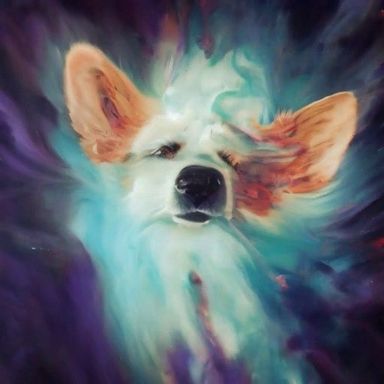} & \includegraphics[width=0.237\linewidth]{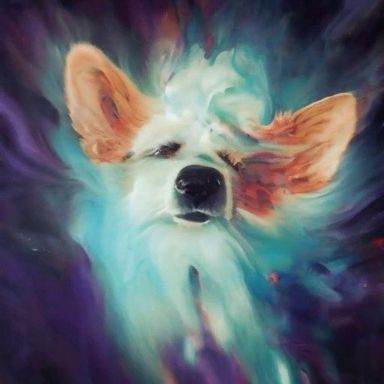} \\
    \qualmethod{ViDiT-Q + \textbf{Ours}}{0.237} & \includegraphics[width=0.237\linewidth]{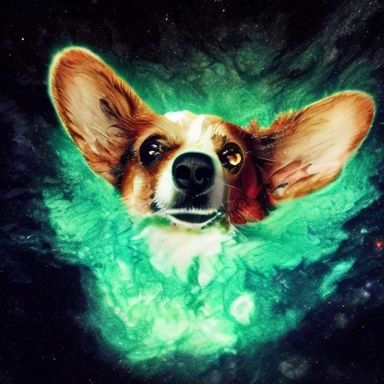} & \includegraphics[width=0.237\linewidth]{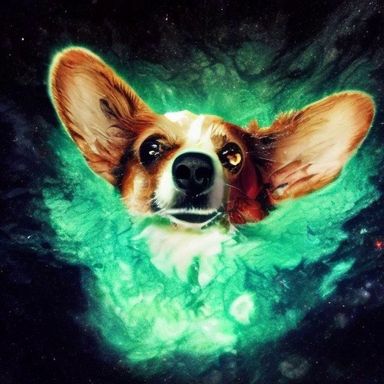} & \includegraphics[width=0.237\linewidth]{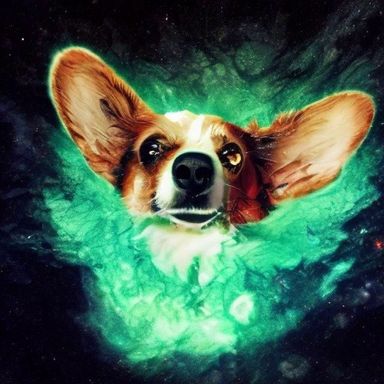} & \includegraphics[width=0.237\linewidth]{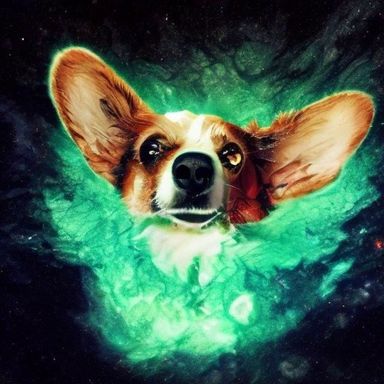} \\
  \end{tabular}\\[6pt]
  \caption{Qualitative comparison on Open-Sora 1.0 ($512\times512$, 16 frames), W4A8 with ViDiT-Q's timestep-wise mixed precision (the same frames of each video, sampled across the clip). (Part 1 of 5.)}
  \label{fig:qual-opensora10}
\end{figure*}

\begin{figure*}[t]
  \centering
  \setlength{\tabcolsep}{1pt}\renewcommand{\arraystretch}{0.5}
  \begin{tabular}{@{}ccccc@{}}
    \multicolumn{5}{c}{\parbox{0.97\linewidth}{\centering\qualprompt{A confused panda in calculus class}}} \\[2pt]
    & \qualframe{frame 1} & \qualframe{frame 6} & \qualframe{frame 11} & \qualframe{frame 16} \\
    \qualmethod{Original}{0.237} & \includegraphics[width=0.237\linewidth]{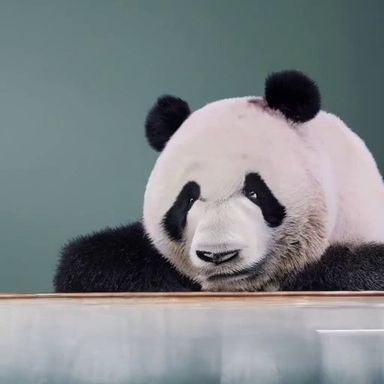} & \includegraphics[width=0.237\linewidth]{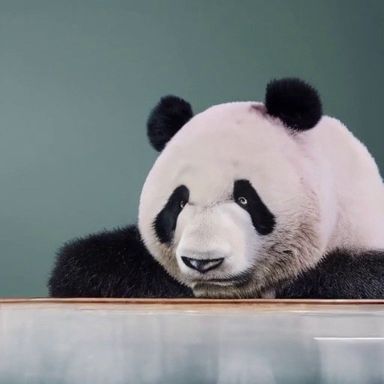} & \includegraphics[width=0.237\linewidth]{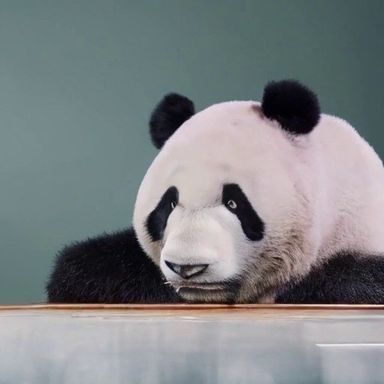} & \includegraphics[width=0.237\linewidth]{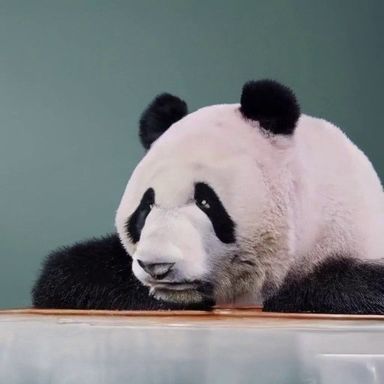} \\
    \qualmethod{ViDiT-Q}{0.237} & \includegraphics[width=0.237\linewidth]{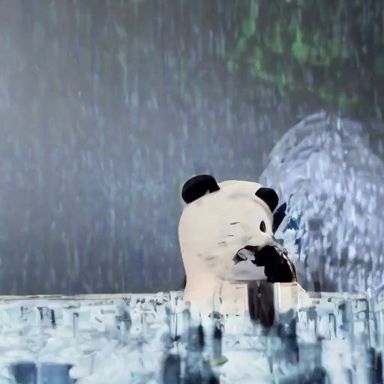} & \includegraphics[width=0.237\linewidth]{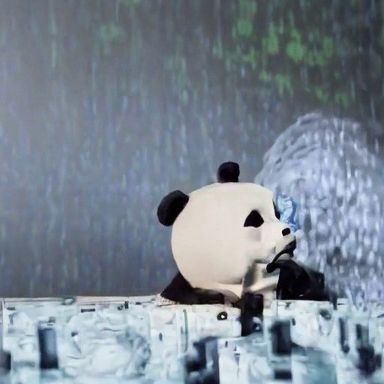} & \includegraphics[width=0.237\linewidth]{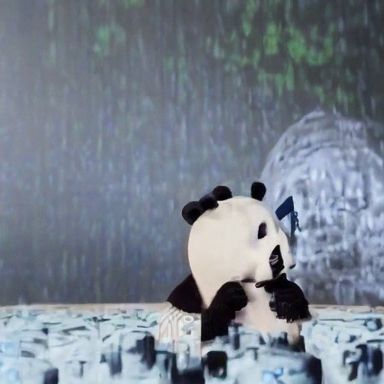} & \includegraphics[width=0.237\linewidth]{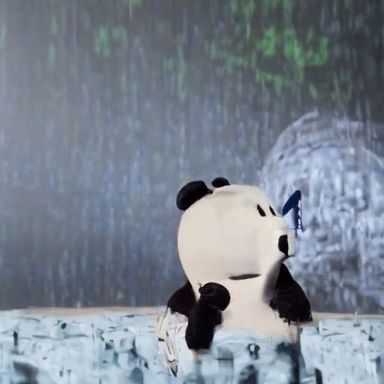} \\
    \qualmethod{ViDiT-Q + \textbf{Ours}}{0.237} & \includegraphics[width=0.237\linewidth]{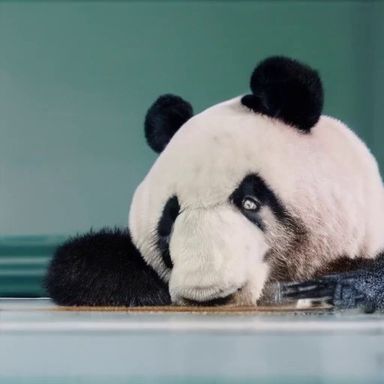} & \includegraphics[width=0.237\linewidth]{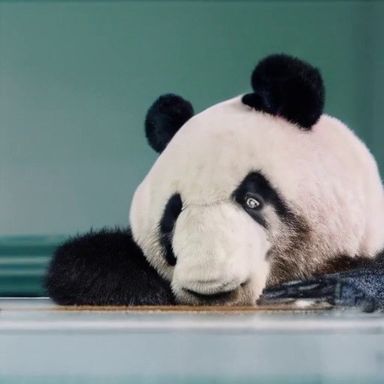} & \includegraphics[width=0.237\linewidth]{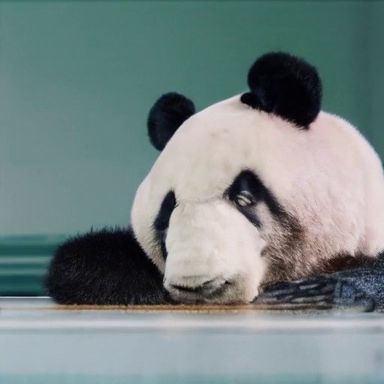} & \includegraphics[width=0.237\linewidth]{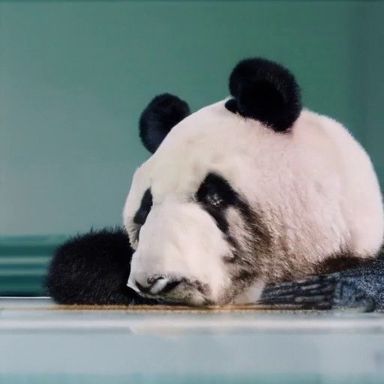} \\
  \end{tabular}\\[6pt]
  \caption{Qualitative comparison on Open-Sora 1.0 ($512\times512$, 16 frames), W4A8 with ViDiT-Q's timestep-wise mixed precision (the same frames of each video, sampled across the clip). (Part 2 of 5.)}
  \label{fig:qual-opensora10-2}
\end{figure*}

\begin{figure*}[t]
  \centering
  \setlength{\tabcolsep}{1pt}\renewcommand{\arraystretch}{0.5}
  \begin{tabular}{@{}ccccc@{}}
    \multicolumn{5}{c}{\parbox{0.97\linewidth}{\centering\qualprompt{A cat wearing sunglasses at a pool}}} \\[2pt]
    & \qualframe{frame 1} & \qualframe{frame 6} & \qualframe{frame 11} & \qualframe{frame 16} \\
    \qualmethod{Original}{0.237} & \includegraphics[width=0.237\linewidth]{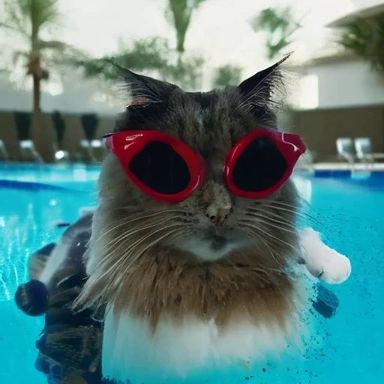} & \includegraphics[width=0.237\linewidth]{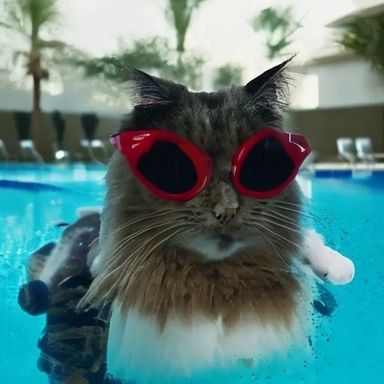} & \includegraphics[width=0.237\linewidth]{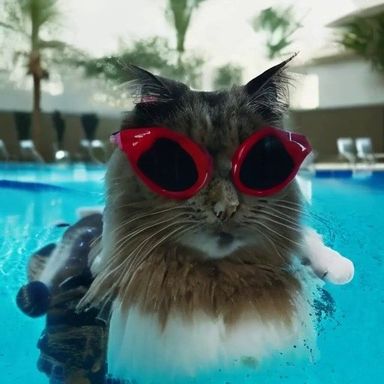} & \includegraphics[width=0.237\linewidth]{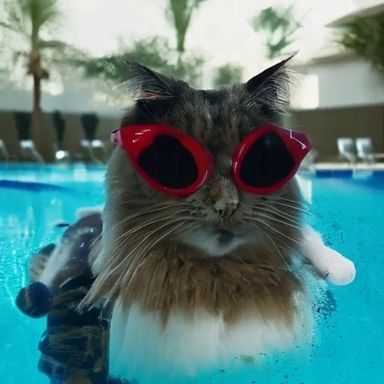} \\
    \qualmethod{ViDiT-Q}{0.237} & \includegraphics[width=0.237\linewidth]{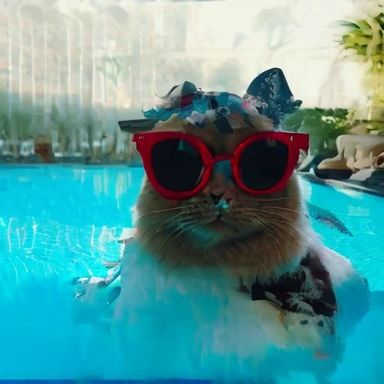} & \includegraphics[width=0.237\linewidth]{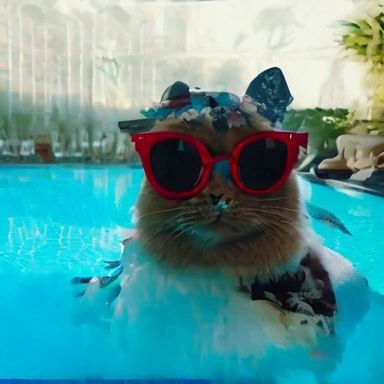} & \includegraphics[width=0.237\linewidth]{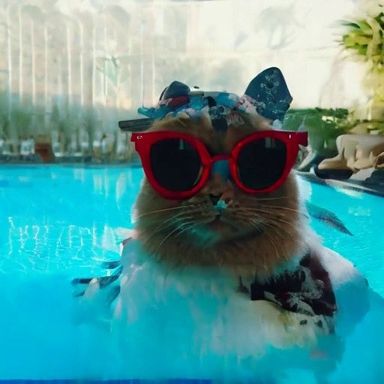} & \includegraphics[width=0.237\linewidth]{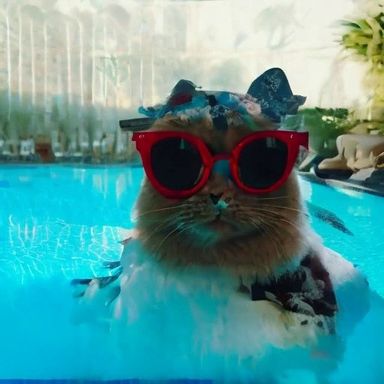} \\
    \qualmethod{ViDiT-Q + \textbf{Ours}}{0.237} & \includegraphics[width=0.237\linewidth]{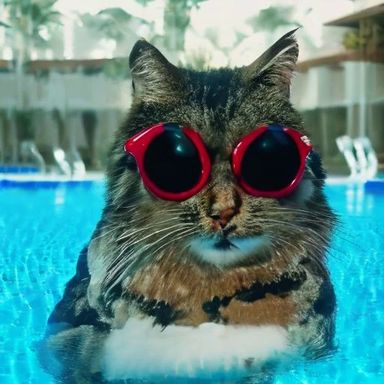} & \includegraphics[width=0.237\linewidth]{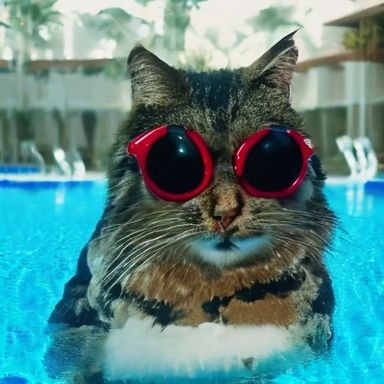} & \includegraphics[width=0.237\linewidth]{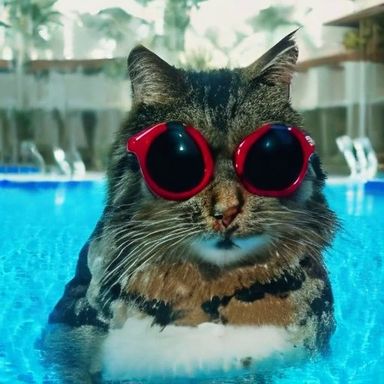} & \includegraphics[width=0.237\linewidth]{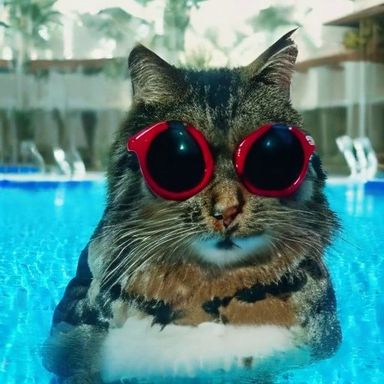} \\
  \end{tabular}\\[6pt]
  \caption{Qualitative comparison on Open-Sora 1.0 ($512\times512$, 16 frames), W4A8 with ViDiT-Q's timestep-wise mixed precision (the same frames of each video, sampled across the clip). (Part 3 of 5.)}
  \label{fig:qual-opensora10-3}
\end{figure*}

\begin{figure*}[t]
  \centering
  \setlength{\tabcolsep}{1pt}\renewcommand{\arraystretch}{0.5}
  \begin{tabular}{@{}ccccc@{}}
    \multicolumn{5}{c}{\parbox{0.97\linewidth}{\centering\qualprompt{A super robot protecting city}}} \\[2pt]
    & \qualframe{frame 1} & \qualframe{frame 6} & \qualframe{frame 11} & \qualframe{frame 16} \\
    \qualmethod{Original}{0.237} & \includegraphics[width=0.237\linewidth]{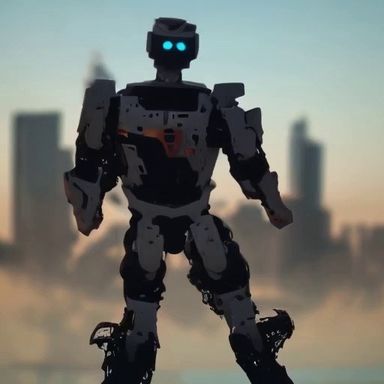} & \includegraphics[width=0.237\linewidth]{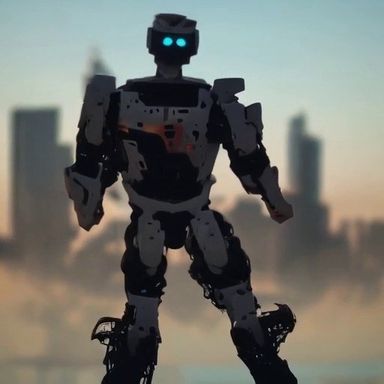} & \includegraphics[width=0.237\linewidth]{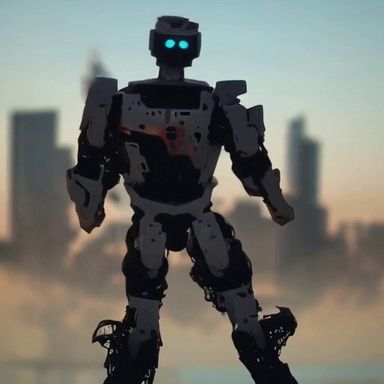} & \includegraphics[width=0.237\linewidth]{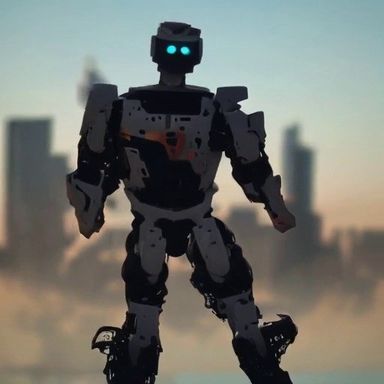} \\
    \qualmethod{ViDiT-Q}{0.237} & \includegraphics[width=0.237\linewidth]{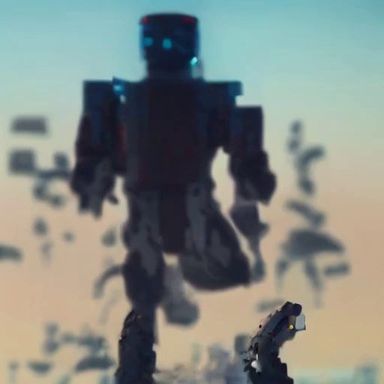} & \includegraphics[width=0.237\linewidth]{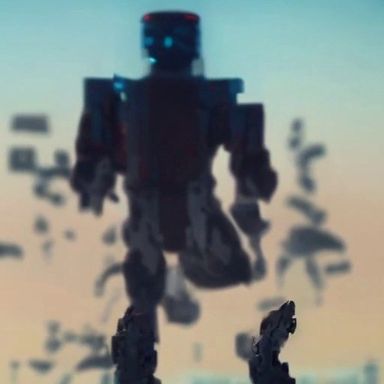} & \includegraphics[width=0.237\linewidth]{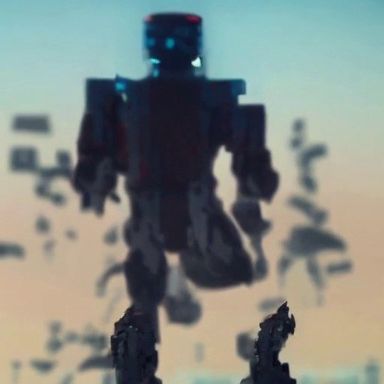} & \includegraphics[width=0.237\linewidth]{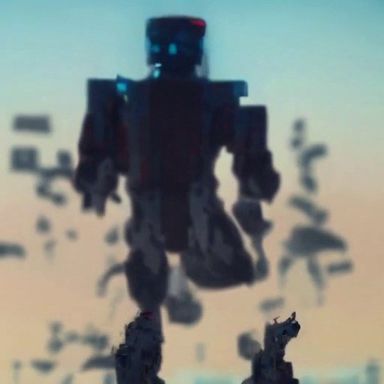} \\
    \qualmethod{ViDiT-Q + \textbf{Ours}}{0.237} & \includegraphics[width=0.237\linewidth]{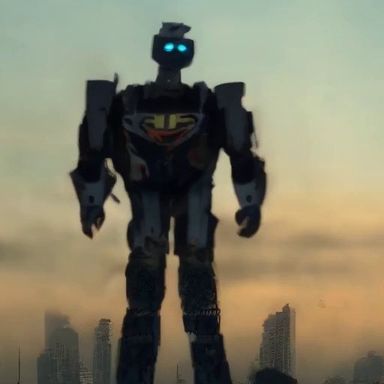} & \includegraphics[width=0.237\linewidth]{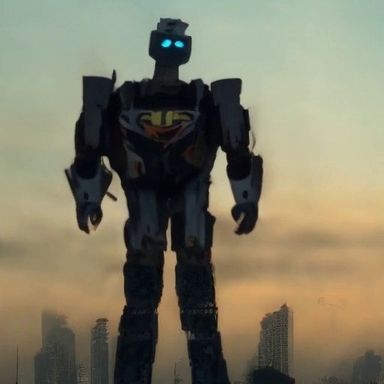} & \includegraphics[width=0.237\linewidth]{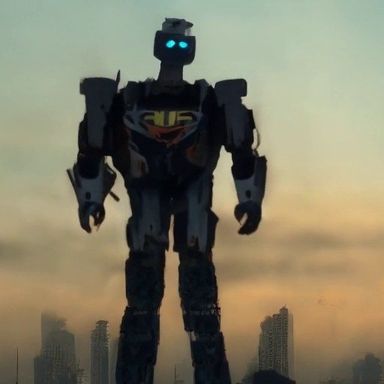} & \includegraphics[width=0.237\linewidth]{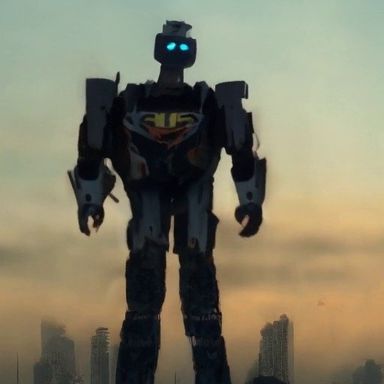} \\
  \end{tabular}\\[6pt]
  \caption{Qualitative comparison on Open-Sora 1.0 ($512\times512$, 16 frames), W4A8 with ViDiT-Q's timestep-wise mixed precision (the same frames of each video, sampled across the clip). (Part 4 of 5.)}
  \label{fig:qual-opensora10-4}
\end{figure*}

\begin{figure*}[t]
  \centering
  \setlength{\tabcolsep}{1pt}\renewcommand{\arraystretch}{0.5}
  \begin{tabular}{@{}ccccc@{}}
    \multicolumn{5}{c}{\parbox{0.97\linewidth}{\centering\qualprompt{A car moving slowly on an empty street, rainy evening}}} \\[2pt]
    & \qualframe{frame 1} & \qualframe{frame 6} & \qualframe{frame 11} & \qualframe{frame 16} \\
    \qualmethod{Original}{0.237} & \includegraphics[width=0.237\linewidth]{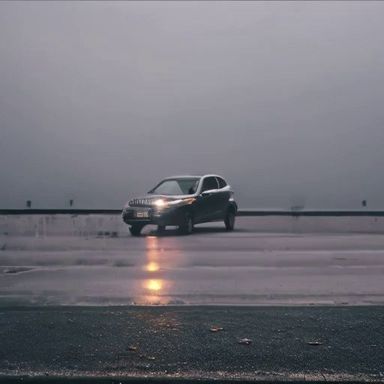} & \includegraphics[width=0.237\linewidth]{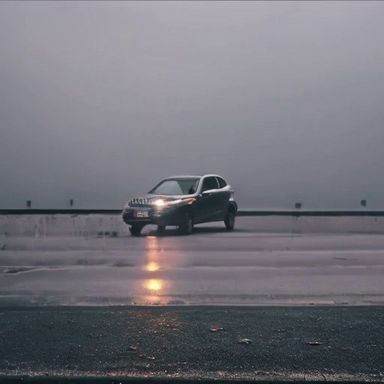} & \includegraphics[width=0.237\linewidth]{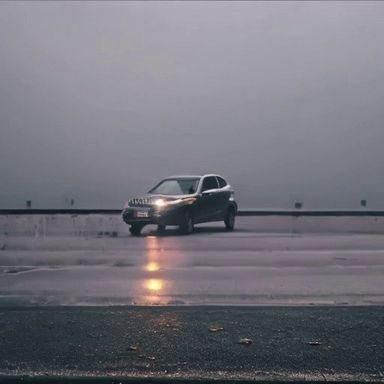} & \includegraphics[width=0.237\linewidth]{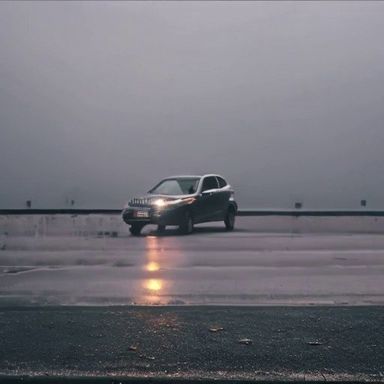} \\
    \qualmethod{ViDiT-Q}{0.237} & \includegraphics[width=0.237\linewidth]{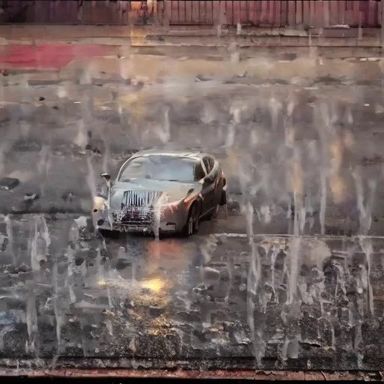} & \includegraphics[width=0.237\linewidth]{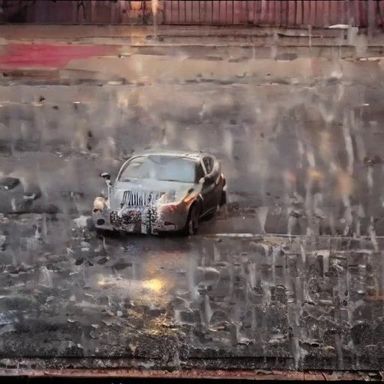} & \includegraphics[width=0.237\linewidth]{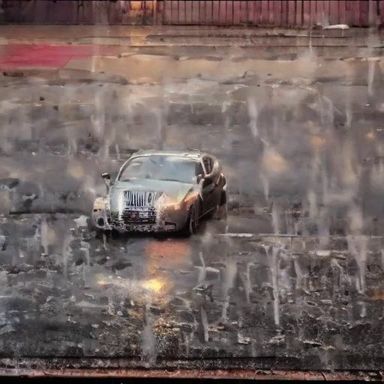} & \includegraphics[width=0.237\linewidth]{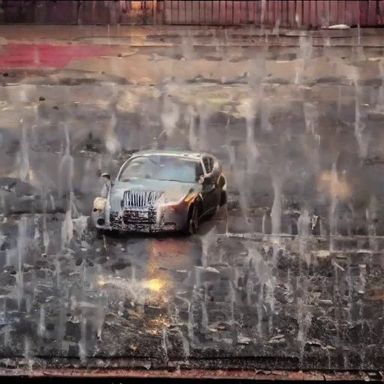} \\
    \qualmethod{ViDiT-Q + \textbf{Ours}}{0.237} & \includegraphics[width=0.237\linewidth]{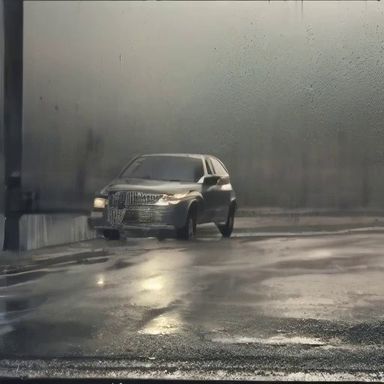} & \includegraphics[width=0.237\linewidth]{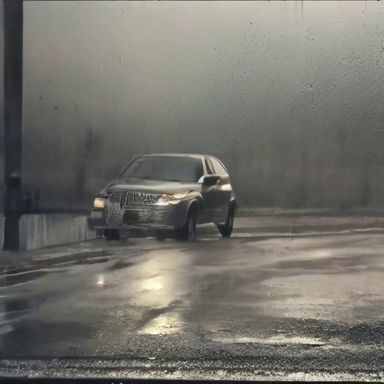} & \includegraphics[width=0.237\linewidth]{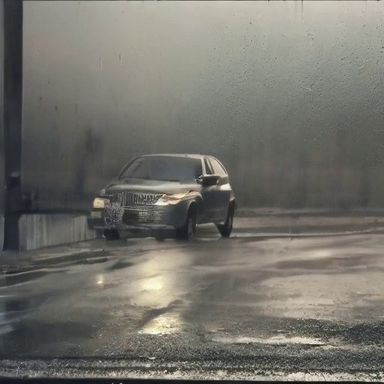} & \includegraphics[width=0.237\linewidth]{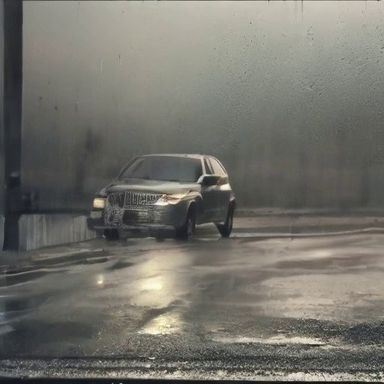} \\
  \end{tabular}\\[6pt]
  \caption{Qualitative comparison on Open-Sora 1.0 ($512\times512$, 16 frames), W4A8 with ViDiT-Q's timestep-wise mixed precision (the same frames of each video, sampled across the clip). (Part 5 of 5.)}
  \label{fig:qual-opensora10-5}
\end{figure*}

\begin{figure*}[t]
  \centering
  \setlength{\tabcolsep}{1pt}\renewcommand{\arraystretch}{0.5}
  \begin{tabular}{@{}ccccc@{}}
    \multicolumn{5}{c}{\parbox{0.97\linewidth}{\centering\qualprompt{A koala bear playing piano in the forest.}}} \\[2pt]
    & \qualframe{frame 1} & \qualframe{frame 28} & \qualframe{frame 54} & \qualframe{frame 81} \\
    \qualmethod{Original}{0.137} & \includegraphics[width=0.237\linewidth]{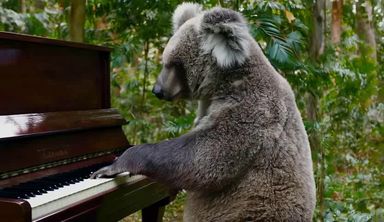} & \includegraphics[width=0.237\linewidth]{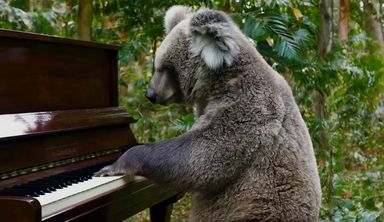} & \includegraphics[width=0.237\linewidth]{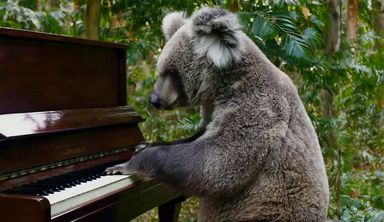} & \includegraphics[width=0.237\linewidth]{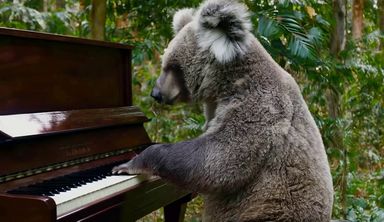} \\
    \qualmethod{SVDQuant}{0.137} & \includegraphics[width=0.237\linewidth]{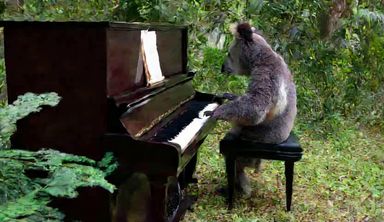} & \includegraphics[width=0.237\linewidth]{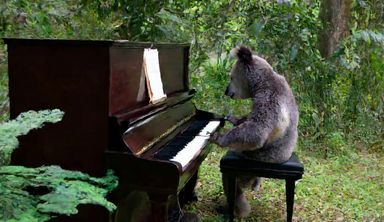} & \includegraphics[width=0.237\linewidth]{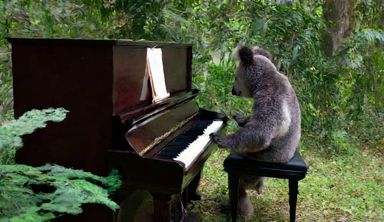} & \includegraphics[width=0.237\linewidth]{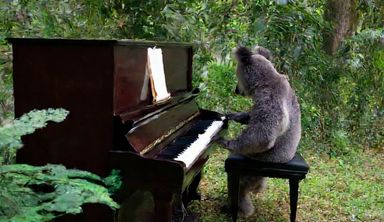} \\
    \qualmethod{\textbf{Ours}}{0.137} & \includegraphics[width=0.237\linewidth]{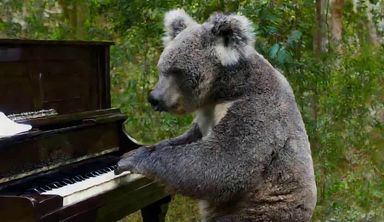} & \includegraphics[width=0.237\linewidth]{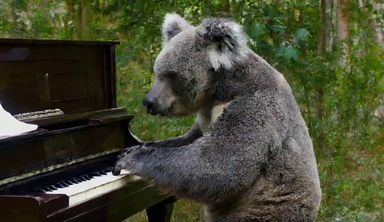} & \includegraphics[width=0.237\linewidth]{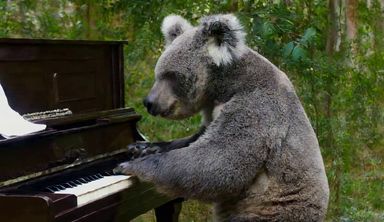} & \includegraphics[width=0.237\linewidth]{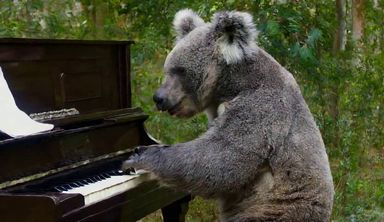} \\
  \end{tabular}\\[6pt]
  \begin{tabular}{@{}ccccc@{}}
    \multicolumn{5}{c}{\parbox{0.97\linewidth}{\centering\qualprompt{a bear catching a salmon in its powerful jaws}}} \\[2pt]
    & \qualframe{frame 1} & \qualframe{frame 28} & \qualframe{frame 54} & \qualframe{frame 81} \\
    \qualmethod{Original}{0.137} & \includegraphics[width=0.237\linewidth]{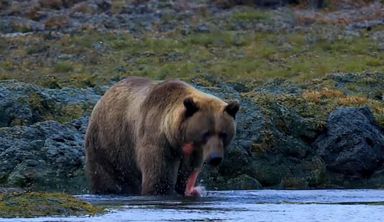} & \includegraphics[width=0.237\linewidth]{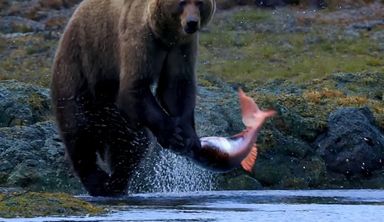} & \includegraphics[width=0.237\linewidth]{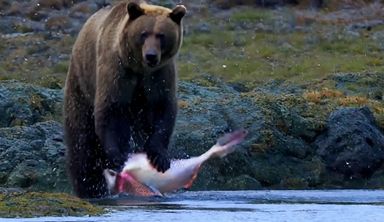} & \includegraphics[width=0.237\linewidth]{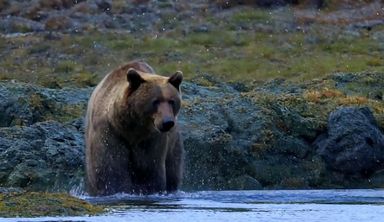} \\
    \qualmethod{SVDQuant}{0.137} & \includegraphics[width=0.237\linewidth]{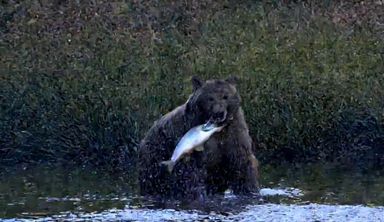} & \includegraphics[width=0.237\linewidth]{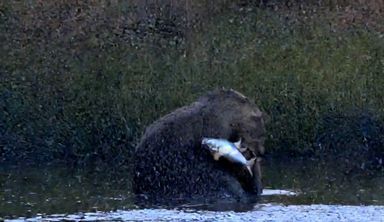} & \includegraphics[width=0.237\linewidth]{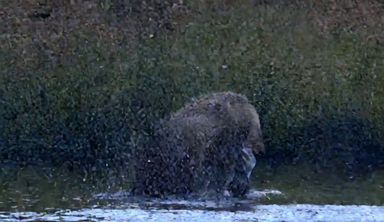} & \includegraphics[width=0.237\linewidth]{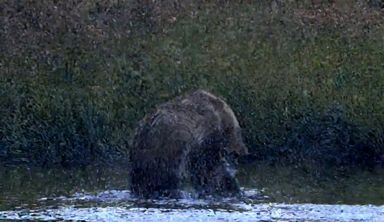} \\
    \qualmethod{\textbf{Ours}}{0.137} & \includegraphics[width=0.237\linewidth]{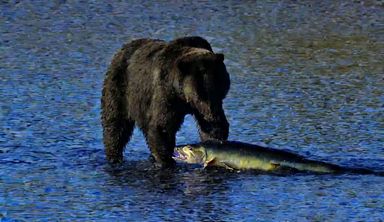} & \includegraphics[width=0.237\linewidth]{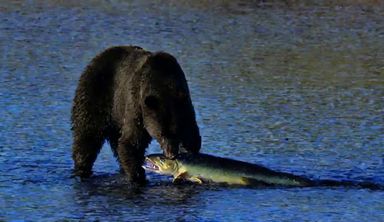} & \includegraphics[width=0.237\linewidth]{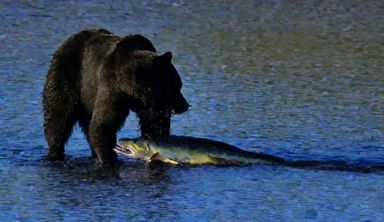} & \includegraphics[width=0.237\linewidth]{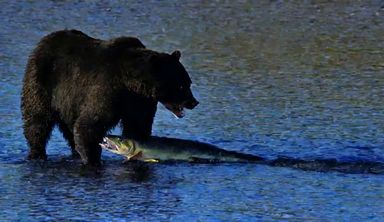} \\
  \end{tabular}\\[6pt]
  \caption{Qualitative comparison on Wan 2.1 T2V-1.3B ($832\times480$, 81 frames), W4A4 INT4, rank 32 (the same frames of each video, sampled across the clip). (Part 1 of 3.)}
  \label{fig:qual-wan13b480}
\end{figure*}

\begin{figure*}[t]
  \centering
  \setlength{\tabcolsep}{1pt}\renewcommand{\arraystretch}{0.5}
  \begin{tabular}{@{}ccccc@{}}
    \multicolumn{5}{c}{\parbox{0.97\linewidth}{\centering\qualprompt{an airplane accelerating to gain speed}}} \\[2pt]
    & \qualframe{frame 1} & \qualframe{frame 28} & \qualframe{frame 54} & \qualframe{frame 81} \\
    \qualmethod{Original}{0.137} & \includegraphics[width=0.237\linewidth]{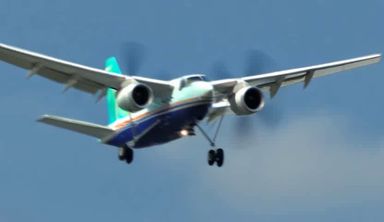} & \includegraphics[width=0.237\linewidth]{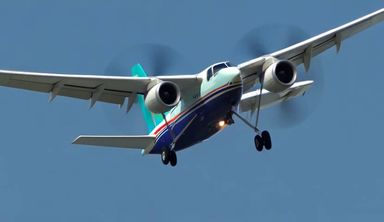} & \includegraphics[width=0.237\linewidth]{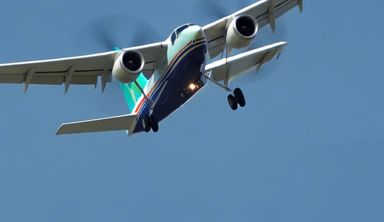} & \includegraphics[width=0.237\linewidth]{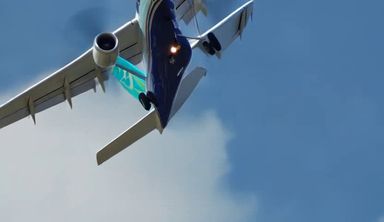} \\
    \qualmethod{SVDQuant}{0.137} & \includegraphics[width=0.237\linewidth]{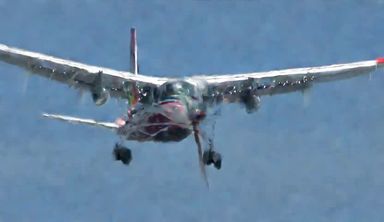} & \includegraphics[width=0.237\linewidth]{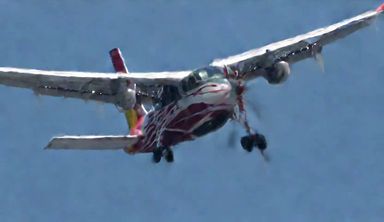} & \includegraphics[width=0.237\linewidth]{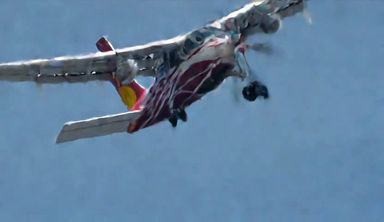} & \includegraphics[width=0.237\linewidth]{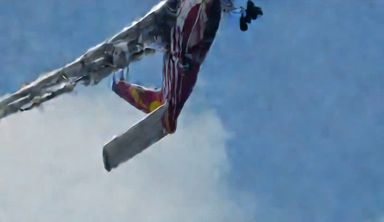} \\
    \qualmethod{\textbf{Ours}}{0.137} & \includegraphics[width=0.237\linewidth]{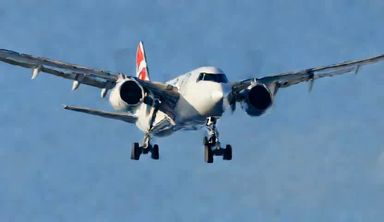} & \includegraphics[width=0.237\linewidth]{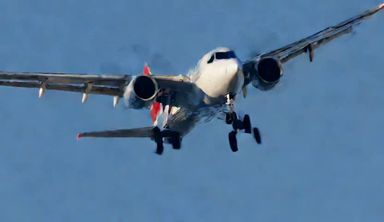} & \includegraphics[width=0.237\linewidth]{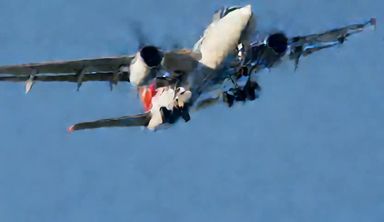} & \includegraphics[width=0.237\linewidth]{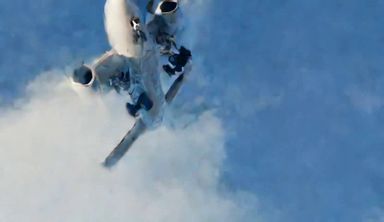} \\
  \end{tabular}\\[6pt]
  \begin{tabular}{@{}ccccc@{}}
    \multicolumn{5}{c}{\parbox{0.97\linewidth}{\centering\qualprompt{waterfall}}} \\[2pt]
    & \qualframe{frame 1} & \qualframe{frame 28} & \qualframe{frame 54} & \qualframe{frame 81} \\
    \qualmethod{Original}{0.137} & \includegraphics[width=0.237\linewidth]{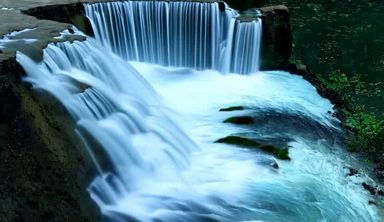} & \includegraphics[width=0.237\linewidth]{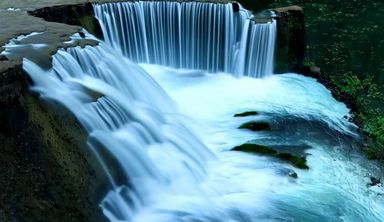} & \includegraphics[width=0.237\linewidth]{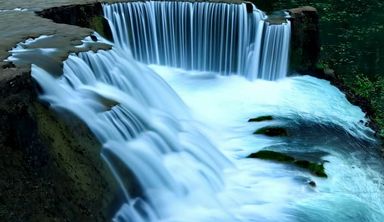} & \includegraphics[width=0.237\linewidth]{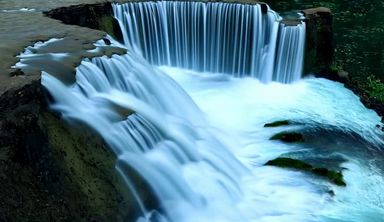} \\
    \qualmethod{SVDQuant}{0.137} & \includegraphics[width=0.237\linewidth]{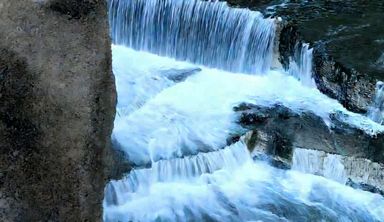} & \includegraphics[width=0.237\linewidth]{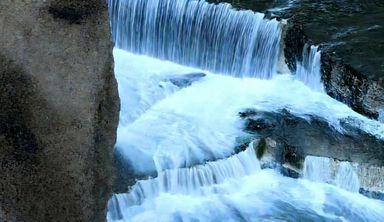} & \includegraphics[width=0.237\linewidth]{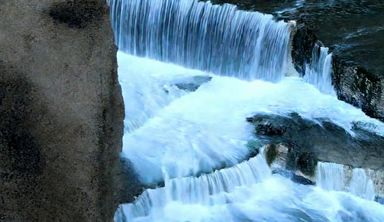} & \includegraphics[width=0.237\linewidth]{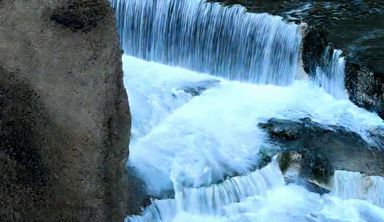} \\
    \qualmethod{\textbf{Ours}}{0.137} & \includegraphics[width=0.237\linewidth]{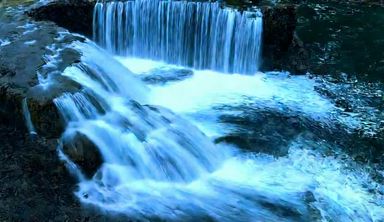} & \includegraphics[width=0.237\linewidth]{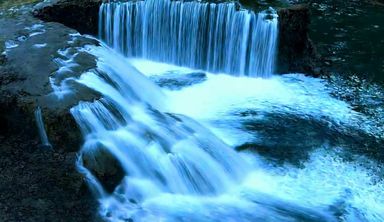} & \includegraphics[width=0.237\linewidth]{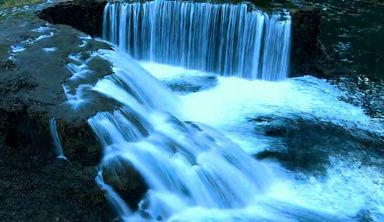} & \includegraphics[width=0.237\linewidth]{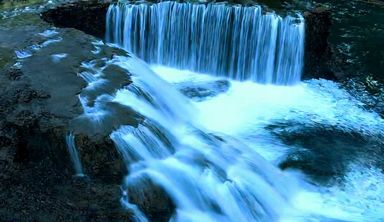} \\
  \end{tabular}\\[6pt]
  \caption{Qualitative comparison on Wan 2.1 T2V-1.3B ($832\times480$, 81 frames), W4A4 INT4, rank 32 (the same frames of each video, sampled across the clip). (Part 2 of 3.)}
  \label{fig:qual-wan13b480-2}
\end{figure*}

\begin{figure*}[t]
  \centering
  \setlength{\tabcolsep}{1pt}\renewcommand{\arraystretch}{0.5}
  \begin{tabular}{@{}ccccc@{}}
    \multicolumn{5}{c}{\parbox{0.97\linewidth}{\centering\qualprompt{A boat sailing leisurely along the Seine River with the Eiffel Tower in background}}} \\[2pt]
    & \qualframe{frame 1} & \qualframe{frame 28} & \qualframe{frame 54} & \qualframe{frame 81} \\
    \qualmethod{Original}{0.137} & \includegraphics[width=0.237\linewidth]{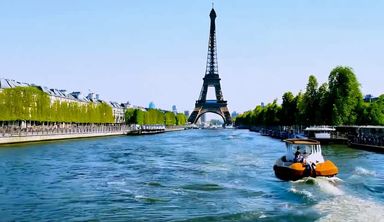} & \includegraphics[width=0.237\linewidth]{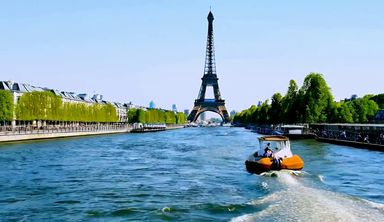} & \includegraphics[width=0.237\linewidth]{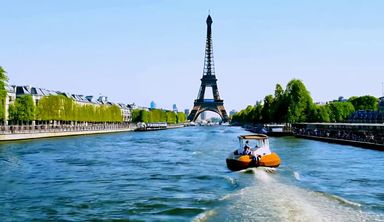} & \includegraphics[width=0.237\linewidth]{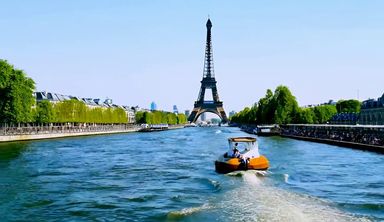} \\
    \qualmethod{SVDQuant}{0.137} & \includegraphics[width=0.237\linewidth]{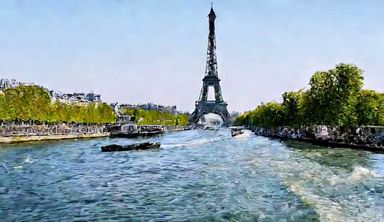} & \includegraphics[width=0.237\linewidth]{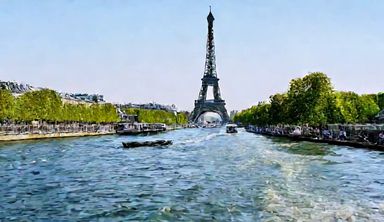} & \includegraphics[width=0.237\linewidth]{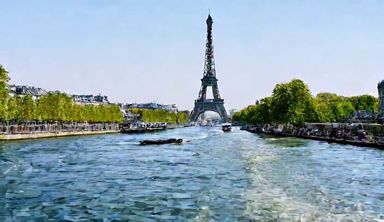} & \includegraphics[width=0.237\linewidth]{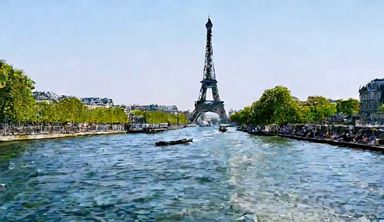} \\
    \qualmethod{\textbf{Ours}}{0.137} & \includegraphics[width=0.237\linewidth]{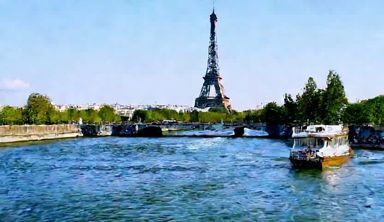} & \includegraphics[width=0.237\linewidth]{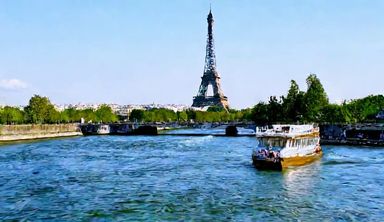} & \includegraphics[width=0.237\linewidth]{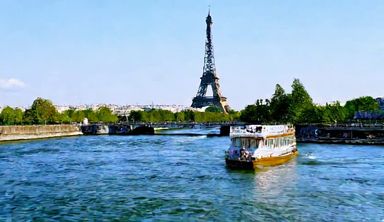} & \includegraphics[width=0.237\linewidth]{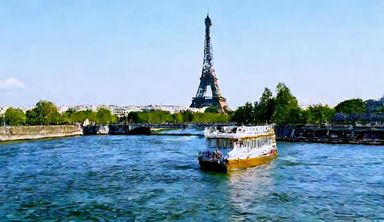} \\
  \end{tabular}\\[6pt]
  \begin{tabular}{@{}ccccc@{}}
    \multicolumn{5}{c}{\parbox{0.97\linewidth}{\centering\qualprompt{Snow rocky mountains peaks canyon. snow blanketed rocky mountains surround and shadow deep canyons. the canyons twist and bend through the high elevated mountain peaks.}}} \\[2pt]
    & \qualframe{frame 1} & \qualframe{frame 28} & \qualframe{frame 54} & \qualframe{frame 81} \\
    \qualmethod{Original}{0.137} & \includegraphics[width=0.237\linewidth]{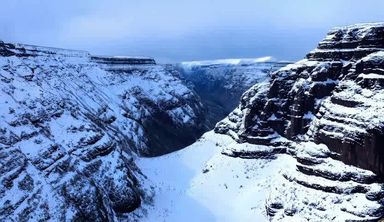} & \includegraphics[width=0.237\linewidth]{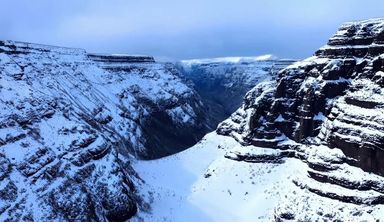} & \includegraphics[width=0.237\linewidth]{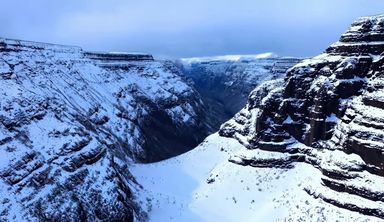} & \includegraphics[width=0.237\linewidth]{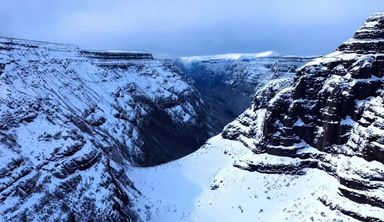} \\
    \qualmethod{SVDQuant}{0.137} & \includegraphics[width=0.237\linewidth]{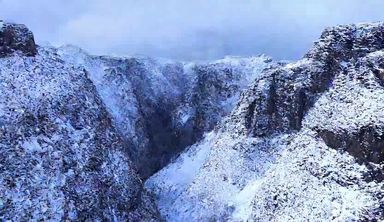} & \includegraphics[width=0.237\linewidth]{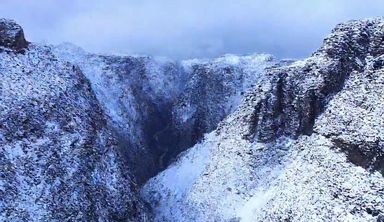} & \includegraphics[width=0.237\linewidth]{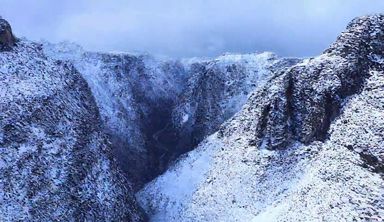} & \includegraphics[width=0.237\linewidth]{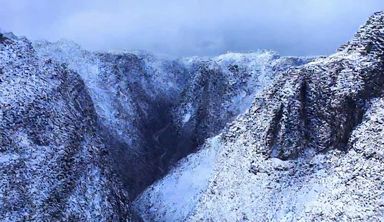} \\
    \qualmethod{\textbf{Ours}}{0.137} & \includegraphics[width=0.237\linewidth]{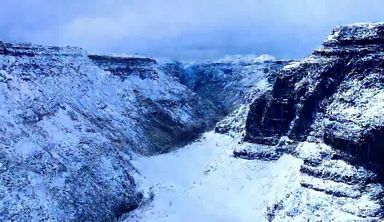} & \includegraphics[width=0.237\linewidth]{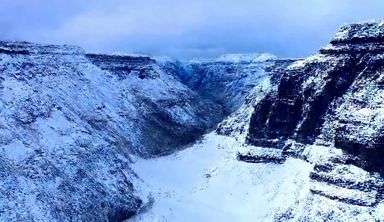} & \includegraphics[width=0.237\linewidth]{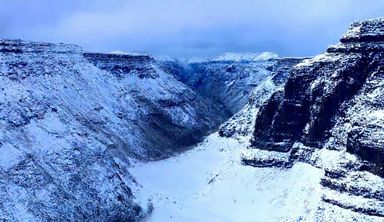} & \includegraphics[width=0.237\linewidth]{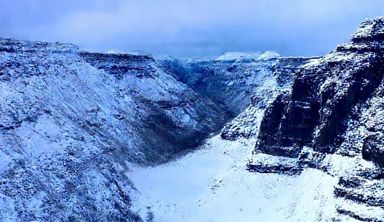} \\
  \end{tabular}\\[6pt]
  \caption{Qualitative comparison on Wan 2.1 T2V-1.3B ($832\times480$, 81 frames), W4A4 INT4, rank 32 (the same frames of each video, sampled across the clip). (Part 3 of 3.)}
  \label{fig:qual-wan13b480-3}
\end{figure*}

\end{document}